%% file: main.tex
\documentclass[acmsmall, screen, oneside, nonacm]{acmart}
\usepackage{geometry}
\usepackage{todonotes}
\usepackage{array}
\usepackage{ragged2e}
\usepackage{pdflscape}
\usepackage{longtable}
\usepackage{xltabular}
\usepackage{booktabs,multirow}
\usepackage{tabularx,colortbl,caption}
\usepackage{hyperref}
\usepackage{fontawesome5}
\usepackage{ragged2e}
\newcommand{\brslash}{/\allowbreak}
\usepackage{xcolor}
\usepackage{dirtree}
\usepackage[draft,commandnameprefix=ifneeded]{changes}
\AtBeginDocument{%
}
\setcopyright{none}
\renewcommand\footnotetextcopyrightpermission[1]{}

\begin{document}
\title[A Survey of Large Language Model Quantization]{A Survey of Large Language Model Quantization: Representation, Optimization, System, Evaluation, Application and Frontier}

\author{Haotian Gao}
\authornote{Haotian Gao, Feng Zhang, and Changya Li contributed equally to this work and share first authorship.}
\affiliation{
  \institution{Dalian University of Technology}
  \city{Dalian}
  \country{China}}
\email{haotian.dlut@gmail.com}

\author{Feng Zhang}
\authornotemark[1]
\affiliation{
  \institution{Dalian University of Technology}
  \city{Dalian}
  \country{China}}
\email{fengzhang@dlut.edu.cn}

\author{Changya Li}
\authornotemark[1]
\affiliation{
  \institution{Dalian University of Technology}
  \city{Dalian}
  \country{China}}
\email{lichangya.dut@gmail.com}

\author{Guanghua Yu}
\affiliation{
  \institution{Dalian University of Technology}
  \city{Dalian}
  \country{China}}
\email{guanghuayu.dut@gmail.com}

\author{Yutong Tian}
\affiliation{
  \institution{Dalian University of Technology}
  \city{Dalian}
  \country{China}}
\email{yutong\_dlut@163.com}

\author{Xiaotong Zhang}
\affiliation{
  \institution{Dalian University of Technology}
  \city{Dalian}
  \country{China}}
\email{zxt.dut@hotmail.com}

\author{Hong Yu}
\affiliation{
  \institution{Dalian University of Technology}
  \city{Dalian}
  \country{China}}
\email{hongyu@dlut.edu.cn}

\author{Han Liu}
\authornote{Corresponding author.}
\affiliation{
  \institution{Dalian University of Technology}
  \city{Dalian}
  \country{China}}
\email{liu.han.dut@gmail.com}

\renewcommand{\shortauthors}{Haotian Gao et al.}

\begin{abstract}
Large language models (LLMs) exhibit increasingly complex reasoning and agentic capabilities, broadening their applicability to diverse real-world tasks. Their increasing model sizes and computational demands of inference make efficient deployment more challenging. Quantization enables efficient deployment by representing model weights and activations at lower numerical precision, but may degrade model quality. Effective quantization therefore requires balancing model quality and resource efficiency for the target hardware and workload. In this survey, we introduce a unified, design-oriented framework that characterizes the LLM quantization design space from three complementary perspectives: representation, optimization, and system. The representation perspective examines what is quantized and how tensors are transformed, partitioned, and encoded into low-bit formats. The optimization perspective investigates how quantization designs are selected or learned, encompassing calibration data, optimization objectives, adjustable variables and solution strategies. The system perspective examines how low-bit representations achieve practical execution efficiency through deployment integration, operator optimization, kernel implementation, and hardware support. By describing each method across all three perspectives, the framework provides a common design law for comparing design choices and assessing their implications for model quality and deployment efficiency. We then review evaluation metrics and benchmarks, discuss practical applications, and highlight challenges and future directions. We hope this survey serves as both a reference for existing quantization methods and a foundation for developing capable, efficient and deployable low-bit LLMs through joint algorithm and system design. The survey repository is available at \url{https://github.com/DUT-General-AI-Lab/Awesome-LLM-Quantization}.

\begin{figure}[h]
    \centering
    \includegraphics[width=0.95\textwidth]{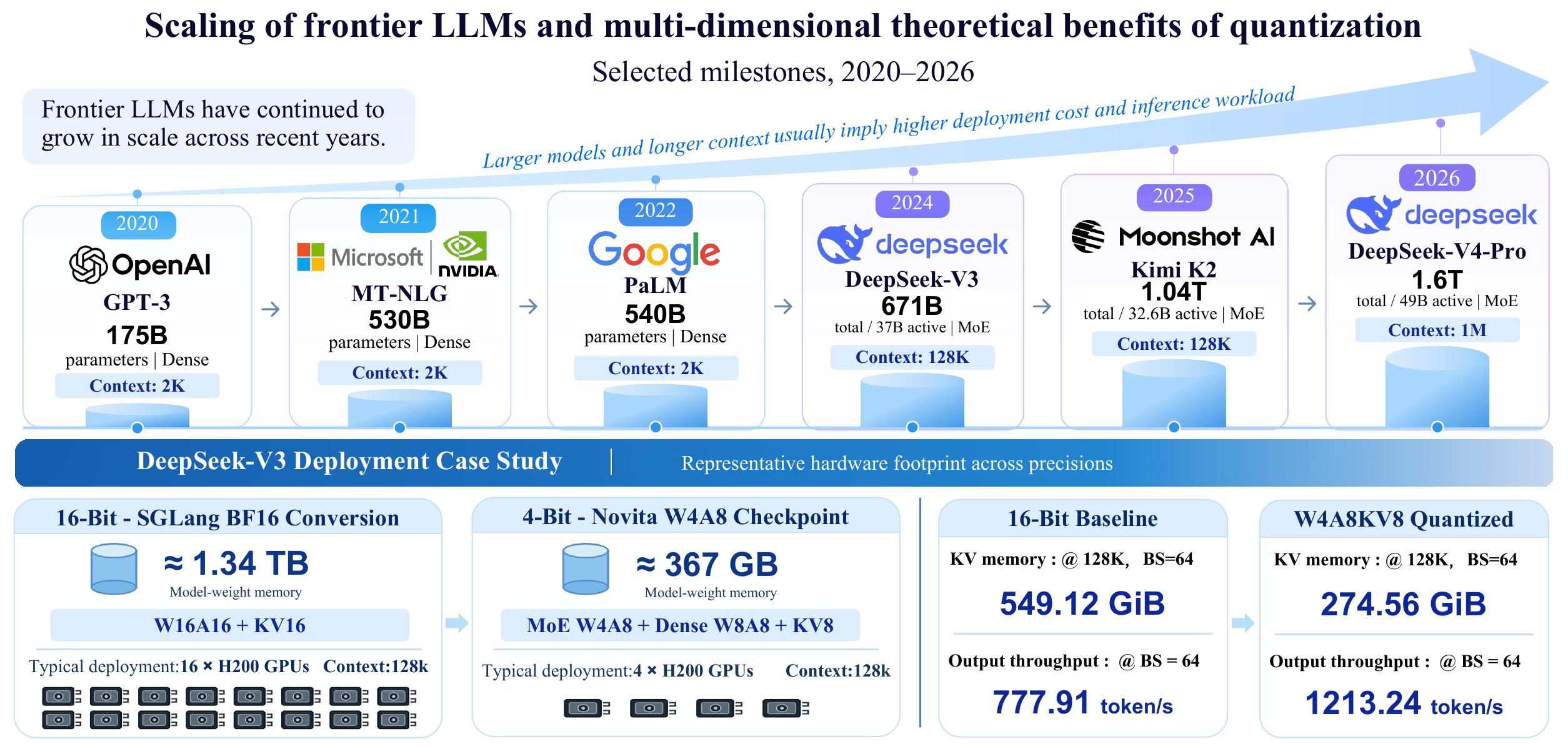}
    \caption{
Scaling trends of LLMs and theoretical benefits of 4-bit quantization. Representative LLMs from 2020 to 2026 illustrate increasing model scale, while 4-bit quantization theoretically reduces weight storage and transfer volume by 4× compared with FP16.
    }
    \label{fig:llm_scaling_quantization_benefits}
\end{figure}

\end{abstract}

\maketitle

\input{Sections/1-introduction}

\input{Sections/2-design_framework}

\input{Sections/3-representation}

\input{Sections/4-optimization}

\input{Sections/5-system}

\input{Sections/6-evaluation}

\input{Sections/7-applications}

\input{Sections/8-future_directions}

\input{Sections/9-conclusion}

\bibliographystyle{ACM-Reference-Format}
\bibliography{references}
\appendix
\end{document}

%% file: Sections/1-introduction.tex
\begin{figure}[!htbp]
    \centering
    \includegraphics[width=0.95\textwidth]{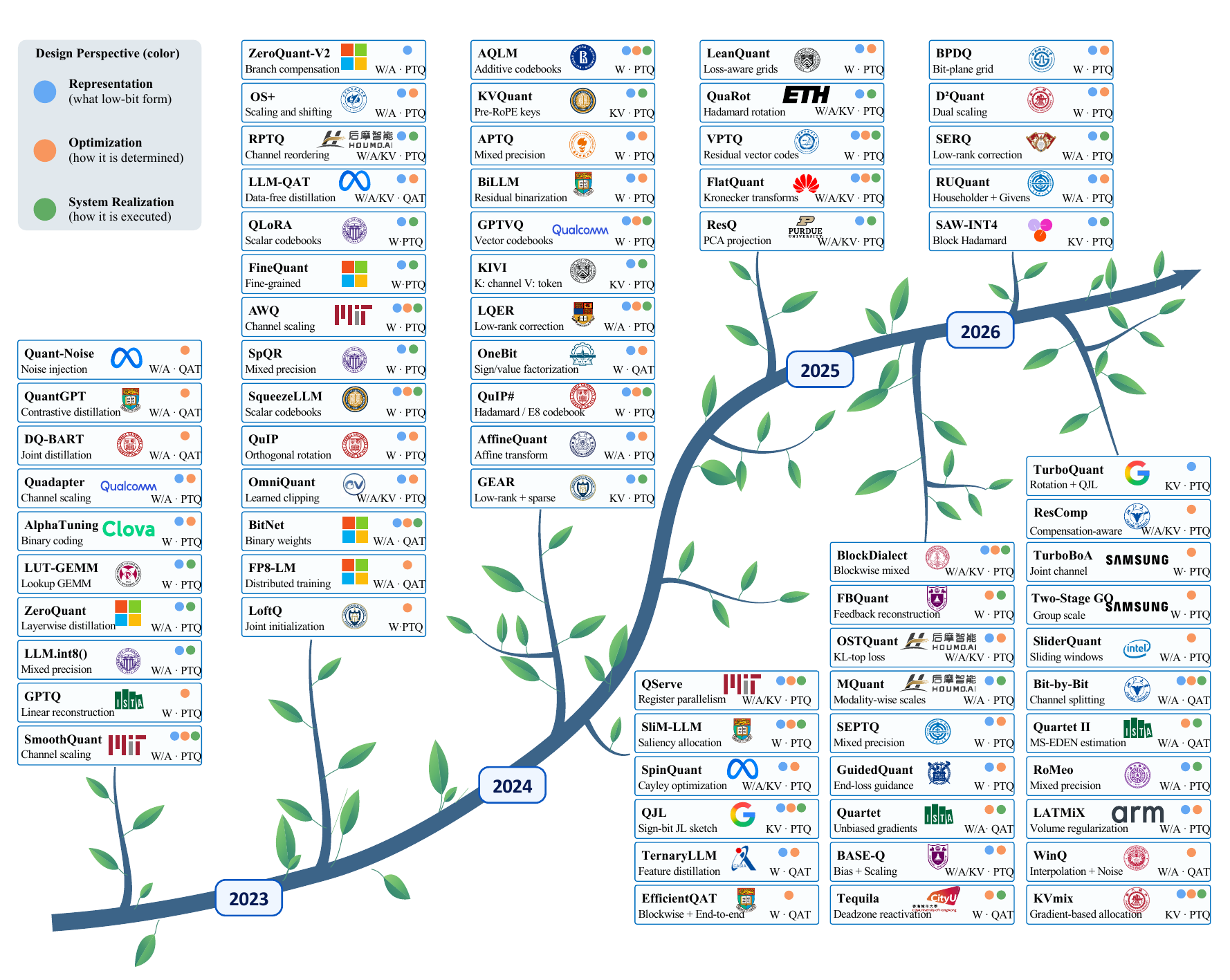}
    \caption{
Timeline of representative LLM quantization methods in recent years. Methods are organized chronologically, with colors indicating their primary design perspectives and institutional logos identifying the corresponding research affiliations.
    }
    \label{fig:llm_quantization_timeline}
\end{figure}

\section{Introduction}
\label{sec:introduction}
Large language models (LLMs) ~\cite{deepseekv41flash2026,gemma4report2026,kimik2report2025} have become a foundation for increasingly sophisticated applications requiring advanced reasoning and agentic capabilities, including complex mathematical reasoning~\cite{llm_mathematical_reasoning_survey2026}, code generation~\cite{llm_code_generation_survey2026}, autonomous agentic workflows~\cite{llm_agent_survey2025},  scientific discovery~\cite{ghareeb2026multiagent}, and robotic control~\cite{openvla2024}. These capabilities extend the role of LLMs beyond generating responses to solving problems and interacting with digital and physical environments, with model inference increasingly embedded in long-horizon workflows. However, their large model sizes and demanding inference workloads impose substantial memory and computational costs. The total parameter counts of representative large-scale LLMs have grown from 175 billion in GPT-3~\cite{brown2020gpt3} to 671 billion in DeepSeek-V3~\cite{deepseekv3report2024} and 1.04 trillion in Kimi K2~\cite{kimik2report2025}, corresponding to approximately $3.8\times$ and $5.9\times$ the parameter count of GPT-3, respectively. Although the latter two employ mixture-of-experts (MoE)~\cite{shazeer2017moe} architectures that activate only 37 billion and 32.6 billion parameters per token, storing all their weights in 16-bit precision would require approximately 1.34~TB and 2.08~TB respectively, before accounting for runtime buffers and intermediate states. Figure~\ref{fig:llm_scaling_quantization_benefits} illustrates the weight-storage requirements of the selected model under different precision configurations. Beyond static weight storage, long-horizon inference workloads increase cumulative computational costs, e.g., Kimi K2 Thinking is reported to support up to 200-300 sequential tool calls within a task~\cite{kimik2thinking2025}. Longer prompts increase prefill computation by requiring activation processing across more input tokens, while the key-value (KV) cache accumulates with context length and the number of concurrent sequences. For example, for a model with over 500 billion parameters and multi-head attention, the KV cache can occupy about 3 TB at a batch size of 512 and a context length of 2,048 tokens, roughly three times the memory required to store the 16-bit weights~\cite{pope2023efficiently}. These demands restrict feasible model sizes, context lengths, and serving concurrency across cloud accelerators, workstations, and edge devices. Quantization is therefore a key enabling technique for practical LLM deployment. By reducing the numerical precision of weights, activations, and KV caches, quantization reduces storage and data-transfer costs, and can accelerate inference with appropriate hardware and kernel support~\cite{smoothquant2022,kivi2024}.

LLM quantization has attracted substantial research attention, with diverse approaches seeking to improve model quality and deployment efficiency. Figure~\ref{fig:llm_quantization_timeline} presents the development of representative methods and highlights their different design perspectives. Early weight-only methods such as GPTQ reduce parameter storage and memory bandwidth demands while retaining higher-precision activations~\cite{gptq2022}. In parallel, weight–activation quantization targets both weights and activations to enable low-precision computation and improve inference efficiency. SmoothQuant uses channel scaling to address activation outliers, enabling efficient 8-bit weight-activation quantization~\cite{smoothquant2022}. However, they leave the growing KV-cache memory unresolved, motivating methods such as KIVI~\cite{kivi2024} and KVQuant~\cite{kvquant2024} to quantize cached keys and values for long-context and concurrent generation. As research pushes toward lower bit widths, preserving model performance has also prompted richer numerical representations and distribution transformations. AQLM uses learned additive codebooks ~\cite{aqlm2024}, while QuaRot applies rotations to mitigate outliers and enable 4-bit inference~\cite{quarot2024}. Beyond representation design, optimizing quantization parameters or adapting model weights through quantization-aware training can further reduce quantization error~\cite{llmqat2023}. Meanwhile, some approaches such as LUT-GEMM ~\cite{lutgemm2024} and QServe ~\cite{qserve2024} focus on hardware and system optimizations to improve the efficiency of quantized LLMs in real-world deployment. 

\begin{figure}[!t]
    \centering
    \includegraphics[width=0.9\textwidth]{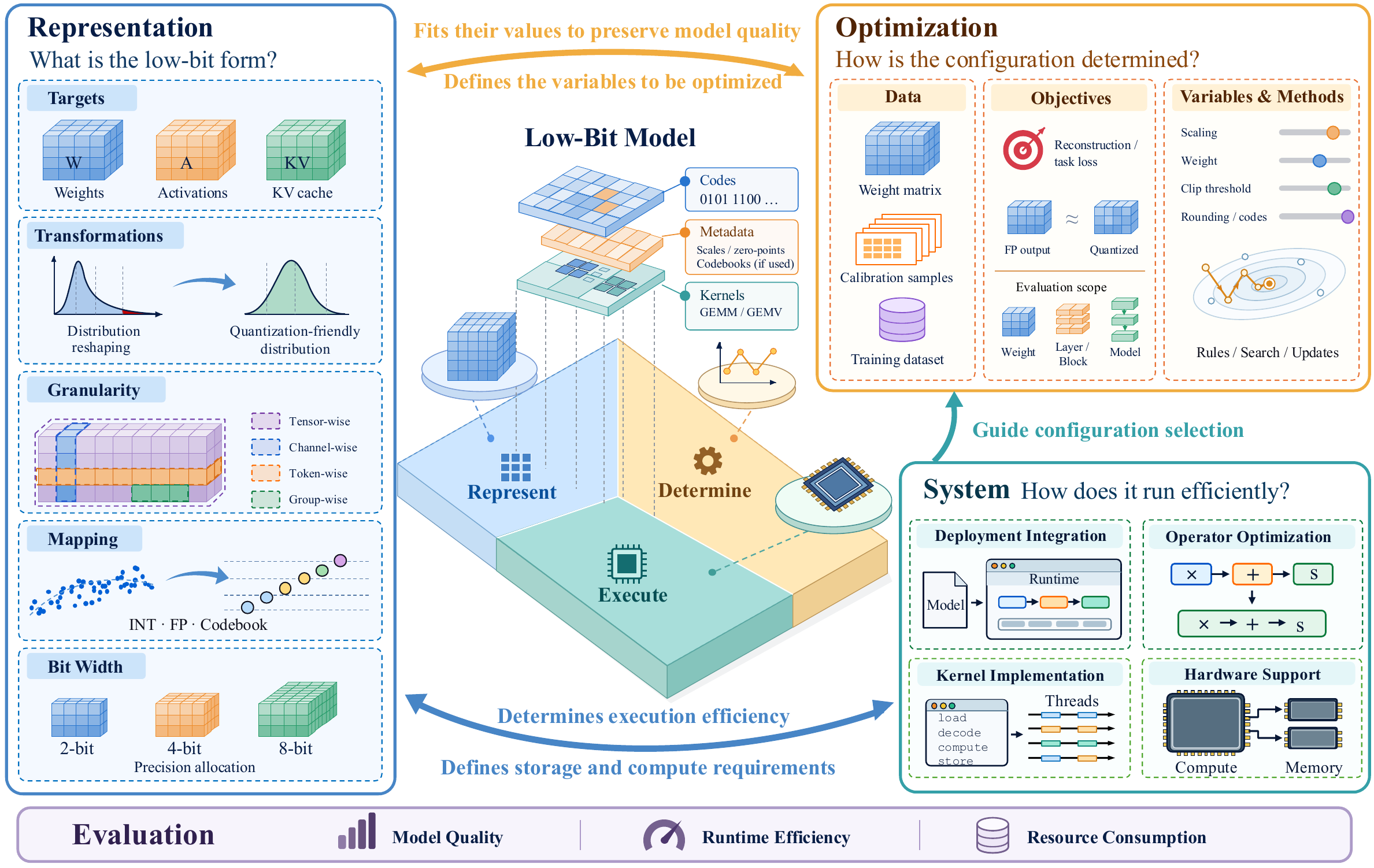}
    \caption{
A design-oriented framework for LLM quantization. The representation perspective specifies the low-bit form, the optimization perspective determines its configuration, and the system perspective connects it to practical execution. }
    \label{fig:llm_quantization_landscape}
\end{figure}

Existing surveys have organized LLM quantization from several complementary perspectives. Model-compression surveys typically discuss quantization together with pruning and knowledge distillation ~\cite{llm_model_compression_survey_2023,model_compression_efficient_inference_survey_2024}. Surveys of neural-network quantization organize methods according to fundamental choices such as uniform versus nonuniform quantization, quantization granularity, and post-training quantization (PTQ) versus quantization-aware training (QAT)~\cite{efficient_nn_quantization_survey_2021,low_bit_model_quantization_survey_2025}. More recent LLM-oriented surveys further summarize low-bit numerical formats, quantized model components, training strategies, and software/hardware implementations~\cite{comprehensive_llm_quantization_survey_2024,low_bit_llm_survey_2024}. These works provide valuable foundations for understanding quantization methods and their implementation, but do not consistently characterize individual methods through a common set of clearly defined, comparable design choices. A design-oriented analysis can therefore establish a common design formulation for LLM quantization by organizing the design space across representation, optimization, and system realization, comparing individual design choices and their trade-offs, and examining how their interactions shape model quality and deployment efficiency.

Recognizing the need for a structured and up-to-date literature review, this survey adopts a  \emph{design-oriented} perspective. As illustrated in Figure~\ref{fig:llm_quantization_landscape}, we characterize each method through three complementary perspectives: \emph{representation}, \emph{optimization}, and \emph{system}. The representation perspective examines quantization targets, transformations, granularity, mapping, and bit width, specifying which tensors are quantized and how their low-bit representations are constructed. The optimization perspective examines the data, objectives, and variables and methods used to determine the quantization configuration. The system perspective examines deployment integration, operator optimization, kernel implementation, and hardware support, explaining how the resulting representation is integrated into an execution environment and processed efficiently. Together, these perspectives characterize each quantization method through a common set of design choices, enabling consistent comparison across methods and analysis of how interactions among these choices shape model quality and deployment efficiency. For example, two post-training quantization methods may both use 4-bit weights yet differ substantially in their distribution transformations, optimization objectives, metadata-sharing granularity, and kernel implementations, leading to different accuracy and runtime behavior. The design-oriented view therefore complements existing taxonomies by making these cross-cutting differences explicit.

The remainder of this survey is organized as follows. Section~\ref{sec:design_framework} introduces the design-oriented framework and defines its key design choices. Sections ~\ref{sec:representation}-\ref{sec:system} review representative methods from the representation, optimization, and system perspectives, respectively. Section ~\ref{sec:benchmark} summarizes evaluation metrics and benchmarking practices.  Section~\ref{sec:application} reviews quantization applications in model inference and model training. Section~\ref{sec:future_directions} discusses open challenges and future research directions.  Finally, Section~\ref{sec:conclusion} concludes this survey.

%% file: Sections/2-design_framework.tex
\section{A Design-Oriented Framework}
\label{sec:design_framework}
LLM quantization aims to reduce storage and computational costs while preserving model quality. Its effectiveness depends jointly on the numerical representation, the process used to determine the quantization configuration, and the implementation used to execute the resulting representation. A systematic analysis therefore needs to address numerical design, quality preservation, and practical deployment. We establish a design-oriented framework based on three complementary perspectives: \emph{representation}, \emph{optimization}, and \emph{system}. This section first revisits conventional taxonomies and then defines the scope and relationships of these perspectives, providing a common organizing framework for the remainder of this survey.

\subsection{Conventional Taxonomies}
\label{subsec:conventional_taxonomies}
Existing surveys classify quantization methods according to several complementary criteria, including training requirements, target tensors, and the numerical characteristics of quantized representations. A common distinction is between quantization-aware training (QAT) and post-training quantization (PTQ), as adopted by Zhu et al.~\cite{llm_model_compression_survey_2023} and Wang et al.~\cite{model_compression_efficient_inference_survey_2024}. This distinction describes whether quantization is incorporated into model training or applied to a pretrained model. Quantization targets provide another criterion. Wang et al. ~\cite{model_compression_efficient_inference_survey_2024} further divide PTQ into weight-only and weight-activation quantization, while distinguishing full-parameter from parameter-efficient retraining within QAT. More detailed taxonomies consider both representation choices and quantization procedures. Gholami et al.~\cite{efficient_nn_quantization_survey_2021} examine dimensions such as quantization levels, parameter granularity, and the use of training. For LLMs, Lang et al.~\cite{comprehensive_llm_quantization_survey_2024} introduce range mapping, granularity, and calibration as a basis for analyzing representative methods. These descriptions complement the distinction between QAT and PTQ by specifying how tensors are mapped to low-bit values, how quantization parameters are shared, and how those parameters are determined or updated.

Complementing these perspectives, other surveys organize methods by their core techniques or consider algorithms alongside execution support. Liu et al.~\cite{low_bit_model_quantization_survey_2025} identify categories including mixed-precision allocation, redistribution of values before quantization, and data-free quantization. Gong et al.~\cite{low_bit_llm_survey_2024} cover low-bit formats and basic principles, systems for low-bit execution, and algorithms for training and inference. These approaches capture methodological differences and recognize the role of system support in realizing the benefits of quantization.

These taxonomies provide useful descriptions at different levels, but their categories answer different questions about a method. For example, weight-only PTQ specifies the quantization target and its relationship to training, while leaving open the numerical format, the procedure for determining quantization parameters, and the implementation of low-bit computation. Even methods with the same targets and bit widths can differ substantially in these choices. Building on existing taxonomies, we organize such choices through three complementary perspectives: \emph{representation}, \emph{optimization}, and \emph{system}. This organization retains familiar classifications while making explicit the relationships between the low-bit representation, the process used to determine its configuration, and its execution in practice.

\subsection{Three Design Perspectives}
\label{subsec:design_perspectives}
We analyze LLM quantization through three complementary perspectives. The \textbf{\emph{representation perspective}} characterizes the numerical form and organization of a low-bit model through quantization targets, quantization transformations, quantization granularity, quantization mapping, and quantization bit width. The \textbf{\emph{optimization perspective}} characterizes how the quantization configuration is determined through optimization data, optimization objectives, and optimization variables and methods. The \textbf{\emph{system perspective}} characterizes how the resulting representation is integrated and executed through deployment integration, operator optimization, kernel implementation, and hardware support. These perspectives connect the form of a low-bit model, the process used to construct it, and the mechanisms used to execute it in practice. Together, they define a unified design space for LLM quantization, with a common set of design choices for characterizing and comparing methods. The three perspectives address different questions about the same method. SmoothQuant provides a concrete example of these three perspectives. From the representation perspective, it applies channel-wise scaling to reshape weight and activation distributions, enabling 8-bit integer quantization with coarse granularities such as per-tensor quantization. From the optimization perspective, it determines the scaling factors using calibration-derived activation statistics and weight magnitudes, with a migration parameter balancing quantization difficulty between activations and weights. From the system perspective, it folds the scaling transformations into model parameters where possible and uses INT8 matrix multiplication kernels for efficient inference on supported hardware. These perspectives describe complementary design choices within the same method, rather than assigning it exclusively to a single category.

\subsection{Representation Design}
\label{subsec:unified_representation}
The representation perspective concerns how numerical objects in a model are expressed in low-bit forms. Its goal is to enable compact numerical representations that reduce storage and data-movement costs. At the tensor level, a low-bit representation consists of quantized values and any auxiliary information needed for dequantization. The quantized values may be integers, low-precision floating-point values, or codebook indices, while the auxiliary information may include scales, zero points, and codebooks.

For a tensor $\mathbf{Z}$, quantization and dequantization can be expressed as
\begin{equation}
    (\mathbf{c}, \mathbf{m}) = \operatorname{Quant}(\mathbf{Z}),
    \qquad
    \widehat{\mathbf{Z}} = \operatorname{Dequant}(\mathbf{c}, \mathbf{m}).
    \label{eq:representation_encoding}
\end{equation}
Here, $\mathbf{c}$ denotes the quantized values, and $\mathbf{m}$ denotes their auxiliary information. Dequantization uses these components to obtain the reconstructed tensor $\widehat{\mathbf{Z}}$, an approximation of $\mathbf{Z}$. If a distribution transformation is applied before quantization, $\mathbf{Z}$ denotes the transformed tensor. During inference, an implementation may operate directly on the quantized values and their auxiliary information or fuse dequantization with computation, without explicitly reconstructing a complete high-precision tensor.

Designing such a representation requires specifying both what enters the encoding stage and how it is encoded and reconstructed. We organize these choices into five complementary design aspects:
\begin{enumerate}
    \item \textbf{Quantization target.}
    This specifies which tensors or tensor subsets are represented in low-bit form, including weights, activations, and KV caches. Different targets have different statistical properties, lifetimes, and storage and computational requirements.
    
    \item \textbf{Quantization transformations.}
    This specifies whether and how the values to be quantized are transformed. Scaling and shifting, rotation, branch compensation, and component splitting can reshape the distribution of these values to reduce the impact of outliers on low-bit approximation.
    
    \item \textbf{Quantization granularity.}
    This specifies which values share quantization parameters, such as scales and zero points, with common granularities including tensor-wise, channel-wise, token-wise, and group-wise schemes. Finer granularity allows quantization parameters to better match local value distributions, but typically requires more metadata and more frequent parameter accesses.

    \item \textbf{Quantization mapping.}
    This specifies how an input scalar or vector is mapped to a quantized value. For example, integer quantization maps a scalar to an integer level, floating-point quantization maps it to a value representable in a low-precision floating-point format, and codebook quantization maps a scalar or vector to a codebook entry.

    \item \textbf{Quantization bit width.}
    This specifies how bit widths are assigned and whether they can change during inference. Fixed precision uses a common bit width for a given tensor class, while mixed precision assigns different bit widths to units such as layers or channels or to selected individual values. Adaptive precision adjusts bit widths in response to runtime conditions such as context length or available memory.
\end{enumerate}
Together, these choices determine which model values are quantized and how they are represented at low precision. They shape the trade-off between the storage required for the representation and how closely it approximates the original values.

\subsection{Quantization Optimization}
\label{subsec:unified_optimization}
The optimization perspective concerns how a method determines its quantization configuration. Its goal is to preserve model quality under the selected representation and precision constraints. For example, choosing per-group integer quantization specifies which values share a scale. The method must still determine the scale for each group and, in some cases, select clipping thresholds or rounding decisions.

We use $\boldsymbol{\psi}$ to denote the optimization variables of a given method, such as quantization parameters, transformation parameters, bit allocations, and model parameters when updated during training or fine-tuning. These variables may be continuous or discrete. For methods that minimize an explicit loss, the optimization problem can be written as
\begin{equation}
    \min_{\boldsymbol{\psi}}\; \mathcal{L}(\boldsymbol{\psi}).
    \label{eq:quantization_optimization}
\end{equation}
Here, $\mathcal{L}$ measures reconstruction error, a discrepancy in model outputs, or a task-related loss. The selected representation constrains the admissible values of $\boldsymbol{\psi}$, such as the permitted code range and candidate bit widths. Not every method explicitly minimizes a loss. Some configurations are obtained directly from tensor statistics or analytical rules. For example, dynamic quantization can use a fixed rule to compute scales from the current input during inference.

We examine three aspects of this process:
\begin{enumerate}
    \item \textbf{Optimization data.}
    This specifies the information used to determine the configuration, including model parameters, calibration samples, or training data. The source and amount of this information determine which tensor statistics, input distributions, and model behaviors can inform the process.

    \item \textbf{Optimization objectives.}
    This specifies the quality criterion used to guide configuration selection and the scope at which it is evaluated. Examples include weight, linear-layer, module, and Transformer-block reconstruction errors, as well as model-level behavioral or task-related losses.

    \item \textbf{Optimization variables and methods.}
    This specifies which variables a method adjusts and how it selects their values. Procedures include statistical and analytical construction, candidate search, and iterative and sequential updates.
\end{enumerate}
Together, these choices explain how a method uses the available data to determine a quantization configuration and preserve model quality. Even with the same low-bit representation, methods can differ in the quality they achieve, and the data and computation they require.

\subsection{System Realization}
\label{subsec:unified_system}
The system perspective concerns how a low-bit model is implemented and executed on a target software and hardware platform. Its goal is to translate compact numerical representations into practical memory savings and inference efficiency. Achieving these benefits requires coordinating how codes and auxiliary information are stored, how computations consume them, and how the resulting operators are supported by the hardware and inference runtime. We examine these requirements through four closely related aspects:
\begin{enumerate}
    \item \textbf{Deployment integration.}
    This concerns how a quantized model is prepared for deployment and managed during inference. It includes model integration, which adapts the model to a compatible execution backend, and runtime coordination, which manages memory, KV-cache updates, batching, and request scheduling.

    \item \textbf{Operator optimization.}
    This concerns how tensor computations are organized for low-bit execution. It includes selecting execution precisions, choosing arithmetic formulations suited to the representation, and composing adjacent operations to eliminate unnecessary computation, intermediate tensors, or repeated conversions.

    \item \textbf{Kernel implementation.}
    This concerns how low-bit operators are implemented as kernels on a target device. It includes data organization, which determines the memory layout of packed values and their metadata, and execution mapping, which assigns computations to device resources and schedules data movement.

    \item \textbf{Hardware support.}
   This concerns how the target hardware supports low-bit computation and supplies the data it requires. It covers hardware capabilities, including supported arithmetic formats, memory capacity, and bandwidth, and specialized hardware design, which adapts arithmetic units, data paths, or memory systems to low-bit representations.
\end{enumerate}
Together, these choices determine how a quantized model is stored and executed on the target platform. The resulting memory savings, latency, and throughput depend on both the implementation and the inference workload.

\subsection{Design Interdependencies}
\label{subsec:design_interdependencies}
The design dimensions introduced above are interdependent, and changing one choice can alter the requirements, suitability, or cost of others. We highlight three cross-perspective relationships.

\textbf{Representation and optimization.}
Representation design defines the variables to be determined, and optimization selects their values to preserve model quality. For example, choosing a learned codebook introduces two sets of variables, i.e., the codebook entries and the assignment of model values to those entries. An optimization method can use calibration data to select both so that the quantized layer closely reproduces the output of the original layer.

\textbf{Representation and system.} Representation design sets the storage and computation requirements, while system realization determines how efficiently the model can run on the target platform. For example, using smaller quantization groups allows scales to better match local value ranges but requires more scales to be stored. The cost of accessing scales during inference depends on their memory layout and how effectively the kernel reuses them.

\textbf{Optimization and system.} When selecting a quantization configuration, an optimization method can consider both model quality and the cost of running the model on the target device. For example, in mixed-precision quantization, calibration data can help estimate how much error is reduced by assigning a higher bit width to a layer. Latency measurements on the target device can then help determine which layers can use higher precision while keeping the model within its latency budget.

These interdependencies suggest that considering the three perspectives together can help clarify how a quantization method is designed and implemented. To make these combinations explicit, Table~\ref{tab:unified_design_space_methods} maps representative methods onto the three perspectives of the proposed framework. Representation and optimization choices are listed along their respective dimensions, while system contributions are summarized in a single column.

As shown in Table~\ref{tab:unified_design_space_methods}, methods with similar representation choices can differ in their optimization procedures. GPTQ ~\cite{gptq2022} and HQQ~\cite{hqq2023} both use group-wise integer quantization for weights, but differ in how the quantization configuration is determined. GPTQ uses calibration data to guide linear-layer reconstruction, whereas HQQ targets weight reconstruction without calibration samples. Conversely, related optimization principles can support different representations. GPTQ and GPTVQ~\cite{gptvq2024} both use second-order information, but apply it to integer and vector-codebook representations, respectively. The system perspective adds a further distinction. Methods such as AQLM ~\cite{aqlm2024} and GPTVQ also include operator and kernel contributions, connecting their numerical representations to execution implementations. The table thus places individual methods within a common design space and clarifies the combinations of choices underlying them. The following three sections examine each perspective in detail, and Section~\ref{sec:benchmark} subsequently discusses their practical benefits in terms of model quality, runtime efficiency, and resource consumption.

%% file: Sections/3-representation.tex
\section{Representation: Encoding in Low Precision}
\label{sec:representation}

\begin{figure}[!t]
\centering
\includegraphics[width=0.95\linewidth]{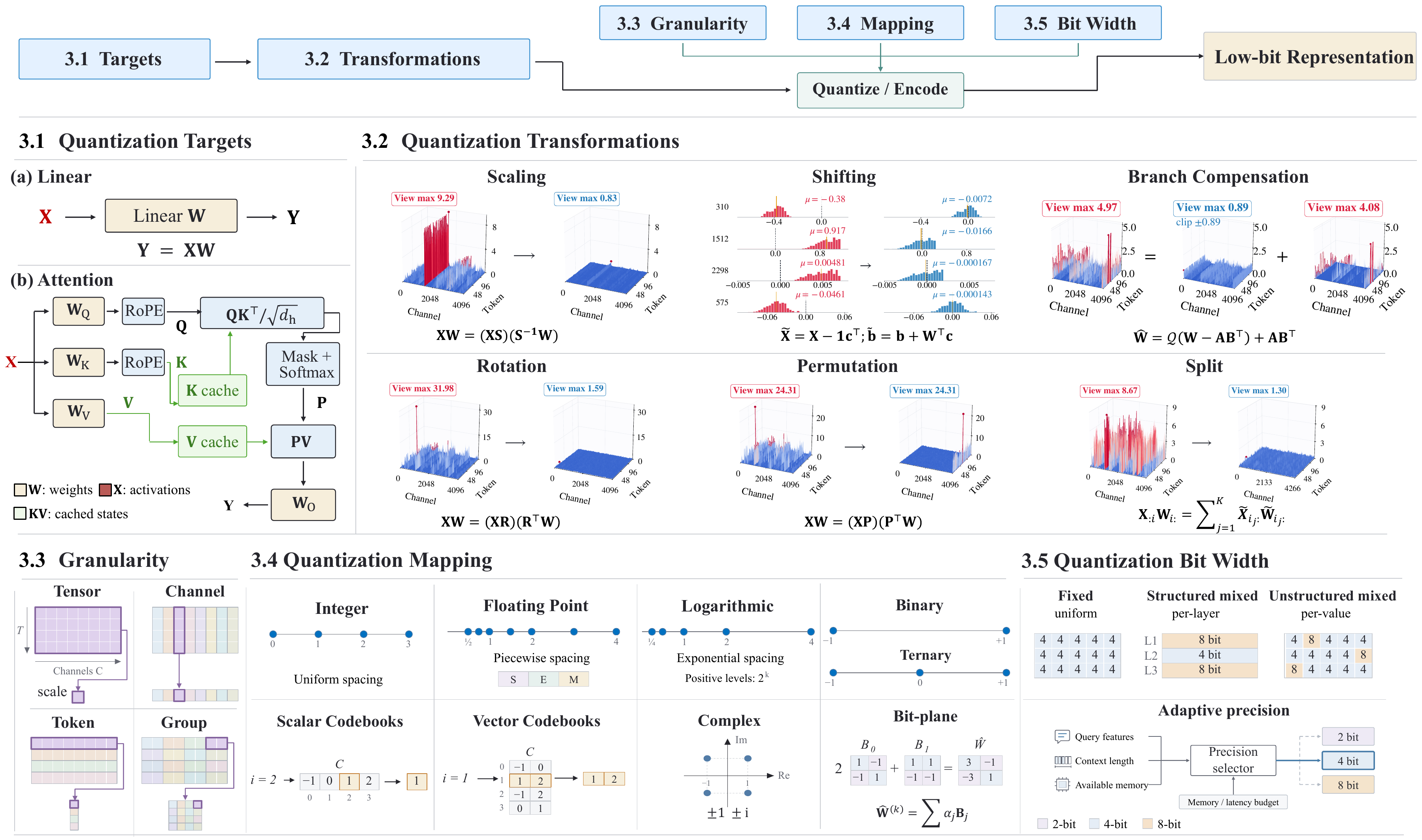}
\caption{
Overview of the representation perspective for LLM quantization. Quantization targets, transformations, granularity, mapping, and bit width jointly specify the low-bit representation including quantized values, auxiliary information, and dequantization rules.}
\label{fig:representation_overview}
\end{figure}

The representation perspective specifies which tensors are quantized and how their low-bit representations are structured. Building on the quantization and dequantization relationship in Eq.~(\ref{eq:representation_encoding}), we examine the design choices that determine the quantized values $\mathbf{c}$, their auxiliary information $\mathbf{m}$, and the approximate tensor $\widehat{\mathbf{Z}}$ obtained through dequantization. As illustrated in Figure ~\ref{fig:representation_overview}, we organize representation design into five aspects: \emph{quantization targets}, \emph{quantization transformations}, \emph{quantization granularity}, \emph{quantization mapping}, and \emph{quantization bit width}. \emph{Quantization targets} identify the tensors to be quantized, such as weights, activations, and KV caches. \emph{Quantization transformations} reshape the distributions of the values to be quantized to reduce the impact of outliers on low-bit approximation. \emph{Quantization granularity} specifies which values share scales, zero points, or other quantization information. \emph{Quantization mapping} defines how input scalars or vectors are mapped to quantized values. \emph{Quantization bit width} specifies how bit widths are assigned and whether they can change during inference. These aspects provide a structured analysis of representation design while allowing their choices to be configured or optimized jointly.

\subsection{Quantization Targets}
\label{subsec:quantization_target}

\begin{figure}[t]
\centering
\includegraphics[width=0.48\linewidth]{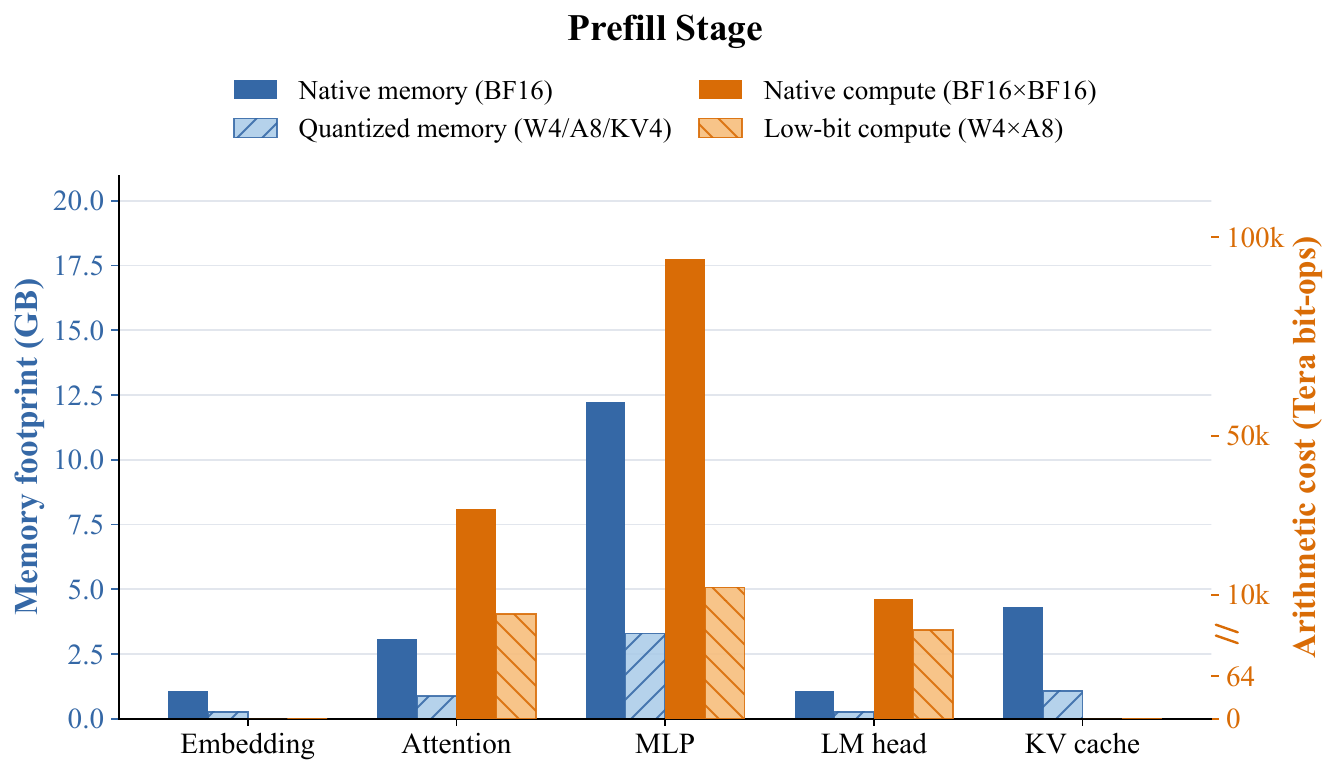}
\includegraphics[width=0.48\linewidth]{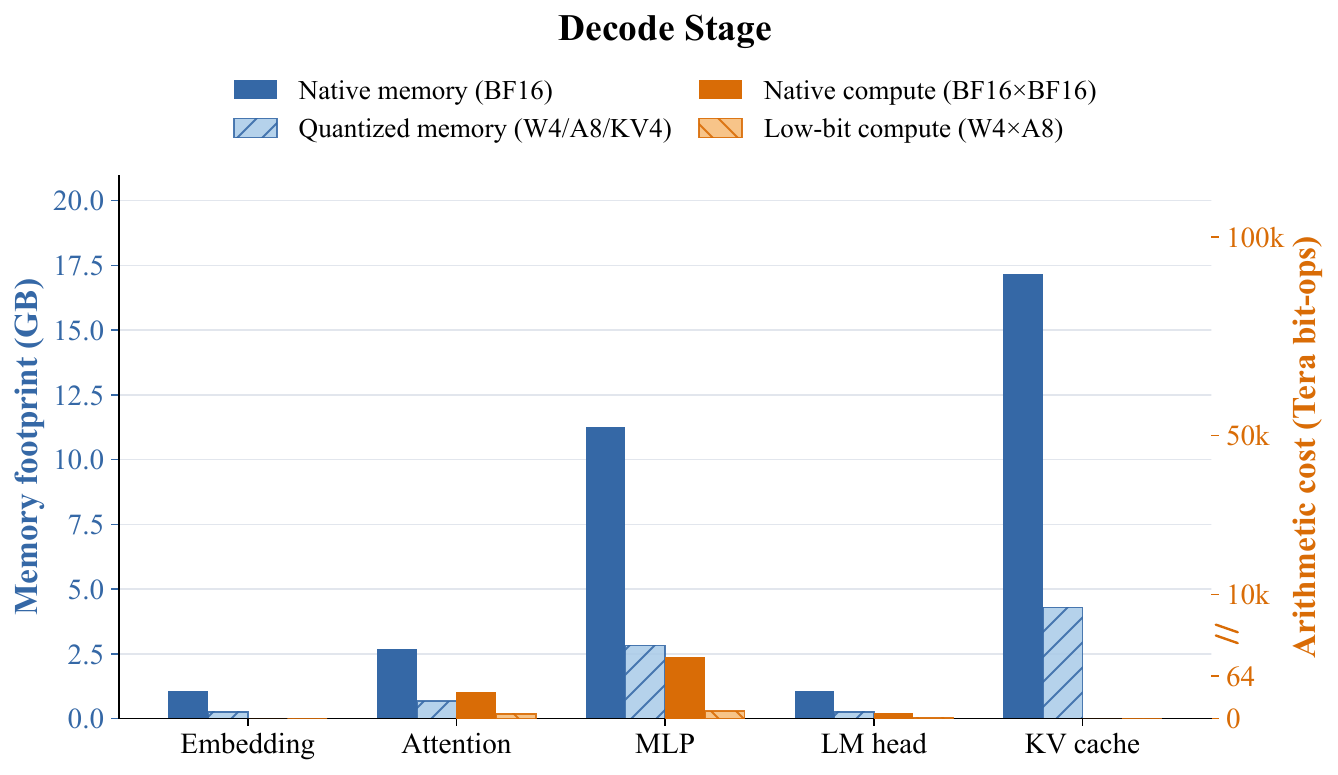}
\caption{
Memory and bit-width-aware compute costs for Llama-3.1-8B serving during prefill (left) and decode (right).
Prefill processes 4K-token prompts with a batch size of 8, while decode generates one token per sequence with a 4K-token cached context and a batch size of 32. In both configurations, W4/A8/KV4 quantization substantially reduces the memory footprint of attention, MLP, and KV cache, while lowering the arithmetic cost of transformer-block computation measured in TBitOPs\protect\footnotemark.
}
\label{fig:prefill_decode_memory_compute_costs}
\end{figure}

This subsection identifies the principal tensors quantized in LLMs and compares their statistical properties, lifetimes, computational roles, and deployment implications. We explain the quantization challenges associated with each tensor class. The Transformer architecture~\cite{attention2017} has become the dominant backbone of modern LLMs, as reflected in representative model families such as Llama~\cite{llama3herd2024}, Qwen~\cite{qwen2report2024}, and DeepSeek~\cite{deepseekv3report2024}. To understand which tensors provide the greatest deployment benefits when quantized, we first examine the inference-time memory footprint and bit-width-aware computational cost of a representative model, Llama-3.1-8B~\cite{llama3herd2024}. Figure~\ref{fig:prefill_decode_memory_compute_costs} summarizes the major model components during both the prefill and decode phases of autoregressive inference.

As shown in Figure~\ref{fig:prefill_decode_memory_compute_costs}, the prefill and decode phases exhibit different memory and computation profiles under the illustrated serving configurations. During prefill, the model processes the prompt tokens in parallel. MLP weights account for the largest memory footprint, while MLP and attention operations contribute most of the computational cost. Quantizing weights reduces their storage requirements, while quantizing both weights and activations enables lower-precision arithmetic in these operations. During decode, the model generates one new token per sequence at each step and reuses the stored keys and values from previous tokens. In the illustrated decode configuration, the KV cache is the largest memory component, making KV cache quantization particularly valuable for reducing memory usage, while MLP operations remain the main contributor to arithmetic cost.

\footnotetext{TBitOPs denotes tera bit operations ($10^{12}$ bit operations), a bit-width-aware compute metric that weights arithmetic operations by their numerical precision.}

These observations motivate three principal quantization targets: \emph{weights}, \emph{activations}, and \emph{KV caches}. They differ in both statistical properties and lifetime. Weights are static and can be quantized offline, intermediate activations are generated and consumed during the current forward pass, and KV states are generated online and retained for reuse across decoding steps. Each target therefore presents different requirements for quantization.

\subsubsection{Weights}
Weights are the static learnable parameters of an LLM, including the projection matrices in attention and feed-forward networks as well as other parameterized layers. For a linear layer, the formulation is
\begin{equation}
    \mathbf{Y}=\mathbf{X}\mathbf{W},
    \qquad
    \mathbf{X}\in\mathbb{R}^{N\times d_{\mathrm{in}}},
    \quad
    \mathbf{W}\in\mathbb{R}^{d_{\mathrm{in}}\times d_{\mathrm{out}}},
    \quad
    \mathbf{Y}\in\mathbb{R}^{N\times d_{\mathrm{out}}},
    \label{eq:linear_layer_weight}
\end{equation}
where $\mathbf{X}$, $\mathbf{W}$, and $\mathbf{Y}$ denote the input activations, weight matrix, and output activations, respectively. Here, $N$ is the total number of tokens across the batch, and $d_{\mathrm{in}}$ and $d_{\mathrm{out}}$ are the input and output feature dimensions. The defining runtime property of weights is their \emph{static} lifetime. Once a pretrained model is fixed, $\mathbf{W}$ does not depend on the input sequence and can therefore be analyzed, transformed, quantized, and packed before inference. Weight quantization reduces the storage required for model weights and the amount of data read from memory during inference. This is particularly useful when loading weights from memory is a major inference bottleneck.

\begin{figure}[t]
\centering
\includegraphics[width=0.8\linewidth]{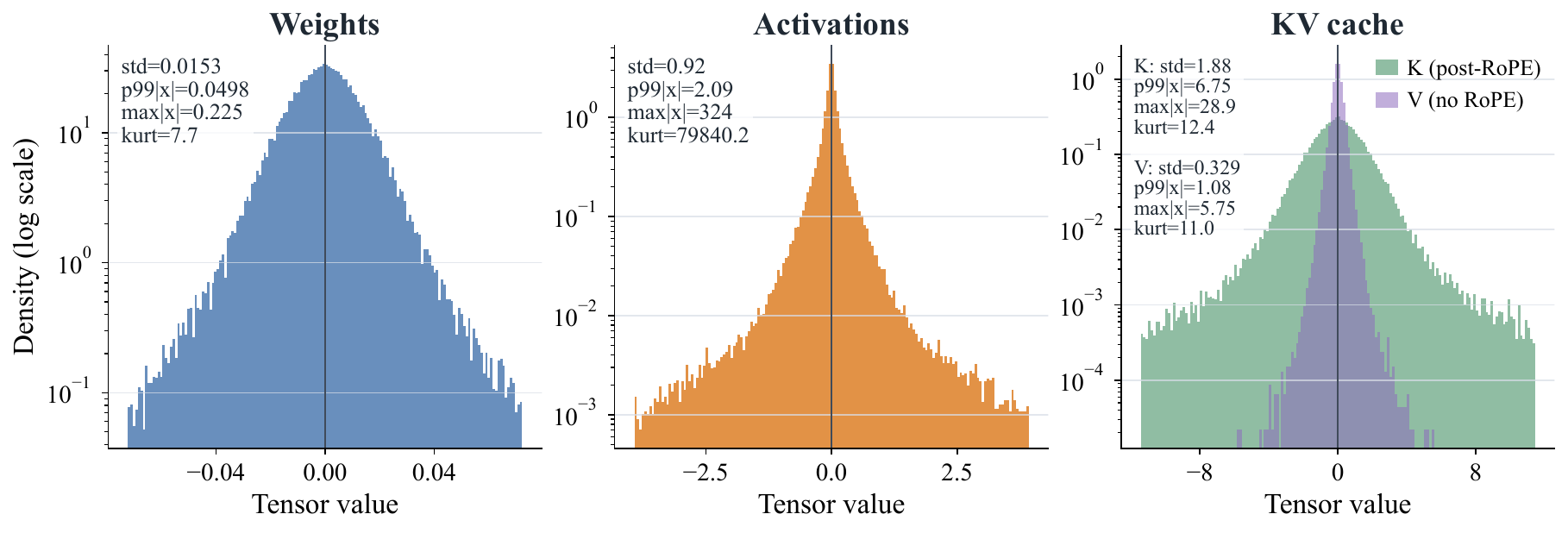}
\caption{
Value distributions of weights, activations, and KV cache in Llama-3.1-8B. Weights are relatively concentrated, activations exhibit heavy-tailed outliers, and K/V cache tensors show distinct scales and tail behaviors, highlighting the need for tensor-specific quantization designs.
}
\label{fig:quant_target_distribution}
\end{figure}

Statistically, LLM weights are generally more centered and smoother than activations, often exhibiting an approximately bell-shaped marginal distribution, as illustrated in Figure ~\ref{fig:quant_target_distribution}. This regularity partly explains why moderate-precision weight quantization is generally more robust than activation quantization. At very low bit widths, however, the impact of quantization also depends on the importance of individual weights. Prior studies ~\cite{septq2025,squeezellm2023} show that different weight elements can have highly nonuniform functional importance.  In particular, SpQR~\cite{spqr2023} identifies a small fraction of weights that are especially sensitive to quantization and preserves them in higher precision. SqueezeLLM~\cite{squeezellm2023} uses second-order sensitivity to guide nonuniform quantization and retains sensitive weights in a sparse high-precision component. OWQ~\cite{owq2023} identifies weight columns whose quantization sensitivity is amplified by activation outliers and selectively preserves them in higher precision. More generally, the effect of a weight perturbation depends not only on its magnitude but also on the corresponding input-activation statistics and the local sensitivity of the model computation.

Weight quantization is therefore primarily a sensitivity-control problem. Although weights are static and can be processed offline, quantization at very low bit widths must account for differences in sensitivity among individual weights and the influence of input activations on this sensitivity.

\subsubsection{Activations}
Activations are intermediate hidden states generated dynamically as an input sequence propagates through the network. Under the linear-layer notation $\mathbf{Y}=\mathbf{X}\mathbf{W}$ introduced above, the activation matrix $\mathbf{X}\in\mathbb{R}^{N\times d_{\mathrm{in}}}$ contains the intermediate representations consumed by the layer. When both weights and activations are quantized, the computation can be written as
\begin{equation}
    \widehat{\mathbf{Y}}
    =
    \mathcal{Q}_A(\mathbf{X})\mathcal{Q}_W(\mathbf{W}),
    \label{eq:quantized_linear_layer}
\end{equation}
where $\mathcal{Q}_A$ and $\mathcal{Q}_W$ denote quantization followed by dequantization for activations and weights, respectively, yielding numerical approximations of $\mathbf{X}$ and $\mathbf{W}$. This expression describes the approximated linear computation. Executing it with low-precision arithmetic additionally requires compatible operator implementations and hardware support. Unlike weights, activations are \emph{dynamic}, i.e., their values depend on the input sequence, token position, model layer, and intermediate state. They must therefore be quantized during inference rather than fully prepared offline. This online requirement makes activation quantization directly relevant to arithmetic throughput and activation bandwidth, while also imposing strict constraints on the additional computation and data movement introduced by quantization-related operations.

The primary statistical challenge is the presence of large activation outliers with different patterns across channels and tokens. As illustrated in Figure~\ref{fig:quant_target_distribution}, activations typically exhibit substantially wider and heavier-tailed distributions than weights, such that a small number of extreme values can dominate the quantization range assigned to the majority of values. Importantly, these outliers exhibit both channel-wise and token-wise structure. SmoothQuant~\cite{smoothquant2022} observes that a small subset of channels consistently carries large activation magnitudes across tokens, indicating persistent channel-wise outliers. DuQuant~\cite{duquant2024} further distinguishes these relatively stable normal outliers from massive outliers, whose magnitudes can be substantially larger but occur only in a small subset of tokens. Such massive values are particularly prominent at the inputs to certain operators, including FFN down-projection layers. PrefixQuant~\cite{prefixquant2024} provides a complementary token-level observation that outlier tokens frequently appear at initial positions and may also correspond to particular low-semantic tokens, such as periods, quotation marks, or newline characters.

These observations show that activation quantization is not governed by a single global dynamic range. Instead, its difficulty varies jointly across channels, tokens, layers, and input sequences. Activation quantization can therefore be viewed primarily as a \emph{dynamic-range and outlier-management problem} under strict online-execution constraints.

\subsubsection{KV Cache}
The KV cache is an increasingly important quantization target for efficient autoregressive inference. Given the activation matrix $\mathbf{X}$, each attention layer produces keys and values through linear projections,
\begin{equation}
    \mathbf{K}=\mathbf{X}\mathbf{W}_K,
    \qquad
    \mathbf{V}=\mathbf{X}\mathbf{W}_V,
    \label{eq:kv_projection}
\end{equation}
where $\mathbf{W}_K,\mathbf{W}_V\in\mathbb{R}^{d_{\mathrm{in}}\times Hd_h}$, $H$ denotes the number of key--value heads, and $d_h$ is the dimension of each head. For a batch of $B$ sequences with current context length $T$, the cached tensors at layer $\ell$ can be represented as
\begin{equation}
    \mathbf{K}_\ell^{\mathrm{cache}},
    \mathbf{V}_\ell^{\mathrm{cache}}
    \in
    \mathbb{R}^{B\times H\times T\times d_h}.
    \label{eq:kv_cache_shape}
\end{equation}
The KV cache differs from ordinary activations primarily in its lifetime. Although keys and values are dynamically generated from the current input, they remain resident after generation so that subsequent decoding steps can reuse them without recomputing the corresponding projections. Across $L$ layers, the cache size scales as
$\mathcal{O}(2LBHTd_h)$ and therefore grows linearly with both sequence length and batch size. Moreover, previously cached states are repeatedly read as each new token attends to the existing context. Consequently, KV cache capacity and memory bandwidth can become major bottlenecks in long-context inference, large-batch serving, and concurrent-request workloads even after model weights have been compressed.

The statistical properties of keys and values also differ. As illustrated in Figure~\ref{fig:quant_target_distribution}, they exhibit different dynamic ranges and outlier patterns. KIVI~\cite{kivi2024} observes that key caches contain a small number of channels with persistently large magnitudes, whereas value caches do not exhibit an equally pronounced channel-wise outlier pattern. Within the cache, magnitudes also vary across channels and tokens. SKVQ~\cite{skvq2024} shows that sharing quantization parameters among channels with substantially different ranges can cause large-magnitude channels to dominate the quantization range, reducing precision for smaller values. KVQuant~\cite{kvquant2024} further identifies sparse outliers that expand the quantization ranges of individual channels or tokens. These observations indicate that quantization difficulty depends on both the tensor being quantized and the elements grouped together.

Positional encoding introduces an additional distinction between keys and values. In commonly used RoPE-based attention, rotary positional embeddings (RoPE)~\cite{roformer2021} are applied to queries and keys but not to values. KVQuant~\cite{kvquant2024} shows that RoPE alters key distributions across channels, motivating quantization before RoPE. RotateKV~\cite{rotatekv2025} further observes that RoPE reduces the consistency of key magnitudes within individual channels across token positions, which can weaken the effectiveness of outlier-aware rotations. The point at which keys are quantized therefore affects the statistical structure available to the quantizer.

Unlike transient activations, quantized KV states remain stored and are repeatedly reused across subsequent decoding steps. The same approximation errors can therefore affect attention computations for multiple subsequent tokens. Errors in keys affect attention scores, while errors in values affect the representations aggregated using the attention weights. KV cache quantization is thus primarily a persistent-state memory and bandwidth problem, with numerical challenges shaped by the different statistical and functional properties of keys and values.

\begin{figure}[!t]
\centering
\includegraphics[width=\textwidth]{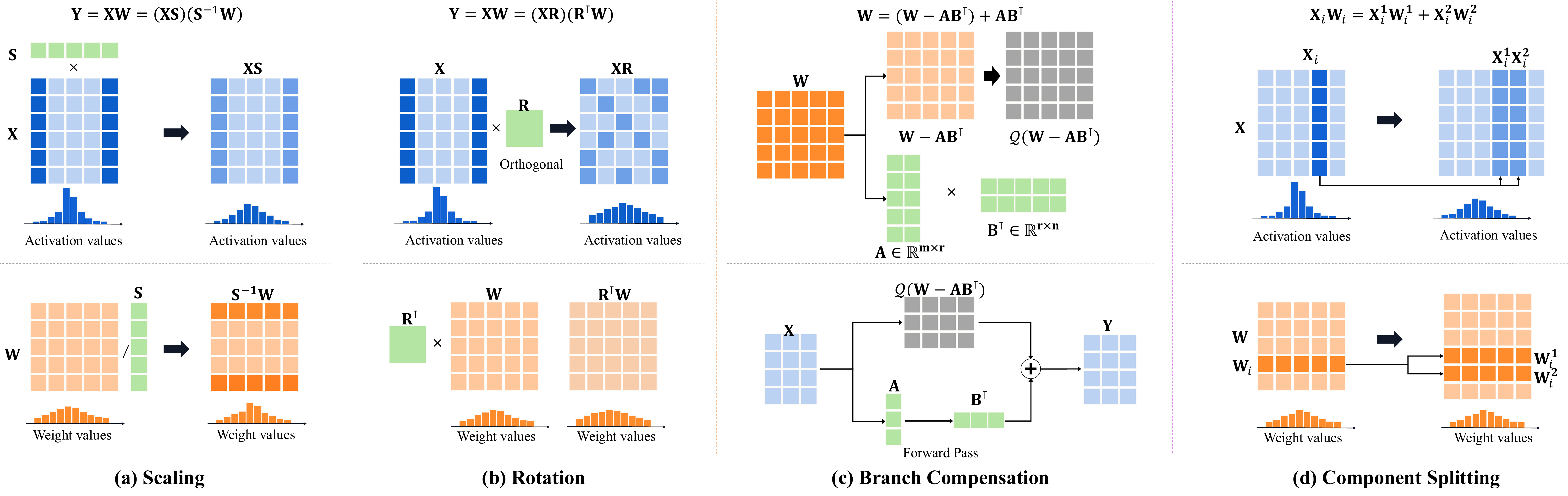}
\caption{Representative quantization transformations for LLMs. (a) Scaling redistributes numerical magnitudes between activations and weights. (b) Rotation redistributes concentrated magnitudes across coordinates. (c) Branch compensation combines a low-bit backbone with a compact auxiliary path that retains structured components or approximates quantization error. (d) Component splitting replaces a difficult component with multiple lower-magnitude components whose contributions are recombined.}
\label{fig:quantization_transformations}
\end{figure}

\subsection{Quantization Transformations}
Once the quantization target is specified, a key design consideration is whether to transform its values to facilitate low-bit approximation. As discussed in Section~\ref{subsec:quantization_target}, weights, activations, and KV cache states may exhibit pronounced range imbalance, outliers, or differences in quantization sensitivity. Directly quantizing values with these properties can lead to poor use of the available quantization levels and large errors in certain channels or values.
Quantization transformations make values easier to quantize by adjusting their distributions to reduce range imbalance and the impact of outliers. Some methods also use auxiliary branches to compensate for quantization errors. As summarized in Figure~\ref{fig:quantization_transformations}, we organize representative approaches into four categories: \emph{scaling and shifting}, \emph{rotation}, \emph{branch compensation}, and \emph{component splitting}.

\subsubsection{Scaling and Shifting}
Scaling and shifting reshape channel-wise distributions through equivalent reparameterization. Consider a linear layer with bias, $\mathbf{Y}=\mathbf{X}\mathbf{W}+\mathbf{1}\mathbf{b}^{\top}$. Let $\mathbf{S}=\operatorname{diag}(s_1,\ldots,s_d)$ be an invertible diagonal scaling matrix and $\mathbf{c}\in\mathbb{R}^{d}$ a channel-wise offset. The activations, weights, and bias are reparameterized as
\begin{equation}
    \widetilde{\mathbf{X}}
    =
    (\mathbf{X}-\mathbf{1}\mathbf{c}^{\top})\mathbf{S},
    \qquad
    \widetilde{\mathbf{W}}
    =
    \mathbf{S}^{-1}\mathbf{W},
    \qquad
    \widetilde{\mathbf{b}}
    =
    \mathbf{b}+\mathbf{W}^{\top}\mathbf{c}.
    \label{eq:scaling_shifting_reparameterization}
\end{equation}
This reparameterization preserves the full-precision computation, satisfying $\mathbf{Y}=\widetilde{\mathbf{X}}\widetilde{\mathbf{W}}+\mathbf{1}\widetilde{\mathbf{b}}^{\top}$. Although equivalent in full precision, the original and transformed representations can exhibit different quantization errors.

For scaling alone, setting $\mathbf{c}=\mathbf{0}$ yields
\begin{equation}
    \mathbf{X}\mathbf{W}
    =
    (\mathbf{X}\mathbf{S})
    (\mathbf{S}^{-1}\mathbf{W}).
    \label{eq:scaling_equivalence}
\end{equation}
Scaling redistributes channel-wise magnitude between activations and weights. Channels with unusually large activation ranges can be reduced in magnitude in $\mathbf{X}\mathbf{S}$, while the reciprocal factors are absorbed into $\mathbf{S}^{-1}\mathbf{W}$. This mechanism is particularly effective for LLM activations, whose outliers are often concentrated in a small number of persistent channels. Since weights are static during inference, the corresponding weight-side transformation can usually be applied offline, while activation-side factors can often be folded into adjacent normalization or linear operators. SmoothQuant is a representative example, selecting channel-wise factors from activation and weight statistics to migrate part of the activation difficulty to weights and enable efficient W8A8 inference~\cite{smoothquant2022}. AWQ uses activation statistics to identify salient weight channels and applies equivalent scaling to reduce their weight-only quantization error~\cite{awq2023}. OmniQuant further learns equivalent transformations together with other quantization parameters through calibration~\cite{omniquant2023}.

While scaling adjusts the width of each channel's distribution, shifting adjusts its center. To illustrate shifting alone, we set $\mathbf{S}=\mathbf{I}$ in Eq.~(\ref{eq:scaling_shifting_reparameterization}). Here, $\mathbf{I}$ denotes the $d\times d$ identity matrix, and the transformed activations become $\widetilde{\mathbf{X}}=\mathbf{X}-\mathbf{1}\mathbf{c}^{\top}$. The resulting output change is compensated by adjusting the bias to $\widetilde{\mathbf{b}}=\mathbf{b}+\mathbf{W}^{\top}\mathbf{c}$. Shifting therefore preserves the corresponding full-precision linear computation and can improve the utilization of symmetric quantization levels when activation distributions are substantially displaced from zero. Scaling and shifting can thus be combined to adjust both the width and center of channel-wise distributions. For example, Outlier Suppression+~\cite{outliersuppressionplus2023} centers each activation channel using the midpoint of its observed minimum and maximum values, combining shifting with scaling to address activation asymmetry and channel-wise range imbalance. OmniQuant~\cite{omniquant2023} jointly learns channel-wise shifting and scaling parameters through block-wise reconstruction. In practice, scaling is often easier to deploy because multiplicative factors can be folded into static weights or normalization gains, whereas shifting additionally requires the additive compensation term to be absorbed by the surrounding computation graph.

Channel-wise scaling and shifting operate independently on each channel, limiting their ability to exploit cross-channel correlations. Extending diagonal scaling to general invertible matrices with off-diagonal entries allows channels to be linearly combined, thereby expanding the space of equivalent transformations for quantization optimization. AffineQuant learns invertible transformations that capture interactions across channels~\cite{affinequant2024}, while FlatQuant combines learnable transformations with structured decomposition and efficient kernel realization~\cite{flatquant2024}. More recent approaches further enlarge the space of adaptive equivalent transformations~\cite{d2quant2026,adaptive_transformation_ptq2025}. Such generalizations provide greater flexibility in reshaping quantization-sensitive distributions, although they may introduce additional optimization and deployment complexity.
\subsubsection{Rotation}

Rotation mixes channels through an orthogonal change of basis, redistributing numerical magnitudes across coordinates while preserving Euclidean norms. Let $\mathbf{R}\in\mathbb{R}^{d\times d}$ be an orthogonal matrix satisfying
\begin{equation}
    \mathbf{R}^{\top}\mathbf{R}
    =
    \mathbf{R}\mathbf{R}^{\top}=
    \mathbf{I}.
    \label{eq:orthogonal_constraint}
\end{equation}
For a row vector $\mathbf{x}\in\mathbb{R}^{1\times d}$ and a linear layer $\mathbf{Y}=\mathbf{X}\mathbf{W}$, orthogonality gives
\begin{equation}
    \|\mathbf{x}\|_2
    =
    \|\mathbf{x}\mathbf{R}\|_2,
    \qquad
    \mathbf{X}\mathbf{W}
    =
    (\mathbf{X}\mathbf{R})
    (\mathbf{R}^{\top}\mathbf{W}).
    \label{eq:rotation_equivalence}
\end{equation}
The full-precision linear computation is therefore preserved, while concentrated numerical energy can be spread across multiple coordinates. This redistribution can reduce the dominance of outlier channels and produce representations that are more compatible with low-bit quantization.

This principle has been applied to increasingly broad quantization targets. QuIP introduces incoherence processing through random orthogonal transformations for ultra-low-bit weight quantization~\cite{quip2023}, while QuaRot extends Hadamard-based rotations to weights, activations, and KV caches for end-to-end low-bit inference~\cite{quarot2024}. These approaches use fixed transformations to spread concentrated energy without model-specific optimization. For dynamically generated KV caches, related transformations have also been explored to preserve useful information under low-bit representations. SAW-INT4 combines lightweight block-diagonal Hadamard transformations with paged memory layouts and fused attention kernels~\cite{sawint42026}. The application scope further extends beyond standard Transformer LLMs. Quamba applies Hadamard-based transformations to selective state-space models~\cite{quamba2025}, while MQuant employs rotation-based redistribution for multimodal LLM quantization~\cite{mquant2025}.

Across these applications, a central design choice is how to construct a transformation suited to the distributions being quantized. Fixed random orthogonal matrices and Hadamard transforms promote incoherence, whereas learned rotations adapt the coordinate system to calibration data and quantization settings. SpinQuant replaces fixed transformations with learned orthogonal matrices optimized for low-bit accuracy~\cite{spinquant2024}. DFRot further incorporates massive activations into rotation optimization to address both conventional outliers and extreme activation responses~\cite{dfrot2025}. As learning the transformation introduces additional preparation costs, DartQuant reduces the calibration and memory requirements of learned orthogonal transformations~\cite{dartquant2025}.

Besides choosing whether to learn a rotation, a method must determine how many channels to mix together. A dense $d\times d$ rotation can mix all $d$ channels, whereas a block-wise rotation divides them into groups and applies a separate orthogonal matrix within each group. If each group contains $b$ channels, where $b$ divides $d$, direct dense multiplication requires $\mathcal{O}(db)$ operations per vector rather than $\mathcal{O}(d^2)$ for a full dense rotation. Smaller blocks therefore reduce this computation, but each rotation can spread outliers only within its own block. Block size thus controls the trade-off between computation and the scope of channel mixing.
DuQuant combines block-wise rotations with structured channel redistribution to balance activation outliers across quantization blocks~\cite{duquant2024}, while RUQuant constructs block-wise orthogonal transformations to better align weight and activation distributions with low-bit quantization~\cite{ruquant2026}.

With block-wise rotations, the assignment of channels to blocks also becomes important. Within the broader family of orthogonal transformations, channel permutation provides a simple way to adjust this assignment by reordering coordinates without mixing their numerical values. Although it does not change the values themselves, it changes which channels share a quantization group or hardware tile and can therefore affect the range that each group must represent. RPTQ exploits this property by clustering and reordering activation channels with similar ranges so that they can share quantization parameters more effectively~\cite{rptq2023}. DuQuant incorporates permutation into its block-wise rotation pipeline to redistribute outliers across quantization blocks~\cite{duquant2024}. Channel reordering thus provides an additional design choice within rotation-based approaches, linking distribution shaping to quantization granularity.

Rotation-based approaches can also incorporate other mechanisms that address distributional properties beyond the concentration of numerical energy. OSTQuant jointly employs orthogonal and scaling transformations and evaluates their use of the available quantization space~\cite{ostquant2025}. BASE-Q complements rotation with bias correction and asymmetric scaling to address channel-mean mismatch and clipping-induced information loss~\cite{baseq2025}. Such combinations can further extend to precision allocation. For example, RoMeo combines rotational redistribution with system-aware precision allocation across token and channel dimensions~\cite{romeo2026}.

The practical benefit of these methods ultimately depends on both the resulting quantization quality and the cost of integrating the transformations into inference. Weight-side rotations can often be absorbed offline, whereas transformations of activations or dynamically generated states may require online execution, depending on their placement relative to nonlinearities, normalization, and attention operations. Rotation design therefore requires considering which tensors are quantized, how the rotation is constructed, and how much additional computation it introduces during inference.

\subsubsection{Branch Compensation}
Branch compensation represents a quantized operator as a low-bit backbone together with a compact auxiliary branch. The auxiliary branch retains components that are difficult to represent at low precision or approximates errors introduced by quantization, thereby reducing the approximation error of the combined representation.
The auxiliary branch is commonly parameterized in low-rank form. 
For a weight matrix
$\mathbf{W}\in\mathbb{R}^{d\times m}$, let
$\mathbf{A}\in\mathbb{R}^{d\times r}$ and
$\mathbf{B}\in\mathbb{R}^{m\times r}$ with
$r\ll\min(d,m)$. The weight can be decomposed as
\begin{equation}
    \mathbf{W}
    =
    \underbrace{
    \left(
        \mathbf{W}-\mathbf{A}\mathbf{B}^{\top}
    \right)
    }_{\text{backbone}}
    +
    \underbrace{
    \mathbf{A}\mathbf{B}^{\top}
    }_{\text{auxiliary branch}}.
    \label{eq:low_rank_branch_decomposition}
\end{equation}
Quantizing the backbone while retaining the auxiliary branch yields the following weight approximation:
\begin{equation}
    \widehat{\mathbf{W}}
    =
    \mathcal{Q}
    \left(
        \mathbf{W}-\mathbf{A}\mathbf{B}^{\top}
    \right)
    +
    \mathbf{A}\mathbf{B}^{\top}.
    \label{eq:branch_compensation}
\end{equation}
For an input $\mathbf{X}$, the corresponding output consists of a low-bit main path and a lightweight correction path,
$\mathbf{X}\widehat{\mathbf{W}} = \mathbf{X}\mathcal{Q}(\mathbf{W}-\mathbf{A}\mathbf{B}^{\top}) +(\mathbf{X}\mathbf{A})\mathbf{B}^{\top}$.

The auxiliary branch can be constructed using two common strategies. In \emph{pre-quantization branch extraction}, a structured component is separated before quantization so that the remaining backbone is easier to quantize. In \emph{post-quantization error reconstruction}, the auxiliary branch approximates the residual error left by an already quantized backbone. Although the latter does not directly reshape the original weight distribution, both strategies share the same representation principle, i.e., difficult information is separated from the low-bit main path and represented through a compact additive branch. Specifically, FBQuant incorporates a learned low-rank branch into the quantization process through a feedback mechanism. This mechanism subtracts the branch from the original weights before quantization and adds it back afterward. The branch parameters are optimized through layer-wise output reconstruction, allowing the backbone quantization to adapt to the learned decomposition~\cite{fbquant2025}. ODLRI constructs an initial low-rank component to capture weights associated with outlier activation channels, then quantizes the remaining backbone and jointly refines both components~\cite{odlri2025}. Joint optimization is also explored in LRC, which optimizes quantized weights together with full-precision low-rank corrections for W4A4 quantization~\cite{lowrankcorrection2024}, and CALDERA, which jointly optimizes the quantized backbone and low-rank component~\cite{caldera2024}. For post-quantization error reconstruction, ZeroQuant-V2 uses truncated SVD to approximate weight quantization errors with a low-rank correction~\cite{zeroquantv22023}. LQER combines low-rank error reconstruction with activation-induced scaling to emphasize directions that are important to layer outputs~\cite{lqer2024}, while QERA derives low-rank corrections using activation-aware output reconstruction rather than weight error alone~\cite{qera2024}. ASER further combines activation smoothing with low-rank reconstruction to compensate for residual quantization error~\cite{aser2025}. The effectiveness of a low-rank branch also depends on how its parameters are determined. RILQ uses reconstruction objectives designed to reduce sensitivity to the chosen rank under sub-4-bit quantization~\cite{rilq2025}, while SERQ uses activation and weight saliency to guide the branch toward more quantization-sensitive components~\cite{serq2026}. The errors being compensated can also extend beyond quantization. SLiM uses low-rank adapters to compensate for errors from joint quantization and structured sparsity~\cite{slim2025}. Beyond low-rank branches, Quantization without Tears uses lightweight linear compensation modules whose parameters are determined analytically~\cite{qwt2025}.

Branch compensation trades correction capacity against deployment overhead. Increasing branch complexity can recover more quantization error, but also introduces additional parameters, memory traffic, and computation. Branch compensation is therefore most attractive when the difficult component is sufficiently structured to be captured by a small auxiliary path and when the additional computation can be efficiently fused or scheduled with the low-bit backbone.

\subsubsection{Component Splitting}
Component splitting decomposes a difficult channel, token, or vector into multiple lower-magnitude components that are quantized separately. Unlike branch compensation, the resulting components remain within the main low-bit computation rather than forming an additional correction path. Their contributions are recombined so that the original full-precision computation is preserved.
For channel splitting, consider a linear layer $\mathbf{Y}=\mathbf{X}\mathbf{W}$ and an input channel $i$. Let this channel be replaced by $K$ sub-channels with coefficients $\alpha_1,\ldots,\alpha_K$ satisfying $0<\alpha_j<1$ and $\sum_{j=1}^{K}\alpha_j=1$. A simple splitting construction is
\begin{equation}
    \widetilde{\mathbf{X}}_{:i_j}
    =
    \alpha_j \mathbf{X}_{:i},
    \qquad
    \widetilde{\mathbf{W}}_{i_j:}
    =
    \mathbf{W}_{i:},
    \qquad
    j=1,\ldots,K,
    \label{eq:channel_splitting_construction}
\end{equation}
where the activation channel is divided across the sub-channels and the corresponding weight row is replicated. Their aggregate contribution remains unchanged:
\begin{equation}
    \sum_{j=1}^{K}
    \widetilde{\mathbf{X}}_{:i_j}
    \widetilde{\mathbf{W}}_{i_j:}
    =
    \mathbf{X}_{:i}\mathbf{W}_{i:}.
    \label{eq:channel_splitting_equivalence}
\end{equation}
Thus, splitting preserves the full-precision function while reducing the magnitude of each individual activation component. Equal splitting corresponds to $\alpha_j=1/K$, while adaptive schemes can assign different numbers of components or coefficients according to channel magnitude, outlier severity, or quantization sensitivity. The key benefit is that an extreme value or high-dynamic-range component is replaced by several easier-to-quantize components. The same principle can be applied beyond activation channels to weight components, tokens, or vectors, provided that their contributions can be recombined consistently after quantization.

Outlier channel splitting is an early example of identity-preserving channel expansion, duplicating outlier channels and distributing their magnitudes across the copies to reduce quantization difficulty without retraining~\cite{ocs2019}. QLLM adapts this idea to LLMs through adaptive channel reassembly.  Outlier activation channels are first decomposed into lower-magnitude sub-channels and then reorganized to retain an efficient execution structure~\cite{qllm2024}. Bit-by-Bit incorporates rounding-aware channel splitting into progressive ultra-low-bit quantization-aware training to mitigate outlier-induced errors at aggressive precision~\cite{bitbybit2026}. Related approaches use separation rather than direct duplication to isolate difficult components. SplitQ separates modality-specific outlier channels in vision-language models and applies tailored transformations to the resulting groups~\cite{splitq2026}. Although its mechanism differs from conventional channel duplication, it follows the broader principle of separating components with different distribution characteristics before low-bit encoding. Component splitting can also be applied to dynamic states. Shift-and-Sum selectively duplicates value tokens with large attention contributions, applies compensating shifts to the duplicated values, and redistributes the corresponding attention weights so that their contributions can be aggregated after quantization~\cite{shift_sum_quant2026}. This extends the splitting principle from static channel representations to token-level structures in attention.

For constructions that duplicate channels or tokens, the main trade-off is between quantization accuracy and representation expansion. Splitting can reduce the quantization difficulty of a small number of dominant components, but excessive expansion increases tensor dimensions, memory traffic, arithmetic cost, and indexing complexity. Practical methods therefore apply splitting selectively to sparse outlier channels, tokens, or other difficult components so that the improvement in low-bit representation outweighs the additional execution overhead.

\begin{figure}[!t]
\centering
\includegraphics[width=0.8\textwidth]{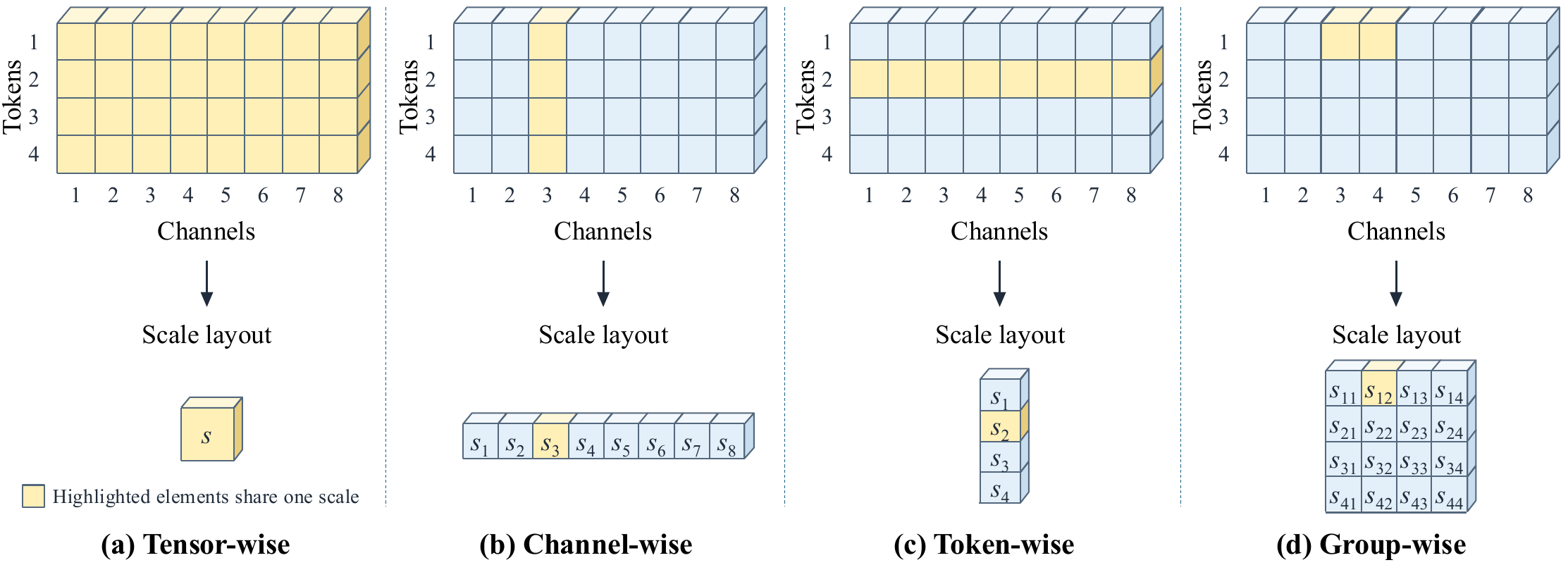}
\caption{Illustration of quantization granularity and metadata sharing. The same token–channel matrix is partitioned using (a) tensor-wise, (b) channel-wise, (c) token-wise, and (d) group-wise quantization. Each outlined region shares one scale, and the arrays below illustrate the corresponding scale layouts. Highlighted regions are matched to their associated scales. Group-wise quantization is illustrated using within-token groups of two adjacent channels. Scales represent shared metadata, while the bit width is held fixed across all panels.}
\label{fig:quantization_granularity}
\end{figure}

\subsection{Quantization Granularity}
With the quantization target and transformations specified, the next representation choice is which values share quantization parameters. Values within each quantization unit share quantization parameters, such as scales and zero points. Quantization granularity therefore determines both the statistical scope over which the representation adapts to the data and the amount of metadata required to interpret the resulting low-bit values. The main trade-off is between representation flexibility and implementation efficiency. Finer granularity allows quantization parameters to adapt to more localized distributions, reducing the impact of outliers and range differences across channels or tokens. However, it also increases metadata storage, parameter accesses, indexing complexity, and kernel overhead. Coarser granularity provides more regular storage and computation but requires a wider range of values to share the same quantization configuration. The preferred granularity consequently depends on the target tensor, its distribution, the representation family, and the deployment platform. As illustrated in Figure \ref{fig:quantization_granularity}, we organize quantization granularity into four categories, namely \emph{tensor-wise}, \emph{channel-wise}, \emph{token-wise}, and \emph{group-wise} quantization. 

\subsubsection{Tensor-Wise}
Tensor-wise quantization shares a single quantization configuration across an entire tensor. It minimizes metadata and indexing overhead and naturally matches regular hardware execution. However, the shared parameters must accommodate the range of the entire tensor, limiting adaptation to local distribution variations. Tensor-wise quantization is therefore most effective when value ranges are similar across different parts of the tensor or when the numerical representation provides sufficient dynamic range.

For low-bit integer quantization, a small number of extreme values can determine the global range and leave much of the available code space poorly utilized. This issue is particularly pronounced for LLM activations with persistent channel-wise outliers. SmoothQuant illustrates this trade-off. While per-tensor activation quantization is attractive for efficient INT8 execution, activation outliers make coarse scale sharing difficult, motivating equivalent channel-wise scaling that redistributes the range between activations and weights before quantization~\cite{smoothquant2022}. This example also shows that coarse granularity can become more practical when combined with an appropriate distribution transformation.

Tensor-wise scaling is generally more viable for low-bit floating-point representations because exponent bits provide a wider dynamic range than fixed-point formats at comparable precision. Early FP8 studies introduce E4M3 and E5M2 formats and demonstrate that their exponent structure substantially improves tolerance to wide variations in magnitude and outliers~\cite{fp8formats2022,fp8power2022}. Subsequent work shows that per-tensor activation scaling can be effective for FP8 post-training quantization and large-model training, while weights may still benefit from finer-grained scaling~\cite{fp8ptq2024,fp8lm2023,fp8llm2024}.

Tensor-wise quantization thus represents the coarse-grained end of the granularity spectrum. It offers minimal metadata and highly regular execution, but provides limited adaptation to local distribution variations~\cite{smoothquant2022}. At aggressive precision, especially for integer activations, it is combined with smoothing, rotation, clipping, or other distribution-shaping techniques, whereas representations with larger intrinsic dynamic range can tolerate tensor-wise sharing more easily. 

\subsubsection{Channel-Wise}
Channel-wise quantization assigns independent quantization parameters to different output, input, or hidden channels, allowing each channel to adapt to its own numerical range and distribution. Compared with tensor-wise quantization, it better captures channel-dependent variations in scale, outlier magnitude, and quantization sensitivity while introducing only moderate metadata overhead. This granularity is widely used for weights and is also useful for activations and KV cache states with substantial differences in value distributions across channels.

For weights, channel-wise quantization commonly assigns an independent scale to each output channel while sharing it across the corresponding input dimensions. LLM.int8() adopts this granularity for its low-precision weight representation, pairing output-channel weight scales with token-wise activation scales and applying their products during output dequantization~\cite{llmint82022}. GPTQ uses uniform asymmetric quantization with separate parameters for each output channel in its standard experimental setting, and compensates for quantization errors by updating the remaining unquantized weights using approximate second-order information~\cite{gptq2022}.

For activations, channel-wise quantization is particularly effective when outliers are concentrated in a small number of persistent feature dimensions. Its execution, however, can be less regular than token-wise quantization because channel-dependent scales may interact with the reduction dimension of matrix multiplication and introduce additional scaling or dequantization overhead. OutlierTune mitigates this cost by folding activation-side scales into the weights and symmetrizing channel ranges, retaining much of the benefit of per-channel activation quantization while reducing runtime overhead~\cite{outliertune2024}.

Channel-wise granularity is also important for KV cache quantization, where keys and values exhibit different distribution characteristics. KIVI observes persistent feature-wise outliers in key states and therefore applies per-channel quantization to keys, while quantizing values per-token to accommodate variation across sequence positions~\cite{kivi2024}. KVQuant similarly adopts per-channel key quantization and applies it before rotary positional embedding, where the channel structure is more stable, together with nonuniform quantization and explicit outlier handling~\cite{kvquant2024}. These methods illustrate that even tensors within the same attention module may benefit from different granularities.

Channel-wise quantization provides a useful middle ground between coarse tensor-wise sharing and finer-grained partitioning. It captures persistent differences in value distributions across channels with relatively modest metadata cost, but becomes less attractive when substantial variation remains within each channel or when the target kernels favor more regular fixed-size or token-oriented partitions. In such cases, group-wise or token-wise quantization may provide a better trade-off between accuracy and efficiency.

\subsubsection{Token-Wise}
Token-wise quantization assigns independent quantization parameters to individual token vectors. It is primarily used for activations and KV cache states, whose numerical ranges can vary substantially across input sequences, token positions, and decoding steps.
Because these tensors are generated online, token-wise parameters are typically estimated dynamically during inference. This allows the quantizer to adapt to token-dependent variation more effectively than tensor-wise sharing, but introduces additional scale computation, metadata management, and kernel complexity. Its practical value therefore depends on whether these operations can be efficiently fused into the surrounding low-bit computation.

ZeroQuant adopts token-wise activation quantization together with group-wise weight quantization, allowing activation quantization parameters to adapt to the value range of each token~\cite{zeroquant2022}. QuaRot~\cite{quarot2024} and DuQuant~\cite{duquant2024} also use token-wise activation quantization, adopting symmetric and asymmetric schemes, respectively, to quantize the transformed activations. For KV caches, KIVI applies token-wise quantization to values to accommodate differences in their ranges across tokens~\cite{kivi2024}. KVQuant similarly combines per-channel key quantization with per-token value quantization, computing value scaling factors and outlier thresholds online for each token~\cite{kvquant2024}. These methods illustrate that granularity should be selected according to the statistical structure of each dynamic state rather than uniformly across the attention cache.

Token-wise quantization is well suited to dynamic tensors whose distributions vary across sequence positions. Its main cost is that quantization parameters must be computed and managed online, making efficient fusion and runtime support particularly important.

\subsubsection{Group-Wise}
Group-wise quantization partitions a tensor into small groups and assigns an independent quantization configuration to each group. It is particularly common in low-bit weight quantization, where each group typically stores its own scale and, when required, additional metadata such as a zero point or clipping threshold. The group size directly controls the trade-off between local adaptation and implementation overhead. Smaller groups better match local variations in magnitude and outlier structure, but require more metadata and more frequent parameter loading. Larger groups reduce storage and indexing overhead and generally map more naturally to regular low-bit kernels, but force values with greater differences in magnitude to share the same quantization parameters. Group formation is therefore also important. Groups may follow contiguous memory regions, input or output channels, vectors, or hardware-aligned blocks.

Group-wise quantization has become a common choice for low-bit LLM weights. ZeroQuant combines group-wise weight quantization with token-wise activation quantization~\cite{zeroquant2022}, while GPTQ demonstrates that group-wise 3--4-bit weights can retain high accuracy when combined with second-order error compensation~\cite{gptq2022}. AWQ further improves group-wise weight quantization through activation-aware scaling~\cite{awq2023}. FineQuant explicitly studies the effect of group size together with efficient GPU kernels, illustrating that granularity affects both reconstruction quality and inference throughput~\cite{finequant2023}. Similar observations are reported in analyses of low-bit scaling behavior, where small independently quantized blocks are found to be particularly effective at aggressive precision~\cite{case4bit2022}. The same granularity principle extends beyond conventional scalar quantization. AQLM ~\cite{aqlm2024} and VPTQ ~\cite{vptq2024} operate on small weight vectors or blocks and encode them through learned codebooks rather than independent scalar levels. Although their encoding differs from conventional scalar quantization, the granularity principle still applies. It specifies which weights share quantization parameters, including codebooks and scales. Recent work also emphasizes the interaction between grouping and system realization. FineQ co-designs fine-grained grouping, outlier handling, and accelerator support~\cite{fineq2025}, while Two-Stage Grid Optimization refines group-wise quantization scales around GPTQ-style reconstruction~\cite{tsgo2026}. These studies show that group size, metadata layout, scale selection, and kernel support should be considered jointly rather than treating group-wise quantization as a fixed configuration.

Group-wise quantization provides a practical middle ground between coarse parameter sharing and highly fine-grained adaptation. Its main limitation is the growing metadata and indexing overhead as groups become smaller or more irregular, which can partially offset the memory and bandwidth benefits of low-bit storage.

\subsection{Quantization Mapping}
Quantization mapping specifies how an input scalar or vector is mapped to a quantized value. Different mappings use different sets of representable values, such as uniformly spaced levels, exponent-based levels, learned codebook entries, or combinations of binary components. The spacing and arrangement of these values affect approximation accuracy and the computations required during inference. In the following subsections, we organize quantization mappings into eight categories: \emph{integer}, \emph{floating point}, \emph{logarithmic}, \emph{binary and ternary}, \emph{complex-domain}, \emph{scalar codebook}, \emph{vector codebook}, and \emph{bit-plane} mappings.

\begin{figure}[!t]
\centering
\includegraphics[width=0.75\textwidth]{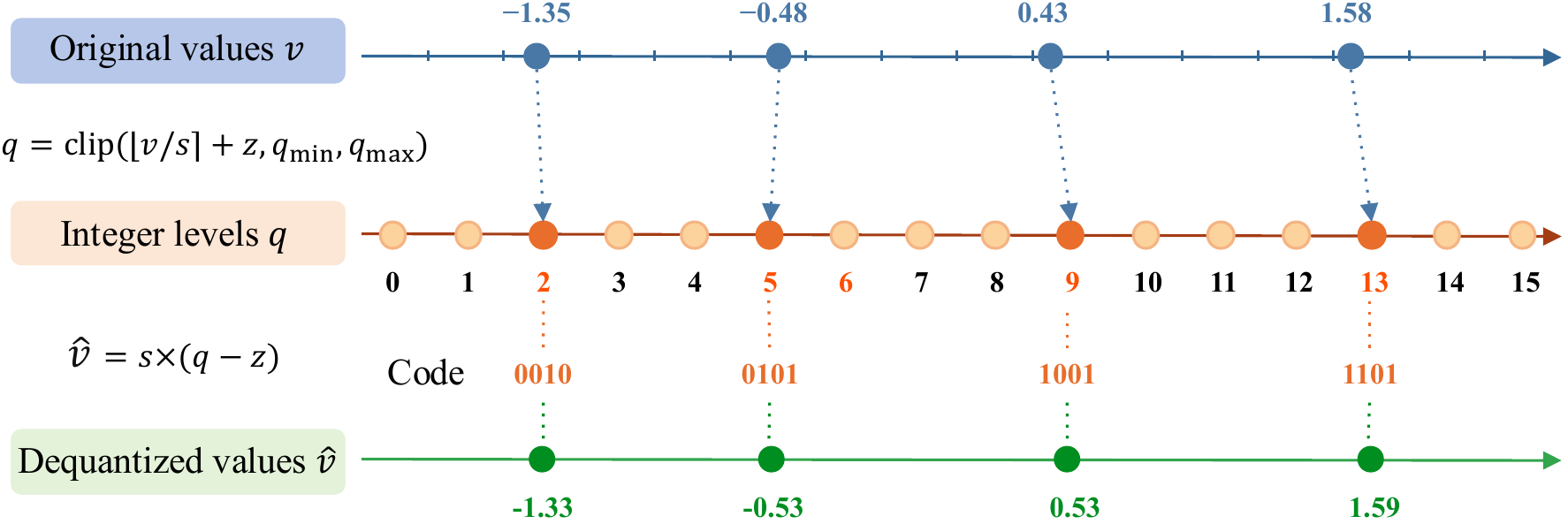}
\caption{Integer-based discrete representations for LLM quantization. Integer quantization maps continuous-valued tensors into discrete low-bit integer formats through scaling and rounding operations.}
\label{fig:integer_quantization}
\end{figure}

\subsubsection{Integer} 
Integer quantization maps each scalar to a low-bit integer and reconstructs its numerical value through an affine mapping, as illustrated in Figure~\ref{fig:integer_quantization}. For a real-valued scalar $v$, quantization and dequantization can be written as
\begin{equation}
    q
    =
    \operatorname{clip}
    \left(
        \left\lfloor \frac{v}{s} \right\rceil + z,\,
        q_{\min},q_{\max}
    \right),
    \qquad
    \hat v=s(q-z),
    \label{eq:int_affine_quant}
\end{equation}
where $s$ is the scale, $z$ is the zero point, and $\lfloor\cdot\rceil$ denotes rounding to the nearest integer. The integer bounds $q_{\min}$ and $q_{\max}$ depend on the bit width and signedness.
For a chosen clipping interval $[\alpha,\beta]$ with $\alpha<\beta$ and $\alpha\leq 0\leq\beta$, a common asymmetric choice using the full $b$-bit integer range is
\begin{equation}
    s=\frac{\beta-\alpha}{q_{\max}-q_{\min}}=\frac{\beta-\alpha}{2^b-1},
    \qquad
    z=q_{\min}-\left\lfloor\frac{\alpha}{s}\right\rceil.
    \label{eq:int_scale}
\end{equation}
Symmetric quantization typically sets $z=0$, simplifying arithmetic and low-bit kernel implementation, whereas asymmetric quantization allows a nonzero zero point to better match shifted distributions at the cost of additional handling.

Early post-training quantization studies established several techniques for improving uniform integer quantization, including clipping optimization, adaptive rounding, and block-wise reconstruction~\cite{aciq2019,adaround2020,brecq2021,pwlq2020}. For Transformers and LLMs, ZeroQuant~\cite{zeroquant2022} and GPTQ ~\cite{gptq2022} demonstrated practical INT-based PTQ through fine-grained activation quantization and reconstruction-aware weight quantization. Subsequent methods further improve the use of the integer grid through error-aware calibration, sensitivity modeling, adaptive transformations, asymmetric reconstruction, and activation-aware scaling~\cite{erq2024,fimaq2025,adaptive_transformation_ptq2025,gptaq2025,awq2023}. A broad class of methods retains the hardware-friendly integer representation while improving how quantization error is controlled. For example, LRQuant uses an output reconstruction loss based on cosine similarity~\cite{lrquant2024}, while BoA accounts for attention-level reconstruction error when optimizing quantized weights~\cite{boa2026}. Both improve quantization accuracy while retaining the affine integer mapping.
Other methods instead reshape the values presented to the same integer grid. PrefixQuant regularizes difficult activation distributions before quantization~\cite{prefixquant2024}, while nonuniform-to-uniform quantization approximates more flexible quantization behavior and ultimately maps it to a hardware-compatible uniform integer representation~\cite{n2uquant2022}.

Integer quantization provides a simple and hardware-compatible discrete representation with regular codes and efficient packed arithmetic. Its main limitation is the restricted flexibility of a uniformly spaced grid, making its accuracy highly dependent on how distributions are transformed, grouped, clipped, and calibrated before quantization. This limitation motivates alternative discrete representations with wider dynamic range or more flexible code placement.

\begin{figure}[!t]
\centering
\includegraphics[width=0.75\textwidth]{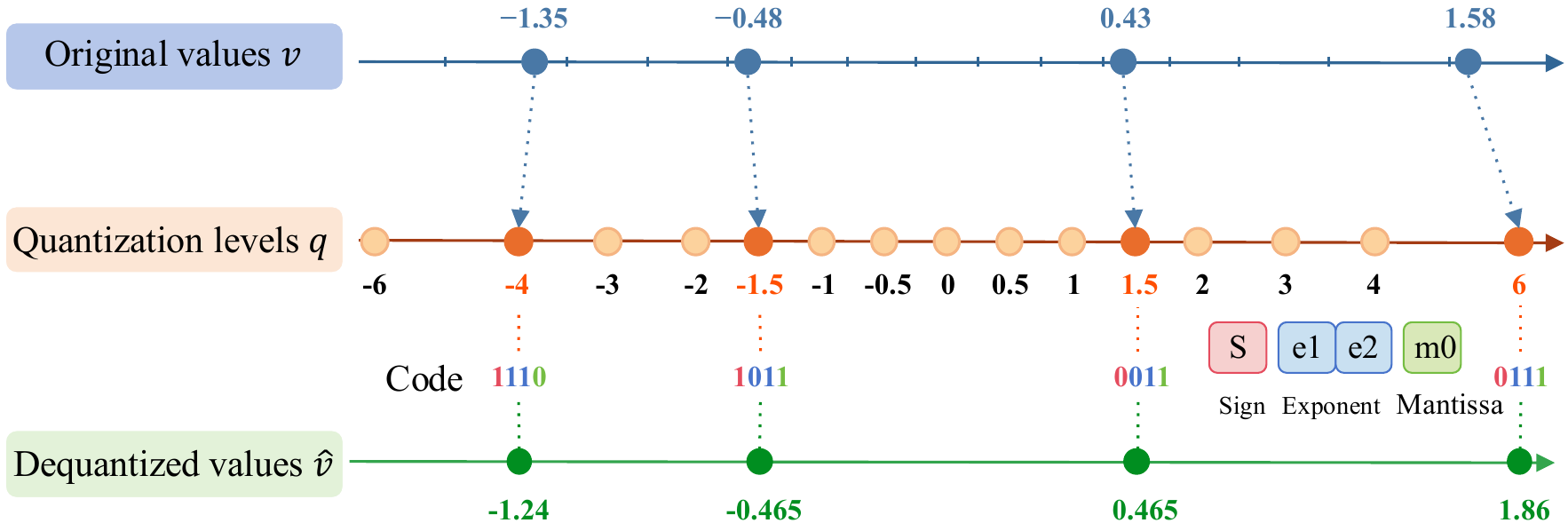}
\caption{Floating-point quantization mapping for low-bit representations. Floating-point quantization preserves dynamic range through exponent-based representations, enabling formats such as FP8 and FP4. }
\label{fig:floating_point_quantization}
\end{figure}

\subsubsection{Floating Point}
Floating-point (FP) representations allocate bits to the sign, exponent, and mantissa. Figure~\ref{fig:floating_point_quantization} shows that floating-point quantization uses exponent-dependent spacing between reconstruction levels, providing finer absolute resolution at smaller magnitudes and coarser resolution at larger magnitudes.
For a normal value, a block-scaled representation can be written as
\begin{equation}
    \hat v_i
    =
    s_B(-1)^{\sigma_i}
    2^{e_i-\beta}
    \left(
        1+\frac{m_i}{2^p}
    \right),
    \label{eq:low_bit_fp}
\end{equation}
where $s_B$ is an optional shared scale, $\sigma_i$ is the sign bit, $e_i$ and $m_i$ denote the exponent and mantissa codes, $\beta$ is the exponent bias, and $p$ is the number of mantissa bits. Unlike integer representations, whose reconstruction values lie on an affine uniform grid, FP formats use exponent-dependent spacing and therefore allocate different numerical resolution across magnitudes.

At the element level, the main design trade-off is between dynamic range and local precision. More exponent bits increase the representable range, whereas more mantissa bits provide finer resolution within a given magnitude range. Common formats include FP8 variants such as E4M3 and E5M2, FP6 variants such as E3M2 and E2M3, and FP4 E2M1. The wider dynamic range of FP representations is particularly useful for long-tailed or outlier-prone tensors. FP8 studies show that exponent allocation can provide greater robustness to such distributions than uniform INT8 quantization in many PTQ settings~\cite{fp8power2022,fp8ptq2024}, while FP6 provides an intermediate accuracy-efficiency point between FP4 and FP8~\cite{fp6llm2024,zeroquant4plus2_2024}.

Beyond the element format, low-bit FP formats are often combined with group-level or block-level scaling to further adapt their effective range. Microscaling (MX) combines narrow element formats with shared power-of-two scales, yielding formats such as MXFP8, MXFP6, and MXFP4~\cite{microscaling2023}. For example, MXFP4 combines E2M1 elements with a shared E8M0 scale over a small block. NVFP4 retains E2M1 values but introduces finer-grained hierarchical scaling, using an E4M3 micro-block scale together with an additional higher-precision tensor-level scale~\cite{nvfp4inference2025}. Thus, representations with the same element bit width can differ substantially in numerical behavior because of their scale precision, sharing granularity, and scaling hierarchy.
The FP design space therefore extends beyond nominal bit width. Relevant choices include exponent-mantissa allocation, exponent bias, treatment of exceptional or subnormal values, rounding and saturation behavior, block size, scale datatype, and scale hierarchy. Earlier low-precision studies also show that format selection and quantization rules can affect numerical stability~\cite{formatopt2022}. At very low precision, the shared scale itself becomes an important part of the representation rather than merely auxiliary metadata.

Building on these representation choices, several methods adapt FP formats and scaling schemes to LLM distributions. LLM-FP4 applies four-bit floating-point quantization to Transformer weights and activations~\cite{llmfp42023}, while AFPQ introduces separate treatment of positive and negative ranges to better accommodate asymmetric weight distributions~\cite{afpq2024}. FP6-LLM ~\cite{fp6llm2024} and ZeroQuant(4+2) ~\cite{zeroquant4plus2_2024} explore six-bit representations and corresponding system support as an intermediate precision regime. Other designs modify the shared-scale structure. BSFP ~\cite{bsfp2023} employs block and subword scaling, while BiE ~\cite{bie2024} introduces a bi-exponent representation to enlarge the effective range of low-bit blocks.
Recent methods further combine FP formats with training and format adaptation. COAT uses FP8 representations for activations and optimizer states to reduce training memory~\cite{coat2025}. FP4 training methods, including Quartet, investigate techniques for stabilizing LLM training with four-bit floating-point computation~\cite{fp4training2025,quartet2025}.

FP quantization should be viewed as a family of nonuniform representations jointly determined by the element format and its scaling organization. Compared with uniform integer grids, FP representations provide greater flexibility in covering wide dynamic ranges, but their effectiveness depends on how the limited bit budget is divided between exponent and mantissa and how scales are shared across values. At aggressive precision, element format, scale granularity, and hardware support therefore need to be considered together.

\begin{figure}[!t]
\centering
\includegraphics[width=0.8\textwidth]{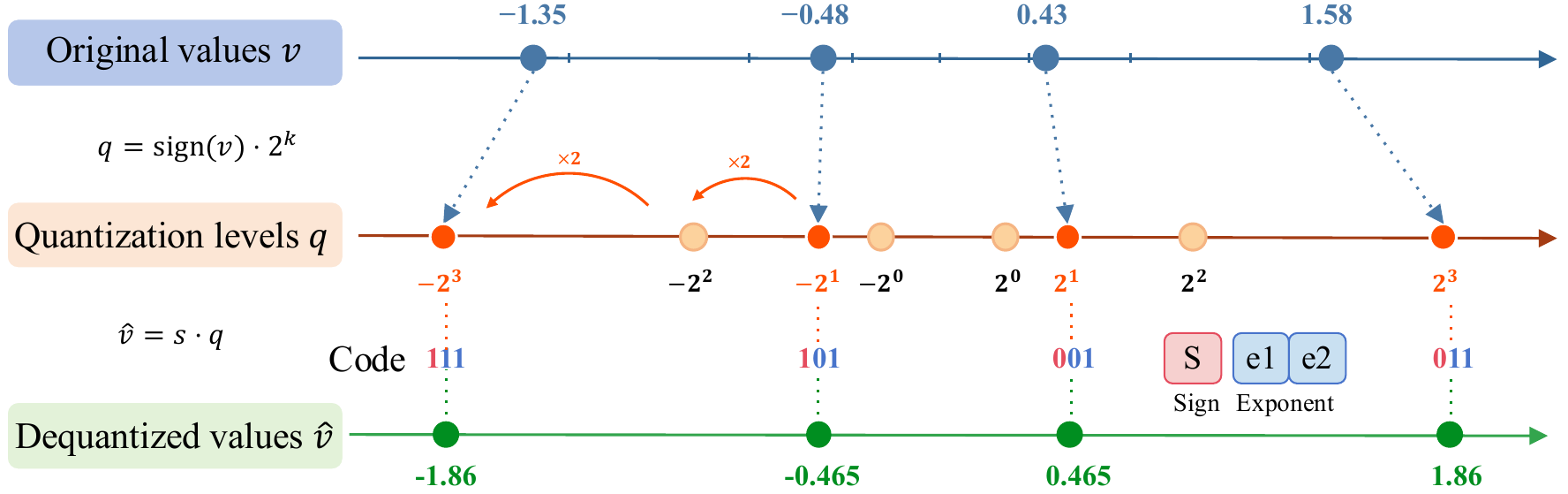}
\caption{Logarithmic quantization mapping based on exponentially spaced reconstruction levels. Logarithmic quantization represents values on an exponential or power-of-two grid, providing finer absolute resolution for small magnitudes and wider dynamic range compared with uniform integer quantization. }
\label{fig:logarithmic_quantization}
\end{figure}

\subsubsection{Logarithmic}
Logarithmic quantization places reconstruction values on an exponential grid rather than an affine uniform grid. For a real-valued scalar $v$, a typical base-2 logarithmic quantizer can be written as
\begin{equation}
    \hat v
    =
    \begin{cases}
        0, & v=0,\\
        \operatorname{sign}(v)\cdot s \cdot 2^k, & v\neq 0,
    \end{cases}
    \qquad
    k
    =
    \operatorname{clip}
    \left(
        \left\lfloor
        \log_2\frac{|v|}{s}
        \right\rceil,
        k_{\min},k_{\max}
    \right)
    \quad (v\neq 0),
    \label{eq:log_quant}
\end{equation}
where $s$ is a positive base scale and $k$ denotes the quantized exponent. As illustrated in Figure~\ref{fig:logarithmic_quantization}, logarithmic quantization uses exponentially spaced reconstruction levels that are uniform in the log-magnitude domain, whereas affine integer quantization uses uniformly spaced levels in the value domain. It therefore provides finer absolute resolution for small values while covering a wide dynamic range. With power-of-two levels, multiplication can also be replaced by shifts and sign operations, making logarithmic representations attractive for hardware-efficient inference.

The main limitation of a fixed logarithmic grid is its restricted code placement. Exact power-of-two levels may poorly match dense regions of a distribution, while zero, near-zero values, asymmetry, and extreme outliers require additional handling. Early studies explored logarithmic and power-of-two representations for neural-network weights to reduce multiplication cost~\cite{deep_log_quant2018,shiftcnn2017,deepshift2021,potquant2022}. Additive powers-of-two quantization relaxes the single-power constraint by representing reconstruction levels as sums of several power-of-two terms, improving distribution matching while retaining shift-based computation~\cite{apot2020}. This flexibility comes at the cost of additional terms to encode and accumulate.

Logarithmic representations can be useful for tensors containing many small values and relatively few large values, as often observed in post-Softmax activations. In vision Transformers, RepQ-ViT employs logarithmic quantization together with scale reparameterization, allowing expressive calibration-time representations to be converted into hardware-friendly inference forms~\cite{repqvit2023}, while I\&S-ViT further modifies the conventional log2 grid through a shifted uniform-logarithmic representation to improve coverage of post-Softmax values~\cite{isvit2025}. More recently, LogART introduces learnable rounding, asymmetric and outlier-aware logarithmic quantizers, and adaptive logarithmic bases to better match different distribution characteristics~\cite{logart2026}. These methods illustrate how logarithmic mappings can be adapted through level placement, scaling, and assignment rules.

Logarithmic quantization provides a nonuniform representation that allocates code points according to magnitude rather than absolute distance. It offers wide dynamic range and potentially efficient shift-based execution, but its effectiveness depends strongly on how the logarithmic grid, base, zero handling, and asymmetry are matched to the target distribution.

\begin{figure}[!t]
\centering
\includegraphics[width=0.75\textwidth]{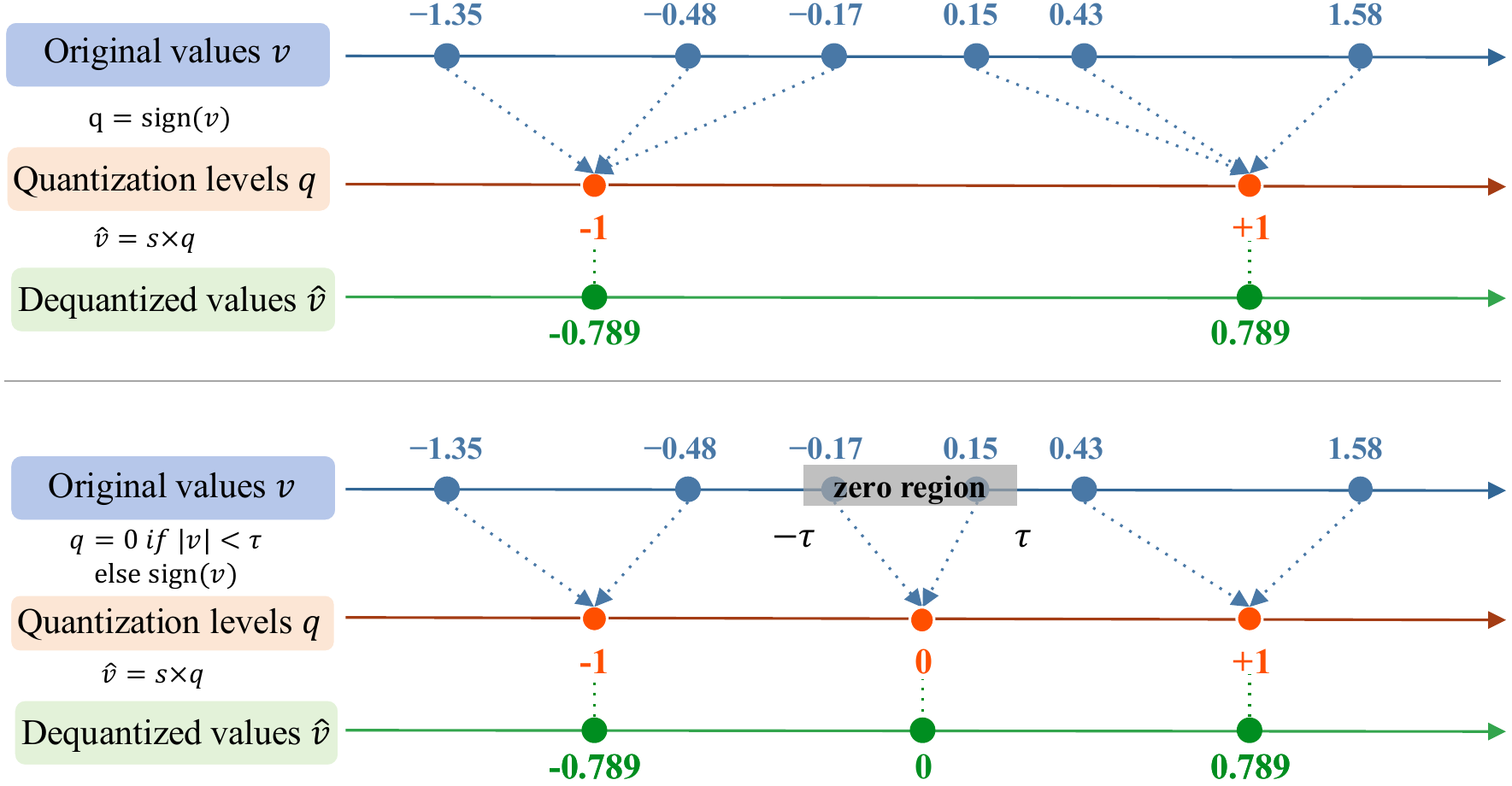}
\caption{Binary and ternary quantization mappings. Binary and ternary quantization encode weights using extremely low-cardinality signed codebooks, such as $\{-1,+1\}$ and $\{-1,0,+1\}$. }
\label{fig:binary_ternary_quantization}
\end{figure}

\subsubsection{Binary and Ternary}
Binary and ternary quantization restrict each scalar to an extremely small signed codebook. A unified representation can be written as
\begin{equation}
    \widehat{\mathbf{W}}
    =
    \alpha \mathbf{C},
    \qquad
    C_{ij}\in\mathcal{C},
    \qquad
    \mathcal{C}\in
    \left\{
        \{-1,+1\},
        \{-1,0,+1\}
    \right\},
    \label{eq:binary_ternary}
\end{equation}
where $\alpha$ is a scaling factor and $\mathcal{C}$ denotes the discrete codebook. As illustrated in Figure \ref{fig:binary_ternary_quantization}, binary quantization retains only the sign through the two-level codebook $\{-1,+1\}$, whereas ternary quantization introduces an additional zero state through $\{-1,0,+1\}$. From the representation perspective, both can be viewed as highly constrained scalar codebooks that trade numerical expressiveness for extreme compression and simplified arithmetic. Binary weights can replace general multiplications with sign-dependent accumulation, while ternary weights additionally expose zero-valued entries that may enable computation skipping. The main challenge is the severe loss of magnitude information at such low precision. Binary representations cannot directly express differences in weight magnitude, and the additional zero state of ternary quantization only partially increases representational flexibility. As a result, successful binary and ternary LLMs often rely on stronger training, selective high-precision preservation, residual approximation, grouping, architectural adaptation, or distillation to compensate for the restricted code space.

For binary representations, BitNet introduces a scalable binary-weight Transformer architecture based on BitLinear and trains the model directly under a 1-bit weight regime~\cite{bitnet2023}. For pretrained LLM compression, PB-LLM preserves a small subset of salient weights at higher precision while binarizing the remaining weights~\cite{pbllm2023}. BiLLM further improves binary post-training quantization through salient-weight selection, residual approximation, and grouped binarization~\cite{billm2024}. OneBit explores another 1-bit LLM compression framework and uses matrix-decomposition-based initialization to better preserve pretrained information~\cite{onebit2024}. These methods illustrate the distinction between training models natively with binary representations and adapting pretrained models to an extremely constrained binary codebook.

Moving from binary to ternary representations, the additional zero state increases representational flexibility. BitNet b1.58 demonstrates that weights constrained to $\{-1,0,+1\}$ can be effective when incorporated into the model training process~\cite{bitnetb1582024}. TernaryLLM combines learnable ternarization with feature distillation to mitigate information loss and difficult outlier distributions~\cite{ternaryllm2024}, while Spectra studies ternary language-model pretraining at scale and analyzes its scaling behavior under a fixed model-size-in-bits budget~\cite{spectra2024}. Recent work also explores optimization and adaptation specifically for ternary models. LoTA-QAF introduces ternary adaptation weights for quantization-aware fine-tuning and merging~\cite{lotaqaf2025}, whereas Tequila targets optimization difficulties caused by inactive ternary states through adaptive reactivation~\cite{tequila2026}.

Binary and ternary formats occupy the most aggressive end of the scalar-representation spectrum. They offer exceptional compression and highly simplified arithmetic, but their restricted codebooks impose much stronger representational constraints than integer, floating-point, or more flexible scalar codebooks. Their practical effectiveness therefore depends heavily on how the lost magnitude information is recovered through training, selective precision, residual structure, or other complementary mechanisms.

\begin{figure}[!t]
\centering
\includegraphics[width=0.8\textwidth]{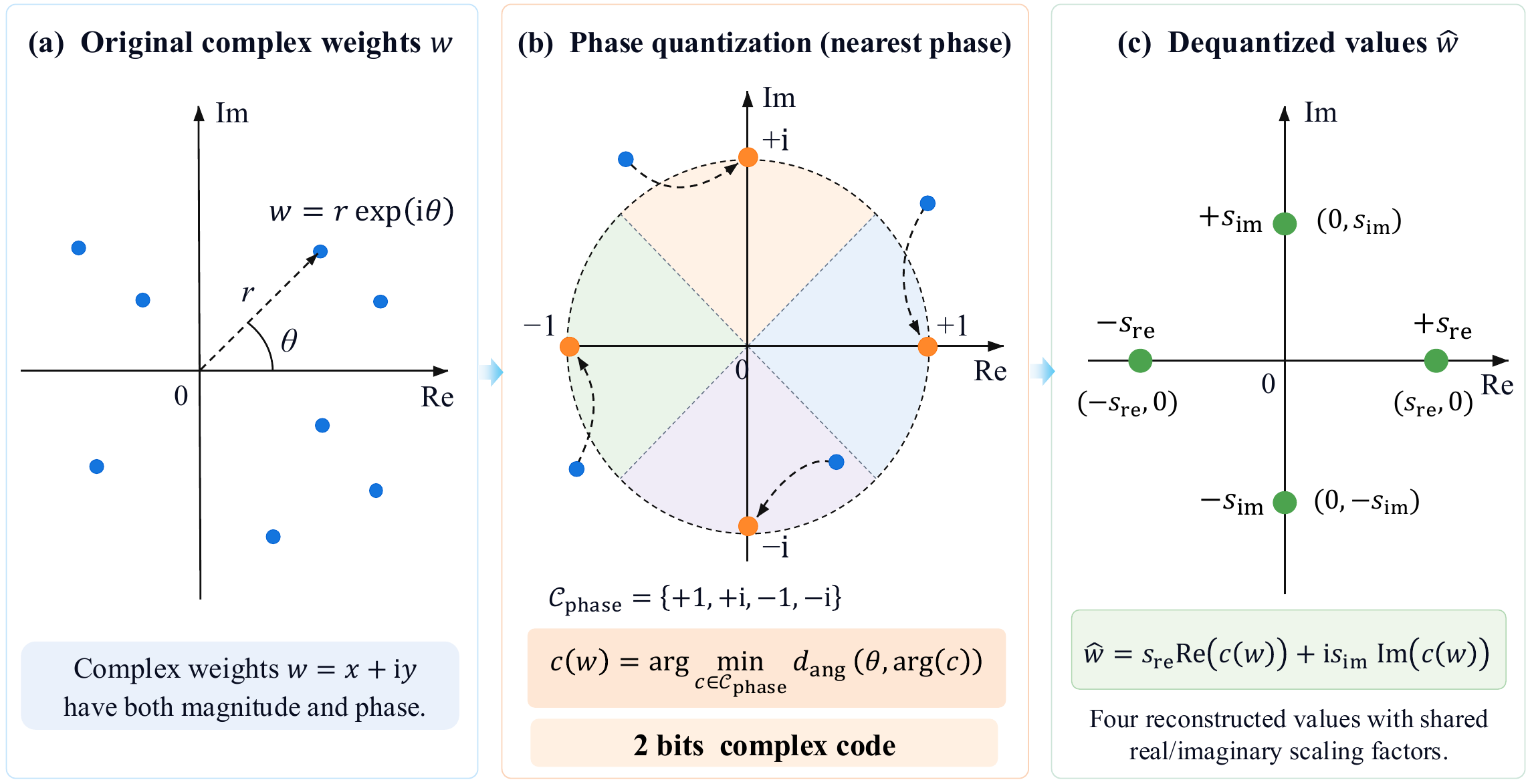}
\caption{Complex-domain quantization using a four-state phase codebook. Complex weights are mapped to one of four phase directions, and reconstructed values are obtained using shared real and imaginary scaling factors.}
\label{fig:complex_domain_quantization}
\end{figure}

\subsubsection{Complex Domain}
\label{subsec:complex_domain_quantization}
Complex-domain quantization maps complex-valued weights to a finite set of values in the complex plane. Complex-valued neural networks provide the underlying model structure for such representations, with earlier work establishing trainable complex-valued linear operations, normalization, initialization, and nonlinearities~\cite{deepcomplex2018}.
Quantization may treat the real and imaginary components separately or map them jointly to a complex codebook. Figure~\ref{fig:complex_domain_quantization} illustrates a representative phase-based design that combines a four-direction codebook with shared scaling factors for the real and imaginary axes.

For a nonzero complex weight $w=r\exp(\mathrm{i}\theta)$, the phase is mapped to the nearest direction in $\mathcal{C}_{\mathrm{phase}}=\{+1,+\mathrm{i},-1,-\mathrm{i}\}$:
\begin{equation}
    c(w)
    =
    \arg\min_{c\in\mathcal{C}_{\mathrm{phase}}}
    d_{\mathrm{ang}}
    \left(
        \theta,\arg(c)
    \right),
    \qquad
    c(w)\in\mathcal{C}_{\mathrm{phase}},
    \label{eq:complex_phase_encoder}
\end{equation}
where $\arg(c)$ denotes the phase angle of $c$, and
$d_{\mathrm{ang}}(\alpha,\beta)=\min_{n\in\mathbb{Z}}|\alpha-\beta+2\pi n|$
denotes circular angular distance. Ties are resolved using a fixed rule, and a designated codeword is assigned when $w=0$. The quantized weight is reconstructed using shared scaling factors:
\begin{equation}
    \hat w
    =
    s_{\mathrm{re}}\operatorname{Re}\bigl(c(w)\bigr)
    +
    \mathrm{i}\,s_{\mathrm{im}}\operatorname{Im}\bigl(c(w)\bigr),
    \label{eq:complex_phase_reconstruction}
\end{equation}
where $s_{\mathrm{re}},s_{\mathrm{im}}>0$ are shared within a tensor or quantization group, and $\operatorname{Re}(\cdot)$ and $\operatorname{Im}(\cdot)$ extract the real and imaginary components. The resulting reconstruction values are $\{+s_{\mathrm{re}},-s_{\mathrm{re}},+\mathrm{i}s_{\mathrm{im}},-\mathrm{i}s_{\mathrm{im}}\}$. Each phase code requires two bits, excluding the shared scaling metadata. The code selects a direction, while the scales determine the reconstruction magnitude; the original magnitude of each weight is not retained individually. Unlike a real-valued four-level codebook, these reconstruction points lie on both the real and imaginary axes.

PhaseQuant in iFairy applies the codebook $\{\pm1,\pm\mathrm{i}\}$ to a complex-valued Transformer and learns the resulting low-bit representation through quantization-aware training~\cite{ifairy2025}. Since multiplication by these phase codes reduces to sign changes and exchanges between real and imaginary components, the discrete phase operation can avoid general multiplications before shared scaling. iFairy develops this representation together with complex linear layers, attention, positional encoding, and nonlinearities. Fairy2i considers a different route by transforming an existing real-valued pretrained model into an equivalent complex parameterization before applying phase-based quantization-aware training~\cite{fairy2i2025}, avoiding the need to train a complex model entirely from scratch.

Phase-based complex quantization represents weights using a small set of directions and shared scales. This can reduce weight storage and simplify multiplication by the quantized weights. These benefits must be weighed against the costs of storing scaling factors and implementing complex-valued operators, with quantization accuracy and inference efficiency evaluated together.

\begin{figure}[!t]
\centering
\includegraphics[width=0.75\textwidth]{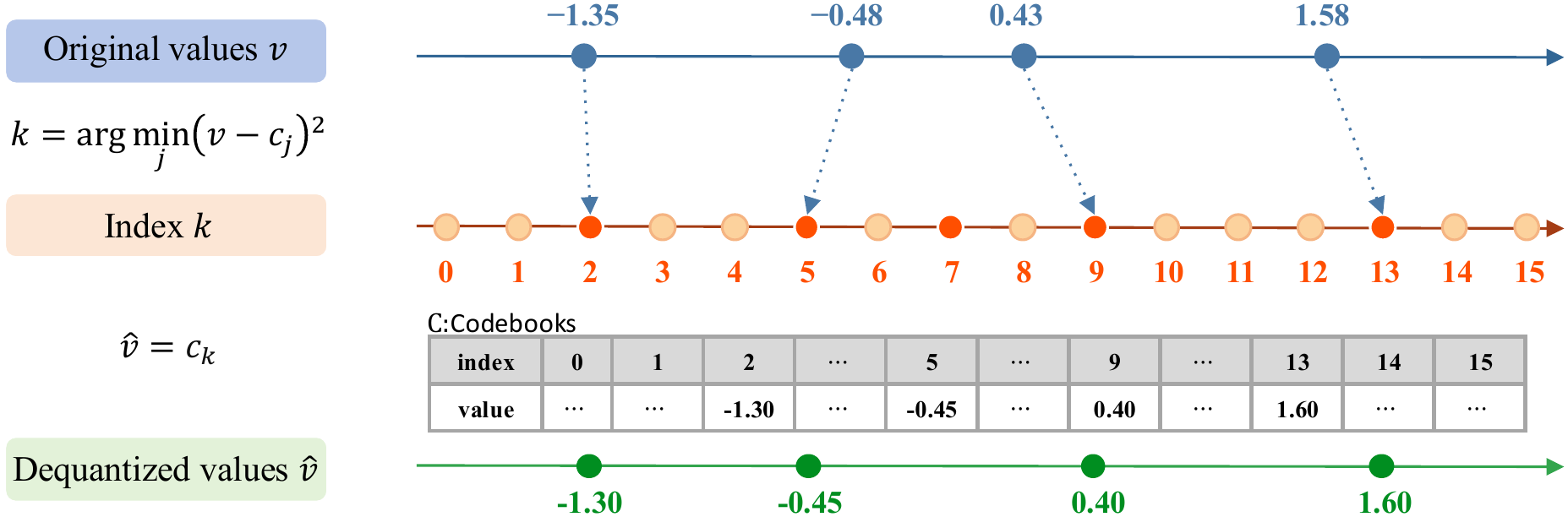}
\caption{Scalar-codebook quantization mapping. Scalar codebook quantization represents values using finite reconstruction levels selected from fixed, distribution-matched, or learned codebooks.}
\label{fig:scalar_codebook_quantization}
\end{figure}

\subsubsection{Scalar Codebooks}
Scalar codebook quantization maps each scalar to one of a finite set of reconstruction values. Given a codebook
$\mathcal{C}=\{c_k\}_{k=0}^{2^b-1}$,
a scalar $v$ is encoded by nearest-neighbor assignment and reconstructed through codebook lookup:
\begin{equation}
    k = \arg\min_j (v-c_j)^2,
    \qquad
    \hat{v} = c_k.
    \label{eq:scalar_codebook}
\end{equation}
As illustrated in Figure \ref{fig:scalar_codebook_quantization}, scalar codebooks allow the levels in $\mathcal{C}$ to be placed nonuniformly according to an assumed distribution, calibration statistics, or an optimization objective. This additional flexibility can better match concentrated or asymmetric value distributions, at the cost of storing or decoding a less regular representation.

For fixed and distribution-matched codebooks, reconstruction levels are specified according to an assumed distribution. NormalFloat (NF) is a representative example in which reconstruction levels are designed to match an approximately normal weight distribution rather than being uniformly spaced. NF4 is particularly widely used for block-wise weight quantization, where pretrained weights are normalized within small blocks before being mapped to a fixed four-bit codebook. QLoRA popularized NF4 together with double quantization and paged optimizers for memory-efficient fine-tuning~\cite{qlora2023}, while IR-QLoRA further improves information retention during quantized low-rank adaptation and supports both NormalFloat and integer representations~\cite{irqlora2024}. However, the distribution of block-normalized weights can differ from the assumed prior and vary with block size and normalization rules. AF4 ~\cite{af42023} therefore adjusts the reconstruction levels according to block-wise quantization error, while BOF4 and BOF4-S  ~\cite{bof42025} further optimize four-bit codebooks and normalization strategies for block-wise weight distributions. These methods highlight that the effectiveness of a scalar codebook depends jointly on its reconstruction levels and on how values are normalized before encoding.

Beyond fixed distribution priors, data-driven codebooks adapt reconstruction levels to tensor statistics or sensitivity-aware objectives. SqueezeLLM combines sensitivity-aware nonuniform quantization with dense-sparse decomposition, assigning flexible reconstruction levels to most weights while preserving difficult values separately~\cite{squeezellm2023}. LeanQuant learns error-aware quantization grids that adapt to model sensitivity~\cite{leanquant2024}, and SEMQ further incorporates sensitivity-guided error minimization into nonuniform quantization~\cite{semq2026}. LCQ extends the codebook formulation with low-rank structure to increase representational capacity while limiting additional storage~\cite{lcq2024}.

Scalar codebooks generalize uniform integer grids by allowing reconstruction values to be placed according to the statistics or sensitivity of the quantized tensor. Fixed codebooks such as NF4 provide simple and compact nonuniform representations, whereas learned or optimized codebooks offer greater adaptability but may require additional calibration, metadata, or decoding support.

\begin{figure}[!t]
\centering
\includegraphics[width=0.85\textwidth]{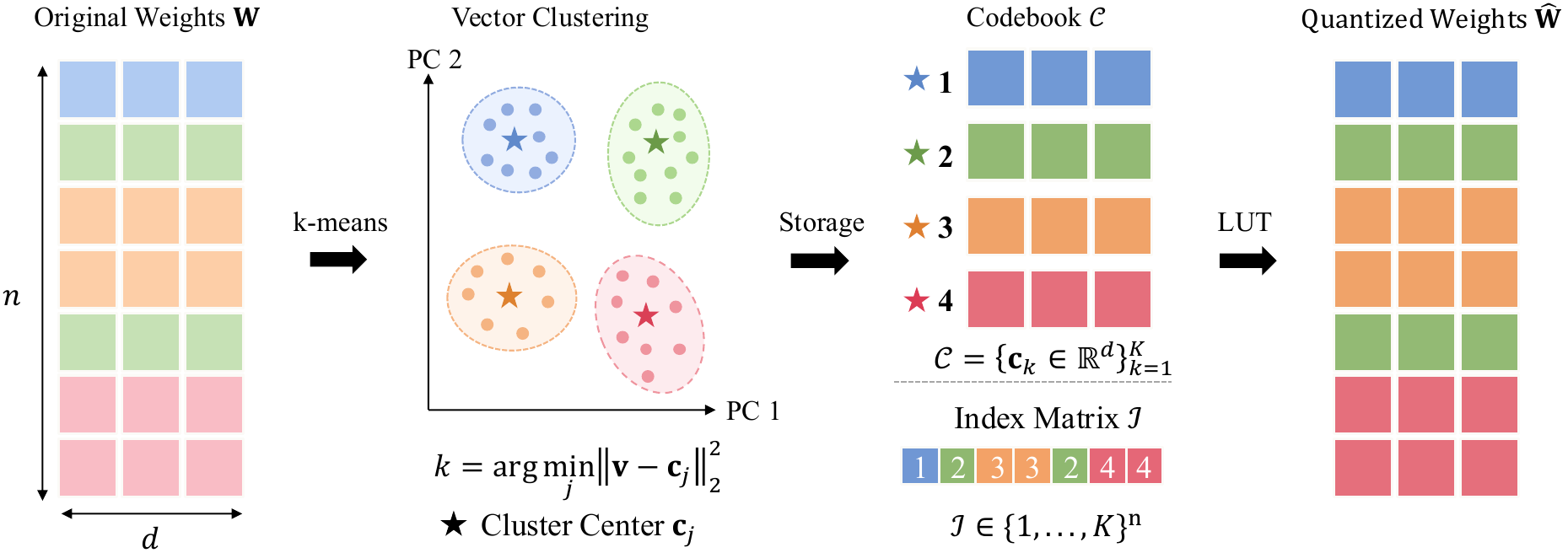}
\caption{Vector-codebook quantization mapping. Vector codebook quantization represents groups of values using discrete vector codewords instead of independently quantizing individual scalars. }
\label{fig:vector_codebook_quantization}
\end{figure}

\subsubsection{Vector Codebooks}
Vector quantization (VQ) maps a group of values jointly to a discrete vector codeword rather than quantizing each scalar independently. Given a vector
$\mathbf{v}\in\mathbb{R}^{d}$ and a codebook
$\mathcal{C}=\{\mathbf{c}_k\in\mathbb{R}^{d}\}_{k=1}^{K}$,
the vector is encoded by nearest-neighbor assignment and reconstructed through codebook lookup:
\begin{equation}
    k = \arg\min_j \|\mathbf{v}-\mathbf{c}_j\|_2^2,
    \qquad
    \hat{\mathbf{v}} = \mathbf{c}_k.
    \label{eq:vector_quantization}
\end{equation}

Each vector is represented by a codeword index requiring $\lceil\log_2 K\rceil$ bits, corresponding to an effective rate of $\lceil\log_2 K\rceil/d$ bits per scalar.
As illustrated in Figure~\ref{fig:vector_codebook_quantization}, each index selects an entire vector rather than an individual scalar reconstruction value. Compared with scalar codebooks, VQ can exploit correlations and geometric structure among multiple values, providing greater representational flexibility at aggressive compression rates. However, this representational flexibility introduces a scalability challenge as the vector dimension increases. A direct codebook with vector dimension $d$ and target rate $b$ bits per scalar would require on the order of $2^{bd}$ codewords, making codebook storage, nearest-neighbor assignment, and decoding increasingly expensive. Practical VQ methods therefore rely on structured codebooks, low-dimensional blocks, multiple additive codebooks, residual quantization, trellis structures, or other factorizations to avoid an exponentially large explicit codebook.

For LLM weight compression, practical VQ methods combine local vector representations with structured codebooks and sensitivity-aware reconstruction. GPTVQ shows that increasing quantization dimensionality can improve the size--accuracy trade-off and combines vector quantization with Hessian-aware reconstruction~\cite{gptvq2024}. VPTQ similarly formulates LLM vector quantization using second-order information and incorporates residual quantization and outlier handling for very low-bit weights~\cite{vptq2024}. AQLM represents weight blocks through combinations of multiple learned codebooks, enabling effective compression in the two-to-three-bit regime~\cite{aqlm2024}. QTIP instead combines incoherence processing with trellis-coded quantization, providing a structured high-dimensional representation without explicitly storing an exponentially large codebook~\cite{qtip2024}. PV-Tuning further studies how highly compressed discrete representations, including AQLM- and VQ-style models, can be refined beyond conventional straight-through optimization~\cite{pvtuning2024}.

Beyond LLM weight-only compression, related work explores vector codebooks in other Transformer models and establishes complementary techniques for their construction. VQ4DiT uses post-training vector quantization for diffusion transformers and jointly calibrates codebooks and assignments~\cite{vq4dit2025}. Q-MLLM introduces a two-level vector-quantized bottleneck in multimodal LLMs for robustness-oriented representation learning~\cite{qmllm2026}. Earlier work on neural-network compression presents several related techniques, including output-aware vector quantization~\cite{stock2020bitgoesdown}, differentiable product quantization~\cite{dpq2020}, and differentiable $k$-means for train-time weight clustering~\cite{dkm2021}.

Vector codebooks extend scalar quantization by jointly representing multiple values using one or more codebook indices. This can provide substantially richer low-bit representations, especially below three bits per parameter, but also introduces greater codebook, assignment, and decoding complexity. Their practical effectiveness therefore depends strongly on codebook structure, vector dimension, residual or additive decomposition, and efficient lookup and decoding support.

\begin{figure}[!t]
\centering
\includegraphics[width=0.9\textwidth]{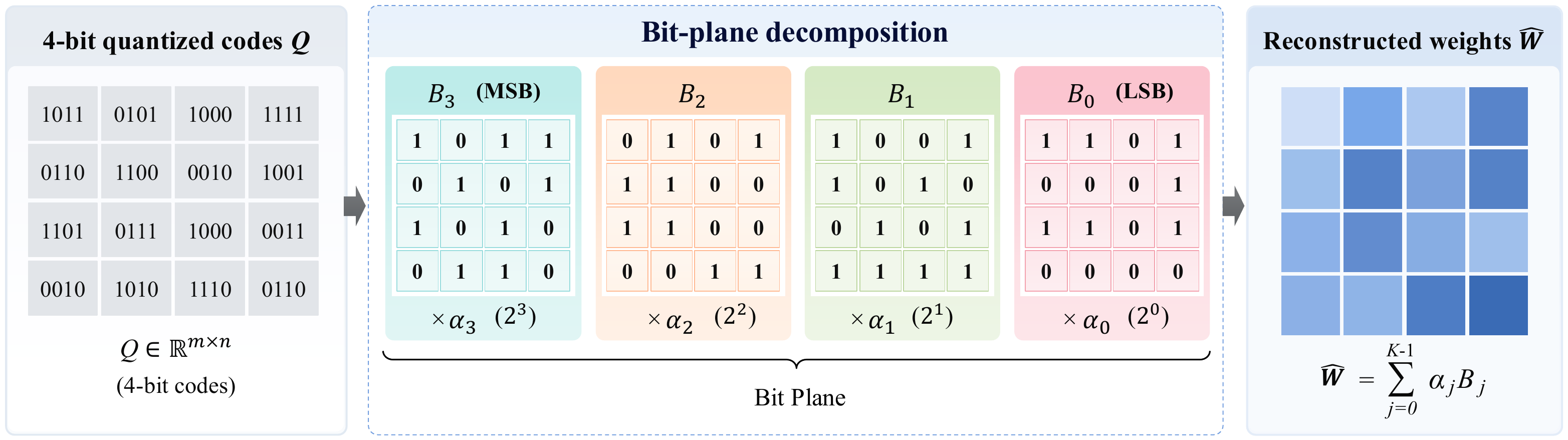}
\caption{Bit-plane representation through weighted binary components. Bit-plane quantization represents values as weighted combinations of multiple binary bases, enabling progressive precision and flexible reconstruction beyond single binary representations. }
\label{fig:bit_plane_representation}
\end{figure}

\subsubsection{Bit-Plane}
Bit-plane representations organize quantized values into separate binary planes. In binary-coded quantization, these planes are combined with scaling coefficients to reconstruct numerical values. As illustrated in Figure~\ref{fig:bit_plane_representation}, a common binary expansion takes the form
\begin{equation}
    \widehat{\mathbf{W}}
    =
    \sum_{j=0}^{K-1}
    \alpha_j \mathbf{B}_j,
    \qquad
    \mathbf{B}_j
    \in
    \{0,1\}^{m\times n},
    \label{eq:bit_plane}
\end{equation}
where $\mathbf{B}_j$ denotes the binary plane indexed by $j$ and $\alpha_j$ its associated coefficient. Here, $K$ is the number of binary planes, indexed from $0$ to $K-1$. The expression can be applied separately to quantization groups, each with its own coefficients. Unlike the fixed bit significance in conventional integer formats, the coefficients in binary-coded quantization can be optimized, allowing the combinations of binary values to produce nonuniform reconstruction levels.

This structure can also support multiple precision levels when the binary planes and coefficients are constructed for that purpose. A reconstruction using the first $k$ planes can be written as
\begin{equation}
    \widehat{\mathbf{W}}_k
    =
    \sum_{j=0}^{k-1}
    \alpha_j^{(k)}
    \mathbf{B}_j,
    \qquad
    1\leq k\leq K,
    \label{eq:progressive_bit_plane}
\end{equation}
where the subscript $k$ denotes the number of active planes, and $\alpha_j^{(k)}$ allows the coefficients to be optimized separately for each supported precision. Sharing binary planes reduces the storage required for multiple precision configurations. However, simply truncating an arbitrary binary decomposition does not guarantee accurate lower-precision approximations.

From a computational perspective, binary expansions provide a natural interface to bit-serial, bit-parallel, and lookup-table-based computation. Earlier alternating multi-bit quantization represents weights and activations through multiple learned binary bases and coefficients~\cite{ambq2018}. BiQGEMM exploits repeated binary patterns through lookup-table-based GEMM~\cite{biqgemm2020}, while LUT-GEMM extends this principle to sub-4-bit LLM inference and reduces the overhead associated with conventional dequantization~\cite{lutgemm2024}. FIGLUT further introduces a lookup-table-based hardware accelerator for matrix multiplication between floating-point activations and low-bit integer weights~\cite{figlut2025}. Related work on integer arithmetic with floating-point activations similarly illustrates the close interaction between numerical representation and arithmetic realization~\cite{fpactivationintarith2023}.

Building on these representation and execution properties, recent LLM methods use binary decomposition not only for compact storage but also for flexible reconstruction and precision control. BPDQ uses $\{0,1\}$ bit-planes with group-wise coefficients and a bias term to construct a variable quantization grid, then refines the planes and coefficients using approximate second-order information and error compensation~\cite{bpdq2026}. AnyBCQ shares binary planes across precision levels while maintaining separate scaling coefficients for each precision. During inference, it loads the required planes and their corresponding coefficients to support multiple precisions within one model~\cite{anybcq2026}. ShiftAddLLM also uses binary-coded weights and represents their scaling factors using power-of-two terms, enabling computation through shifts, additions, and lookup-table queries~\cite{shiftaddllm2024}. Bit-plane storage can also be used without additive binary reconstruction. Any-Precision LLM stores nested codebook indices in bit-plane form and reconstructs weights through precision-specific codebook lookup~\cite{anyprecisionllm2024}. It reduces the storage cost of serving multiple precision configurations, but the stored planes represent index bits rather than directly weighted binary components.

Binary-coded quantization combines binary planes and coefficients to obtain flexible reconstruction levels and support binary or lookup-based computation. With suitable optimization, shared planes can support multiple precision levels. The storage and inference costs depend on the number of active planes, the retained coefficients or codebooks, and the operator implementation.

\subsection{Quantization Bit Width}
Quantization bit width specifies the number of bits assigned to quantized values or codebook indices. A $b$-bit code can represent at most $2^b$ discrete states, so reducing $b$ generally improves nominal compression and can reduce memory traffic and arithmetic cost. However, fewer available quantization states also limit representational flexibility, making quantization more sensitive to outliers, differences in value distributions, and mismatches between the representation and the target tensor. A bit-width policy specifies how precision is allocated across tensors, layers, channels, or groups, and whether these assignments change during inference. Bit width should therefore be interpreted together with the quantization mapping and target rather than as an isolated scalar. The same nominal precision may correspond to substantially different representations, such as INT4, FP4, NF4, or a 4-bit vector-codebook index. Likewise, configurations such as W4A16, W8A8, W4A4, and W4A8KV4 differ not only in total precision but also in which tensors are quantized and in their requirements for calibration, metadata, kernels, accumulation precision, and hardware.

A fixed-precision configuration is the simplest case, assigning the same bit width to a tensor class or, in some settings, throughout the model. It remains an important baseline for both evaluation and deployment, and empirical scaling studies suggest that 4-bit weight precision often provides a favorable accuracy-compression trade-off under constrained bit budgets~\cite{case4bit2022}. However, LLMs exhibit substantial variation in quantization sensitivity across layers, channels, attention components, and dynamic states, motivating policies that allocate precision according to these differences. In this survey, we organize such approaches into \emph{mixed precision} and \emph{adaptive precision}.

\begin{figure}[!t]
\centering
\includegraphics[width=1\linewidth]{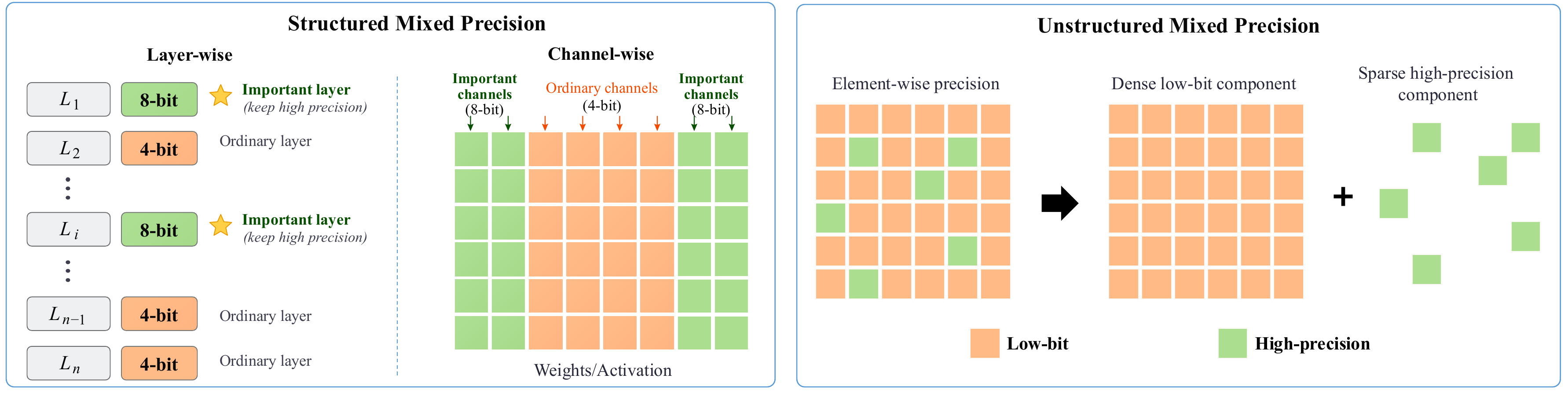}
\caption{Mixed-precision allocation. Structured mixed precision assigns different bit widths to regular units, such as layers and channels. Unstructured mixed precision preserves selected elements at higher precision, illustrated by a dense low-bit component and a sparse higher-precision component.}
\label{fig:mixed_precision_allocation}
\end{figure}

\subsubsection{Mixed Precision}

As illustrated in Figure~\ref{fig:mixed_precision_allocation}, mixed-precision policies assign different bit widths within the same quantization target, such as weights, activations, or KV caches. The objective is to preserve sensitive computations while reducing the storage or execution cost of less sensitive components. For a static allocation, a generic policy can be written as
\begin{equation}
    b_u = \pi_u(\mathbf{s}; B_{\mathrm{budget}}),
    \label{eq:mixed_precision}
\end{equation}
where $u$ denotes an allocation unit, $\mathbf{s}$ collects sensitivity estimates across units, and $B_{\mathrm{budget}}$ is the global bit budget. The policy $\pi_u$ selects a supported bit width for unit $u$ while accounting for the shared budget. Combining integer bit widths can produce a fractional average width, although the actual storage cost also includes quantization metadata, packing overhead, and any retained higher-precision values. Within this perspective, we distinguish structured and unstructured allocation by the organization of the units that receive different precisions.

Structured mixed precision assigns bit widths to regular units within the same quantization target, including layers, modules, projection matrices, channels, and predefined groups or blocks. Values within each unit share an assigned width, allowing their codes and metadata to be organized according to a regular partition. Channel-wise and group-wise allocations therefore remain structured even though they are finer-grained than layer-wise allocation. Such regularity can facilitate packing and kernel implementation, but efficient execution still depends on the supported precision combinations and data layouts. Early methods established several approaches to structured allocation. HAQ ~\cite{haq2019} uses hardware feedback and reinforcement learning to search bit-width policies, while HAWQ ~\cite{hawq2019} and HAWQ-V2 ~\cite{hawqv22020} use Hessian information to assess sensitivity and guide precision assignment. HAWQ-V3 ~\cite{hawqv32020} combines hardware-aware mixed-precision selection with integer-only inference, and AutoQ ~\cite{autoq2019} explores bit-width search at convolutional-kernel granularity.

For LLMs, APTQ incorporates second-order information and the effects of attention outputs into mixed-precision PTQ~\cite{aptq2024}. SliM-LLM ~\cite{slimllm2024} assigns precision to predefined groups according to salience, while CMPQ~\cite{cmpq2024} uses channel-wise allocation to support fractional average bit budgets. AutoMixQ~\cite{automixq2024} searches layer-wise quantization configurations for memory-efficient fine-tuning, and AMQ ~\cite{amq2025} automates layer-wise weight-only precision assignment under memory constraints. Precision allocation can also be combined with a change of basis. ResQ uses principal component analysis to identify a low-dimensional subspace with high activation variance, retains that subspace at higher precision, and quantizes the remaining subspace more aggressively~\cite{resq2025}.

Unstructured mixed precision assigns higher precision to selected elements or irregular subsets whose membership is not restricted to complete layers, channels, or predefined blocks. A common implementation separates a densely stored low-bit component from a sparse higher-precision component that preserves sensitive or outlying values. SpQR identifies weights that would incur large quantization errors and stores them at higher precision while quantizing the remaining weights to low bit widths~\cite{spqr2023}. SqueezeLLM combines sensitivity-based nonuniform quantization with a dense-and-sparse decomposition that preserves outliers and sensitive weights in a sparse component~\cite{squeezellm2023}. Such representations concentrate the higher-precision budget on selected values, but require additional indexing information and compatible execution paths.

The distinction between structured and unstructured allocation concerns the shape of the higher-precision regions, rather than granularity alone. A method may combine both, for example by assigning channel-wise bit widths and separately preserving individual outliers. Comparisons should therefore account for the full representation cost, including metadata and sparse components, as well as the execution overhead introduced by each allocation pattern.

\subsubsection{Adaptive Precision}
Adaptive-precision policies select or adjust bit widths according to conditions observed during inference. Relevant signals can include query characteristics, available memory, context length, and latency constraints. A runtime policy can be expressed as
\begin{equation}
    b_{u,t} = \pi_u(\mathbf{c}_t; B_t),
    \label{eq:adaptive_precision}
\end{equation}
where $t$ indexes a runtime decision point, $\mathbf{c}_t$ collects the available request and system signals, and $B_t$ denotes the current bit budget. The decision point may correspond to a new request or an intermediate stage of inference, depending on the implementation. The policy can select a common precision for the model or update a mixed-precision assignment across units. Here, adaptation concerns the selected bit width; runtime estimation of scales or zero points at a fixed width is a separate form of dynamic quantization.

Adaptive execution requires both support for multiple precision settings and a policy for selecting among them. Nested codes and suitably designed bit-plane representations can share information across settings, reducing the need to store separate quantized models. The Any-Precision DNN ~\cite{anyprecisiondnn2021} framework trains a single network to support multiple inference precisions, and Any-Precision LLM ~\cite{anyprecisionllm2024} extends this approach to LLM deployment by overlaying models quantized to different widths within a shared representation. AnyBCQ uses progressive precision expansion with reusable binary codes and supports request-level precision selection through specialized kernels~\cite{anybcq2026}. These methods provide representations and execution mechanisms on which runtime precision policies can operate.

Runtime selection can be driven by either workload characteristics or resource availability. QAQ uses a trainable router for query-conditioned precision selection over bit-plane representations and supports on-demand loading between CPU and GPU memory~\cite{qaq2025}. BitStack addresses variable memory availability by decomposing weights into residual blocks and loading different numbers of blocks according to the available capacity~\cite{bitstack2024}. This latter approach adjusts the effective storage rate through the number of retained components, extending runtime precision control beyond changing a conventional scalar code width.

The benefits of adaptive precision depend on the quality of the selection policy and the cost of switching between supported settings. Routing, data transfer, representation conversion, and kernel dispatch can offset savings from lower-precision execution. Different requests or inference stages may also respond differently to reduced precision, so the selected operating points must be evaluated under the intended workload. Adaptive precision thus complements mixed precision by adding runtime control to the allocation of the precision budget.

%% file: Sections/4-optimization.tex
\section{Optimization: Preserving Model Quality}
\label{sec:optimization}

\begin{figure}[!t]
\centering
\includegraphics[width=0.95\linewidth]{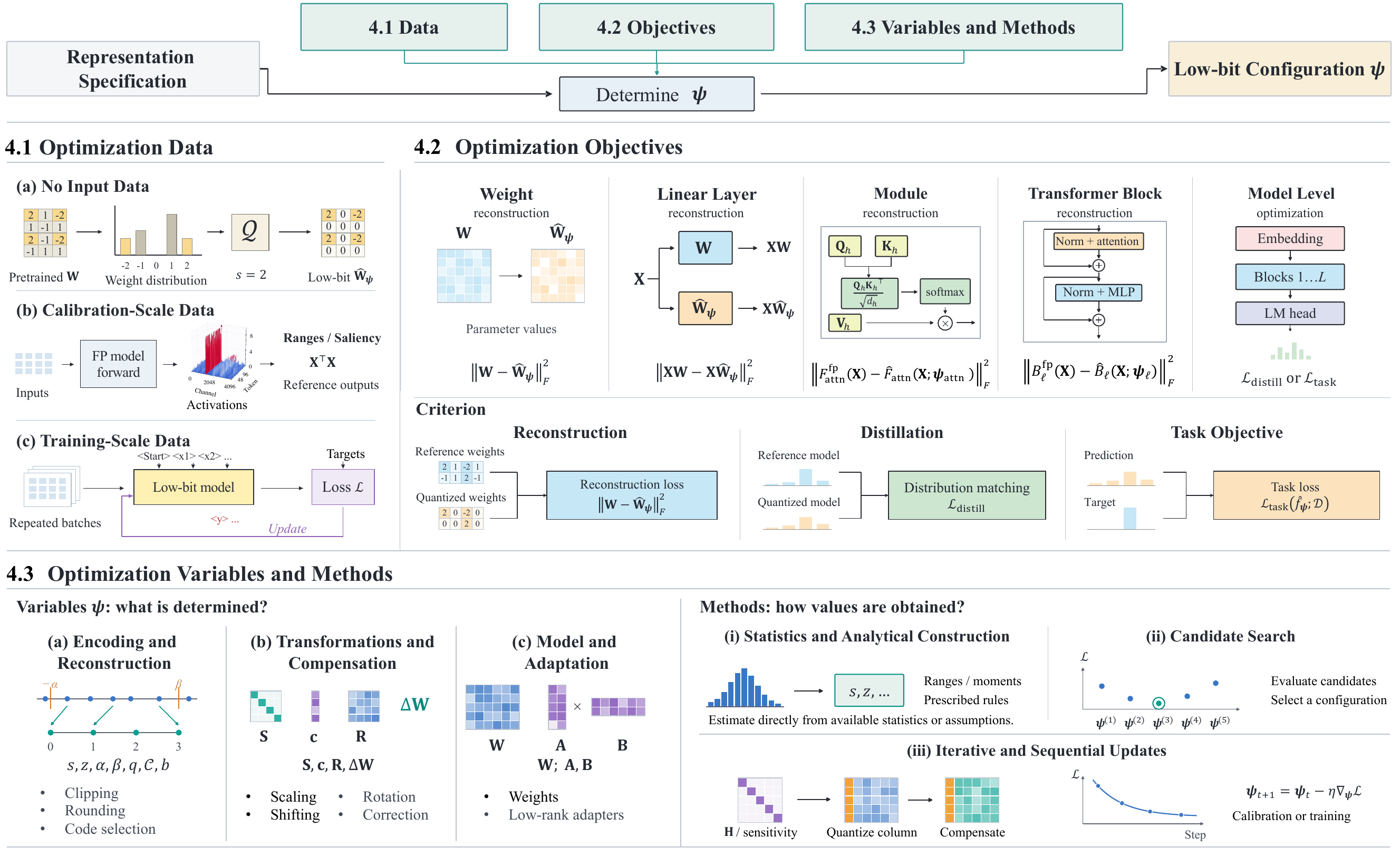}
\caption{
Overview of the optimization perspective for LLM quantization. Optimization data, optimization objectives, and optimization variables and methods characterize how the values of the optimization variables $\boldsymbol{\psi}$ are determined. Objectives are examined at different evaluation scopes, from weight reconstruction to model-level optimization.
}
\label{fig:optimization_overview}
\end{figure}

The optimization perspective examines how a method determines its quantization configuration to preserve model quality under the selected representation and precision constraints. Following the notation in Eq. (\ref{eq:quantization_optimization}), $\boldsymbol{\psi}$ denotes the optimization variables of a given method, which are determined by the representation and quantization method. The focus is therefore on the evidence, criteria, and procedures used to determine their values.
As illustrated in Figure \ref{fig:optimization_overview}, we organize this perspective into three closely related aspects: \emph{optimization data}, \emph{optimization objectives}, and \emph{optimization variables and methods}. Specifically,  \emph{optimization data} refers to the information available during optimization, including model parameters and input data. \emph{Optimization objectives} specify the numerical or behavioral properties to be preserved within a given evaluation scope.
\emph{Optimization variables and methods} describe which variables a method selects or adjusts and how it determines their values. The following subsections examine these three aspects in detail.

\subsection{Optimization Data}
\label{subsec:optimization_data}
The first optimization choice concerns the information used to determine the quantization configuration. Based on the scale and use of input data, we classify methods into \emph{no-input}, \emph{calibration-scale}, and \emph{training-scale} settings. Model parameters provide direct information about the weights, while input samples reveal activation distributions and model behavior. The available data therefore influence both the information that can guide quantization and the cost of extracting that information.

\subsubsection{No-Input Data}
No-input methods determine the quantization configuration without executing the model on calibration or training samples. Instead, they rely on pretrained model weights, stored model statistics, architectural properties, or analytical assumptions. This setting minimizes data requirements and avoids dependence on calibration-set selection, but it cannot directly observe input-dependent activation statistics, attention behavior, or KV-cache distributions.

A basic weight-only round-to-nearest (RTN) scheme derives scales from weight statistics and rounds each weight to the nearest quantization level~\cite{adaround2020}. Weight-distribution fitting instead selects reconstruction levels based on the empirical weight distribution or an assumed distribution. HQQ formulates weight-only quantization through half-quadratic optimization without requiring calibration samples~\cite{hqq2023}. Earlier work on neural-network quantization, such as DFQ, uses cross-layer equalization and bias correction to improve quantization without calibration data~\cite{dfq2019}. Some analytical methods further exploit assumptions about vector geometry rather than explicit samples. TurboQuant, for example, combines randomized transformations with analytically derived quantizers for high-dimensional vectors and KV-cache states without offline calibration~\cite{turboquant2025}. No-input quantization is attractive when calibration data are unavailable, private, or expensive to process.
Its main limitation is the absence of sample-based evidence for tailoring the quantization configuration to the deployment distribution.

\subsubsection{Calibration-Scale Data}
Calibration-scale methods use a limited set of representative inputs to collect activation statistics and intermediate outputs from the pretrained model, guiding the selection of its quantization configuration. The calibration set is typically much smaller than the original training corpus and is commonly used to determine activation ranges~\cite{smoothquant2022}, clipping thresholds~\cite{omniquant2023}, input second-moment matrices or associated Hessian information~\cite{gptq2022}, saliency scores~\cite{awq2023}, reconstruction targets~\cite{omniquant2023}, and KV-cache statistics~\cite{kvquant2024}. These inputs can support both direct statistical estimation and iterative reconstruction-based calibration.

This setting is widely used in post-training quantization of LLMs because relatively few sequences can already reveal important activation statistics and layer sensitivities.
GPTQ uses calibration activations to estimate second-order information for sequential weight quantization~\cite{gptq2022}. AWQ identifies activation-dependent salient weight channels and searches for protective scaling factors~\cite{awq2023}, while SmoothQuant estimates activation ranges to redistribute channel-wise quantization difficulty between activations and weights~\cite{smoothquant2022}. OmniQuant uses calibration inputs to optimize clipping and equivalent transformations through block-wise reconstruction~\cite{omniquant2023}. These examples illustrate how a limited input set can support different configuration-selection procedures.

Calibration data also support activation and KV-cache quantization. RPTQ uses representative activation statistics to reorganize channels with similar ranges~\cite{rptq2023}.
KVQuant uses offline calibration to determine nonuniform quantization levels for Keys and Values and per-channel scaling factors for Keys~\cite{kvquant2024}, while QServe uses Key activation statistics to determine the smoothing factors in SmoothAttention~\cite{qserve2024}. Synthetic inputs can also support calibration. In earlier work on convolutional networks, ZeroQ generates inputs that match stored batch-normalization statistics and uses them for post-training quantization~\cite{zeroq2020}.

The effectiveness of calibration-scale optimization depends on how well the selected inputs cover the distributions encountered during deployment. Sequence length, prompt domain, modality, and rare outlier behavior can all affect the resulting quantization parameters.

\subsubsection{Training-Scale Data}
Training-scale methods use input data to train or fine-tune low-bit models, updating model weights or quantization parameters to preserve or recover model quality under quantization. The data may originate from pretraining corpora, instruction or downstream datasets, distillation corpora, or sequences generated by a full-precision teacher.
These inputs provide language-modeling, task-supervision, or distillation signals throughout training.

LLM-QAT generates sequences from a full-precision language model and uses them to train the quantized model without requiring the original pretraining corpus~\cite{llmqat2023}. EfficientQAT uses samples from RedPajama for block-wise training followed by end-to-end optimization of quantization step sizes~\cite{efficientqat2024}. LR-QAT uses a subset of SlimPajama to learn low-rank weight updates under quantization~\cite{lrqat2024}, while BitDistiller combines quantization-aware training with self-distillation to improve sub-4-bit models~\cite{bitdistiller2024}. DB-LLM further uses training samples for deviation-aware distillation, adjusting the distillation emphasis according to prediction deviations associated with sample ambiguity to improve the quality of its dual-binarized model~\cite{dbllm2024}.

Instruction data can also guide the joint optimization of adaptation and quantization parameters. L4Q integrates LoRA with quantization-aware training by applying quantization to the combined pretrained weights and low-rank updates, while jointly optimizing the adapter parameters and quantization parameters during instruction fine-tuning~\cite{l4q2025}. DL-QAT also uses training data to optimize quantized weights through group-specific magnitude parameters and low-rank updates within the quantization operation~\cite{dlqat2024}. At larger training budgets, ParetoQ studies how to allocate training tokens between full-precision pretraining and quantization-aware fine-tuning across binary, ternary, and 2--4-bit settings~\cite{paretoq2025}. QuEST further explores training LLMs directly with quantized weights and activations, including stable training at 1-bit precision~\cite{quest2025}. Training data can also be used to learn low-bit models from scratch. BitNet ~\cite{bitnet2023} and BitNet b1.58 ~\cite{bitnetb1582024} incorporate binary and ternary weight quantization, respectively, into language-model pretraining, allowing the weights to be learned under the target quantization constraints throughout training.

Training-scale optimization can use broader data coverage and sustained parameter updates to compensate for quantization-induced degradation, particularly at very low precision. It typically requires more computation than calibration, and its effectiveness depends on the training budget, the trainable variables, and the distribution and quality of the data.

\begin{figure}[!t]
\centering
\includegraphics[width=0.85\textwidth]{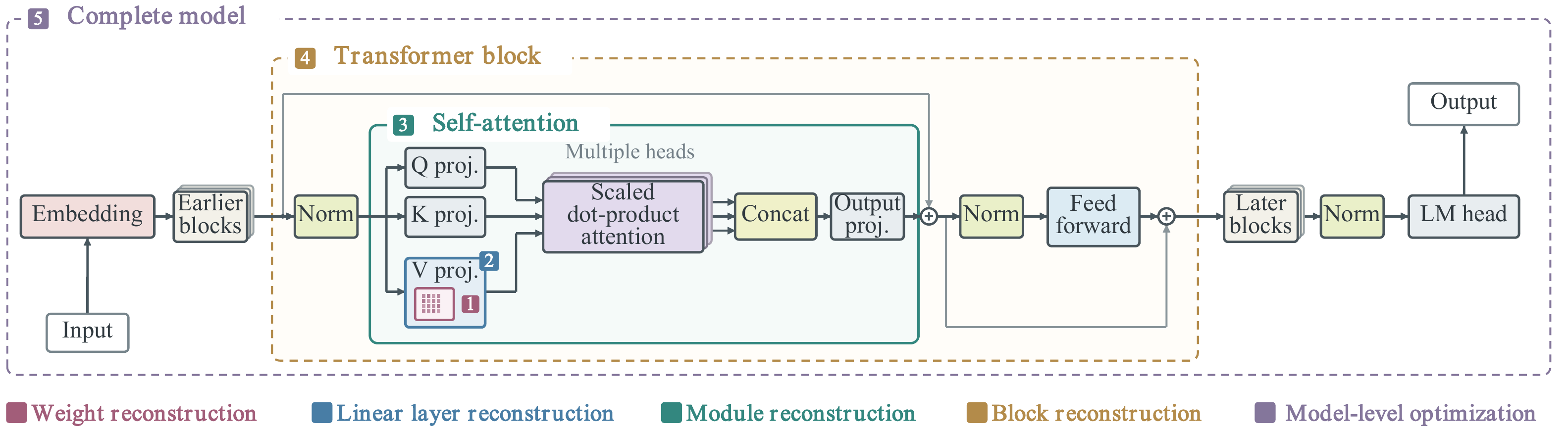}
\caption{
Evaluation scopes for quantization objectives.
Colored boundaries illustrate the scopes associated with weight reconstruction, linear-layer reconstruction, module reconstruction, Transformer-block reconstruction, and model-level optimization.
The corresponding objectives range from local reconstruction to model-level output distillation or task optimization.
}
\label{fig:quantization_objective_scopes}
\end{figure}

\subsection{Optimization Objectives}
\label{subsec:optimization_objective}
Given the available optimization data and model information, the next question is what criterion guides the selection of the quantization configuration.
Rather than classifying objectives by commonly used loss functions, such as mean-squared error, Hessian-weighted error, KL divergence or task loss, we organize them by their \emph{evaluation scope}. This scope identifies which parameters, intermediate computations, or model outputs are assessed, while the loss function specifies how their discrepancy or performance is measured. Accordingly, we distinguish five categories, namely \emph{weight reconstruction}, \emph{linear-layer reconstruction}, \emph{module reconstruction}, \emph{Transformer-block reconstruction}, and \emph{model-level optimization}. Figure~\ref{fig:quantization_objective_scopes} illustrates these scopes within the Transformer architecture, ranging from individual weight tensors to the complete model. The reconstruction objectives assess agreement with full-precision weights or intermediate outputs, whereas model-level objectives may preserve the output distribution of a reference model or directly optimize language-modeling and downstream-task performance.

\subsubsection{Weight Reconstruction}
Weight reconstruction measures the discrepancy between full-precision weights and their low-bit approximations without evaluating the resulting model computation.
For a weight matrix $\mathbf{W}$, a common objective minimizes the squared Frobenius reconstruction error:
\begin{equation}
    \min_{\boldsymbol{\psi}}
    \left\|
        \mathbf{W}
        -
        \widehat{\mathbf{W}}_{\boldsymbol{\psi}}
    \right\|_F^2,
    \qquad
    \widehat{\mathbf{W}}_{\boldsymbol{\psi}}
    =
    \mathcal{Q}
    \left(
        \mathbf{W};
        \boldsymbol{\psi}
    \right),
    \label{eq:parameter_space_reconstruction}
\end{equation}
where $\mathbf{W}$ denotes the full-precision weight matrix, $\boldsymbol{\psi}$ denotes the optimization variables, and $\mathcal{Q}(\mathbf{W};\boldsymbol{\psi})$ maps the weights to their quantized reconstruction values in the original weight space.
Because this objective does not require input activations, it is particularly suitable for no-input quantization and weight-distribution fitting.
HQQ is a representative example, optimizing weight quantization directly without calibration data~\cite{hqq2023}.
A related distribution-based approach is NF4, which constructs reconstruction levels from quantiles of an assumed normal distribution to represent pretrained weights~\cite{qlora2023}.

The objective in Eq.~(\ref{eq:parameter_space_reconstruction}) penalizes weight errors solely according to their squared magnitudes, without accounting for their effects on model computation. Consequently, two approximations with similar weight reconstruction error may produce different output errors when their perturbations lie along directions with different input-activation sensitivity. This limitation motivates reconstruction objectives that compare linear-layer outputs before and after quantization.

\subsubsection{Linear-Layer Reconstruction}
A more informative local objective preserves the output of a linear operator on representative activations.
For an input matrix $\mathbf{X}$ and weight matrix $\mathbf{W}$, a common objective is
\begin{equation}
        \min_{\boldsymbol{\psi}}
        \mathcal{L}_{\mathrm{lin}}(\boldsymbol{\psi}),
        \quad
        \mathcal{L}_{\mathrm{lin}}(\boldsymbol{\psi}) =
        \left\|
            \mathbf{X}\mathbf{W}
            -
            \mathbf{X}\widehat{\mathbf{W}}_{\boldsymbol{\psi}}
        \right\|_F^2
        =
        \operatorname{tr}
        \left(
            \Delta\mathbf{W}^{\top}
            \mathbf{X}^{\top}\mathbf{X}
            \Delta\mathbf{W}
        \right),
        \quad
        \Delta\mathbf{W}
        =
        \mathbf{W}
        -
        \widehat{\mathbf{W}}_{\boldsymbol{\psi}}.
    \label{eq:linear_layer_reconstruction}
\end{equation}
Here, the rows of $\mathbf{X}$ contain representative input activations, and $\widehat{\mathbf{W}}_{\boldsymbol{\psi}}$ is defined as in Eq.~(\ref{eq:parameter_space_reconstruction}). Unlike weight reconstruction, this objective accounts for input-dependent sensitivity through $\mathbf{X}^{\top}\mathbf{X}$, assigning larger penalties to perturbations along directions with greater activation energy.

This quadratic form connects linear-layer reconstruction to second-order sensitivity modeling. More generally, when the first-order term is negligible, the change in a differentiable loss caused by a small weight perturbation can be approximated as
\begin{equation}
    \Delta\mathcal{L}
    \approx
    \frac{1}{2}
    \operatorname{vec}
    \left(
        \Delta\mathbf{W}
    \right)^{\top}
    \mathbf{H}
    \operatorname{vec}
    \left(
        \Delta\mathbf{W}
    \right),
    \label{eq:sensitivity_weighted_reconstruction}
\end{equation}
where $\operatorname{vec}()$ stacks matrix columns and $\mathbf{H}$ is the Hessian of the chosen loss with respect to the vectorized weights, or a curvature approximation such as a Fisher information matrix. GPTQ uses approximate second-order information together with sequential error compensation for weight quantization~\cite{gptq2022}.
VPTQ uses second-order information derived from linear-layer output reconstruction to guide vector quantization~\cite{vptq2024}.

Other methods use calibration inputs to optimize linear-layer reconstruction more directly. AdaRound optimizes rounding decisions through reconstruction-aware calibration~\cite{adaround2020}, while AdaQuant jointly adjusts layer-wise quantization parameters using calibration activations~\cite{adaquant2020}. AQLM adapts additive codebooks to reduce output reconstruction error under representative input tokens~\cite{aqlm2024}. Related activation-aware methods, including AWQ, use activation statistics to identify salient weight channels and search for channel scaling factors that reduce linear-layer output reconstruction error~\cite{awq2023}.

\subsubsection{Module Reconstruction}
Module reconstruction evaluates quantization error over a complete functional module, such as self-attention, rather than treating every matrix multiplication independently.
These modules combine multiple linear projections with nonlinear operations, allowing quantization errors to interact within the computation.
Evaluating their joint output therefore captures effects that isolated linear-layer reconstruction may overlook.
For multi-head attention, a simplified full-precision computation can be written as
\begin{equation}
        F_{\mathrm{attn}}^{\mathrm{fp}}(\mathbf{X})
    =
    \operatorname{Concat}_{h=1}^{H}
    \left(
            \operatorname{softmax}
            \left(
                \frac{\mathbf{Q}_h\mathbf{K}_h^{\top}}
                     {\sqrt{d_h}}
            \right)
        \mathbf{V}_h
    \right)
    \mathbf{W}_O,
    \label{eq:attention_component}
\end{equation}
where $H$ is the number of attention heads and $d_h$ is the head dimension. The matrices $\mathbf{Q}_h$, $\mathbf{K}_h$, and $\mathbf{V}_h$ denote the query, key, and value representations obtained from $\mathbf{X}$ for head $h$, and $\mathbf{W}_O$ is the output projection matrix.
Quantization perturbations in the query and key projections jointly affect the attention probabilities, which in turn determine how errors in the value projections propagate to the module output.
The module-level objective therefore compares the output of the complete functional mapping:
\begin{equation}
        \min_{\boldsymbol{\psi}_{\mathrm{attn}}}
        \sum_{\mathbf{X}\in\mathcal{X}_{\mathrm{attn}}}
    \left\|
            F_{\mathrm{attn}}^{\mathrm{fp}}(\mathbf{X})
        -
            \widehat{F}_{\mathrm{attn}}
            \left(
                \mathbf{X};
                \boldsymbol{\psi}_{\mathrm{attn}}
            \right)
    \right\|_F^2,
    \label{eq:functional_component_reconstruction}
\end{equation}
where $\mathcal{X}_{\mathrm{attn}}$ contains representative input activations, $\widehat{F}_{\mathrm{attn}}$ denotes the quantized attention module, and $\boldsymbol{\psi}_{\mathrm{attn}}$ denotes the optimization variables within that module. Additional discrepancies on attention logits or probability maps may be included when preserving internal attention behavior is important.

APTQ accounts for the nonlinear attention computation when constructing sensitivity estimates for mixed-precision quantization~\cite{aptq2024}. BoA derives attention-aware second-order information from surrogates of attention reconstruction error, allowing dependencies among attention projections to influence weight quantization~\cite{boa2026}. TurboBoA extends this attention-aware formulation with joint quantization of multiple output channels, compensation for errors propagated from preceding quantized layers, and attention-aware refinement of quantization grids~\cite{turboboa2026}. Their distinction from conventional layer-wise objectives is therefore the scope at which quantization-induced perturbations are evaluated. The same principle applies to other structured components, including MLPs or specialized modules in emerging architectures. The defining property is that the preserved behavior corresponds to a functional computation involving multiple interacting operators rather than an isolated linear map.

\subsubsection{Transformer-Block Reconstruction}
Transformer-block reconstruction enlarges the optimization scope to include attention, MLP, normalization, and residual interactions within a complete block.
Let $B_{\ell}^{\mathrm{fp}}$ denote the $\ell$-th full-precision block and $\widehat{B}_{\ell}$ its quantized counterpart.
A generic block-level objective is
\begin{equation}
    \min_{\boldsymbol{\psi}_{\ell}}
    \sum_{\mathbf{X}\in \mathcal{X}_{\ell}}
    \left\|
            B_{\ell}^{\mathrm{fp}}(\mathbf{X})
        -
            \widehat{B}_{\ell}
            \left(
                \mathbf{X};
                \boldsymbol{\psi}_{\ell}
            \right)
    \right\|_F^2 ,
    \label{eq:transformer_block_reconstruction}
\end{equation}
where $\mathcal{X}_{\ell}$ contains representative input activations for the block and $\boldsymbol{\psi}_{\ell}$ denotes the optimization variables within it.
Compared with linear-layer reconstruction, this objective captures interactions among multiple quantized projections, transformations, nonlinearities, and residual paths.

Earlier work on neural-network quantization established block reconstruction as a way to capture cross-layer dependencies while limiting the optimization scope.
BRECQ applies this principle to architectural blocks in vision networks, balancing dependency modeling and generalization under limited calibration data~\cite{brecq2021}.
For Transformers, ZeroQuant optionally uses layer-by-layer knowledge distillation (LKD) to recover quantized Transformer blocks~\cite{zeroquant2022}, while OmniQuant optimizes clipping and equivalent transformations through block-wise calibration losses~\cite{omniquant2023}. EfficientQAT also includes block-level optimization before its later end-to-end stage~\cite{efficientqat2024}. Block reconstruction therefore provides a useful middle ground between highly local objectives and full-model optimization.
It captures important interactions within the Transformer architecture while remaining feasible with relatively limited calibration or training resources.

\subsubsection{Model-Level Optimization}
Model-level optimization evaluates the complete quantized model through either output distillation or direct task optimization. Let $f_{\mathrm{fp}}$ denote the full-precision reference model, $\widehat{f}_{\boldsymbol{\psi}}$ its quantized counterpart, and $\mathcal{D}$ the optimization dataset.

In output distillation, the quantized model is optimized to match the final outputs of the full-precision reference:
\begin{equation}
    \min_{\boldsymbol{\psi}}
    \sum_{\mathbf{x}\in\mathcal{D}}
    \mathcal{L}_{\mathrm{distill}}
    \left(
        f_{\mathrm{fp}}(\mathbf{x}),
        \widehat{f}_{\boldsymbol{\psi}}(\mathbf{x})
    \right),
    \label{eq:model_level_behavioral_optimization}
\end{equation}
where $\mathcal{L}_{\mathrm{distill}}$ measures disagreement between the predictions of the full-precision and quantized models. LLM-QAT generates synthetic sequences from a pretrained model and uses its output probabilities as soft targets to train a student under weight, activation, and KV-cache quantization~\cite{llmqat2023}. BitDistiller combines quantization-aware training with confidence-aware self-distillation to align the output distributions of full-precision and sub-4-bit models~\cite{bitdistiller2024}.

In task optimization, the quantized model is optimized directly using language-modeling or downstream-task supervision:
\begin{equation}
    \min_{\boldsymbol{\psi}}
    \mathcal{L}_{\mathrm{task}}
    \left(
        \widehat{f}_{\boldsymbol{\psi}};
        \mathcal{D}
    \right),
    \label{eq:model_level_task_optimization}
\end{equation}
where $\mathcal{L}_{\mathrm{task}}$ is evaluated using the targets provided by $\mathcal{D}$, such as next-token targets or instruction responses. LR-QAT performs language-modeling optimization through low-rank weight updates within the quantization operator, reducing the memory requirements of QAT~\cite{lrqat2024}. EfficientQAT follows block-wise reconstruction with an end-to-end stage that optimizes quantization step sizes on the target dataset while keeping the integer weights fixed~\cite{efficientqat2024}.
QA-LoRA supports task adaptation through group-wise low-rank updates that can be merged into the quantized backbone~\cite{qalora2024}, while L4Q jointly optimizes low-rank adapters and quantization parameters during instruction fine-tuning~\cite{l4q2025}.

Model-level optimization evaluates final predictive or generative behavior and typically involves backpropagation through the complete network when gradient-based updates are used. Its evaluation scope is distinct from the set of trainable variables, as an objective can be evaluated over the complete model even when updates are restricted to quantization parameters or low-rank adapters.

\subsection{Optimization Variables and Methods}
\label{subsec:optimization_variables}
After the optimization data and objectives have been specified, the remaining question is which variables are to be determined and which methods are used to obtain their values. The method-specific variable set $\boldsymbol{\psi}$ may include quantization parameters and discrete assignments, transformation and compensation parameters, and model or adaptation parameters. A method may determine several types of variables jointly or in separate stages. The solution procedure is a related but distinct choice, since the same type of variable can be determined through statistical and analytical construction, candidate search, or iterative and sequential updates. We first discuss the \emph{optimization variables} and then examine the \emph{optimization procedures} used to determine them. For optimization variables, we organize them into three groups, namely \emph{encoding and reconstruction variables}, \emph{transformation and compensation variables}, and \emph{model and adaptation parameters}.

\subsubsection{Encoding and Reconstruction Variables}
\label{subsubsec:encoding_reconstruction_variables}
Encoding and reconstruction variables determine how numerical values are encoded into low-bit codes and reconstructed, including scales, zero points, clipping thresholds, rounding decisions, codebook entries or assignments, and bit allocations. For integer quantization, scales and zero points determine the spacing and offset of the reconstruction grid, while clipping thresholds control the represented range. Their selection balances the clipping error of values outside this range against the resolution available to values within it. These parameters may be obtained from simple tensor statistics, searched over a restricted candidate set, or optimized according to reconstruction error. For example, HQQ directly optimizes low-bit weight parameters without calibration inputs~\cite{hqq2023}.

Rounding decisions determine which available reconstruction value is assigned to each weight. Even when scales and clipping thresholds are fixed, these decisions can be selected according to a layer or block reconstruction objective, allowing the combined effect of quantization errors to influence individual assignments. SignRound introduces trainable rounding offsets together with clipping parameters for LLM weight quantization~\cite{signround2024}. Such auxiliary variables determine the final low-bit codes while keeping the pretrained weights as the reference being approximated.

Codebook-based methods such as AQLM ~\cite{aqlm2024} and VPTQ ~\cite{vptq2024} additionally determine discrete assignments and reconstruction vectors. The codebook entries specify the numerical reconstruction values, while the assignments determine which entries are used to represent each weight or group. SqueezeLLM provides a scalar example by selecting nonuniform reconstruction values through sensitivity-weighted clustering~\cite{squeezellm2023}.

These variables are coupled because changing the codebook can change the preferred assignments, and changing the assignments can alter the optimal reconstruction values.
The selected representation and parameter-sharing granularity determine both the form and the number of adjustable encoding variables.

\subsubsection{Transformation and Compensation Variables}
\label{subsubsec:transformation_compensation_variables}
Transformation and compensation variables specify the scaling, shifting, rotation, or auxiliary components used to facilitate low-bit approximation or compensate for quantization error. Some transformations are constructed analytically or from simple statistics, whereas others are optimized from calibration data. SmoothQuant determines equivalent channel scaling from activation and weight ranges~\cite{smoothquant2022}. OmniQuant learns clipping and equivalent transformations through block-wise calibration~\cite{omniquant2023}. AWQ searches activation-aware scaling configurations that rescale weight channels together with an inverse transformation of their inputs~\cite{awq2023}.

For equivalent transformations, the variables must satisfy the relations needed to preserve the full-precision computation, such as inverse pairing for scaling, matching bias corrections for shifting, and orthogonality for rotations. SpinQuant makes rotation matrices learnable while keeping the underlying pretrained model weights fixed~\cite{spinquant2024}. The optimized matrices determine how information is redistributed across channels before quantization. The location, structure, and sharing of transformation parameters determine which weight and activation distributions can be adjusted together, as well as whether the corresponding operations can be absorbed into neighboring operators.

Low-rank or residual compensation methods similarly determine auxiliary parameters that recover information not represented by the low-bit backbone. In a low-rank branch, the factors approximate the remaining quantization residual, with the rank controlling the correction capacity and parameter overhead. LQER constructs low-rank approximations of weight quantization errors and further introduces activation-dependent scaling to improve their reconstruction~\cite{lqer2024}. These compensation factors can be determined separately after quantization or optimized together with the low-bit representation. When the correction remains as an additional inference branch, its storage and execution costs must be considered alongside the reduction in approximation error.

\subsubsection{Model and Adaptation Parameters}
\label{subsubsec:model_adaptation_parameters}
Model and adaptation parameters extend the adjustable variable set to model weights or trainable adaptation modules, enabling model behavior to be optimized under quantization constraints. Under conventional PTQ, pretrained model weights are generally not retrained, and $\boldsymbol{\psi}$ is restricted to quantization, transformation, or compact compensation variables. Under QAT, some or all model parameters can instead be updated under simulated quantization. LLM-QAT ~\cite{llmqat2023}, EfficientQAT ~\cite{efficientqat2024}, LR-QAT ~\cite{lrqat2024}, and BitDistiller ~\cite{bitdistiller2024} exemplify different ways of enlarging or restricting the trainable variable set to recover low-bit accuracy.

The trainable variable set can also change across optimization stages. EfficientQAT first updates model weights and quantization parameters within individual blocks, and then restricts end-to-end optimization to quantization step sizes~\cite{efficientqat2024}. This illustrates that the scope over which an objective is evaluated does not determine how many model parameters must be updated. An objective evaluated over the complete model can still act on a restricted set of quantization or adaptation parameters, reducing the amount of trainable state while accounting for interactions among modules.

Adaptation parameters provide another way to restrict the update space. QLoRA freezes the quantized pretrained model and updates low-rank adapters using gradients propagated through the model~\cite{qlora2023}. QA-LoRA constrains the adaptation structure through group-wise operators so that the learned updates can be integrated into the quantized model~\cite{qalora2024}. L4Q further combines low-rank adaptation with quantization-aware training, jointly optimizing adaptation and quantization parameters while applying quantization to the combined weights~\cite{l4q2025}. These approaches differ in whether model weights, quantizer parameters, or adaptation factors are trainable, and in how the learned updates are represented in the final model. A low-rank module may serve quantization-error reconstruction, task adaptation, or both, depending on the objective used to determine its parameters. This connection explains why PTQ and QAT remain useful conventional regime labels, while the design-oriented view focuses more directly on the actual variables being selected.

\subsubsection{Optimization Methods}
\label{subsubsec:optimization_methods}
The variables above can be determined through different numerical procedures, and the appropriate procedure depends on both the representation and objective. We discuss three common types of procedures, namely statistical and analytical construction, candidate search, and iterative and sequential updates.

Statistical and analytical construction determines variables directly from tensor statistics or analytical rules. Scales and clipping ranges may be obtained from tensor statistics or analytical error models. For example, ACIQ derives clipping thresholds under Gaussian or Laplace distribution assumptions by balancing clipping and quantization errors~\cite{aciq2019}. The required information can come from pretrained weights alone or from activation statistics collected on calibration inputs.
Once the migration strength is specified, SmoothQuant constructs equivalent channel scales from activation and weight ranges~\cite{smoothquant2022}. Such procedures avoid iterative updates driven by a reconstruction or task loss and usually incur a low optimization cost. Their effectiveness depends on whether the selected statistics and construction rules capture the factors that matter for quantization. Interactions between quantization errors and downstream computations are represented only to the extent that those rules account for them.

Candidate search evaluates candidate configurations under a specified objective and selects those with lower error or better model quality. Simple scales or clipping ranges may be obtained through low-dimensional search, such as a grid over clipping ratios or scaling strengths. AWQ searches activation-aware scaling configurations by varying a low-dimensional parameter and evaluating the resulting reconstruction error on calibration inputs~\cite{awq2023}. Search can also determine discrete code assignments. AQLM uses beam search to update these assignments with the codebooks held fixed, seeking to reduce linear-layer output reconstruction error~\cite{aqlm2024}. These procedures do not require differentiating through the quantization operation, but their cost increases with the number of candidates and the cost of evaluating each candidate.
Restricted or coordinate-wise search can make optimization practical, although it may miss configurations that require coordinated changes across multiple variables.

Iterative and sequential updates determine variables through repeated refinement or sequential updates that account for previously determined values and their effects on the remaining variables. This category includes procedures such as sequential second-order error compensation and gradient-based optimization.

Second-order methods use Hessian information, or approximations to it, to account for how quantization perturbations affect the objective. For squared linear-layer reconstruction, the relevant curvature can be obtained from correlations among calibration inputs, without computing the Hessian of the full model loss. GPTQ is representative of sequential second-order optimization, quantizing weights in sequence while compensating for the resulting error in the remaining unquantized weights~\cite{gptq2022}. Its updates use inverse-Hessian information to distribute the error across coupled weight coordinates. Damping and matrix factorizations support numerical stability, while batched updates improve computational efficiency. Such procedures account for dependencies that independent rounding does not capture, but require additional memory and computation to collect, store, and process curvature information. Their effectiveness also depends on how well the chosen reconstruction objective reflects the behavior to be preserved.

Gradient-based methods optimize trainable variables through backpropagation. They support both calibration-based PTQ, as in OmniQuant ~\cite{omniquant2023}, and QAT, as in LLM-QAT ~\cite{llmqat2023} and EfficientQAT~\cite{efficientqat2024}. The selected objective provides an optimization signal for the trainable subset of $\boldsymbol{\psi}$, while other variables remain fixed or are updated in separate stages. Because rounding has zero derivatives almost everywhere and is discontinuous at its thresholds, practical methods commonly use surrogate gradients, such as straight-through estimators, to propagate this signal through simulated quantization. Optimization can be performed at the layer or block level to limit memory use, or across the full model to account for interactions among modules. The computational cost depends on the number of trainable parameters, the number of optimization steps, and the scope of backpropagation, including the storage required for activations and optimizer states.

These procedures can be combined within a single method. Statistical or analytical estimates may initialize variables that are subsequently refined by candidate search or iterative and sequential updates, while discrete assignments and continuous reconstruction parameters may be updated in alternating stages. The solution procedure should therefore be considered together with the variables it acts on and the objective used at each stage. The optimization perspective characterizes how a low-bit configuration is determined through the available data and model information, the objectives and their evaluation scopes, and the adjustable variables and solution procedures. These choices distinguish methods within the same PTQ or QAT regime and help explain differences in model quality, data requirements, and optimization cost. Together, they connect the representation structure with the process used to construct the quantized model.

%% file: Sections/5-system.tex
\section{System: Realizing Efficient Execution}
\label{sec:system}

\begin{figure}[!t]
\centering
\includegraphics[width=0.95\linewidth]{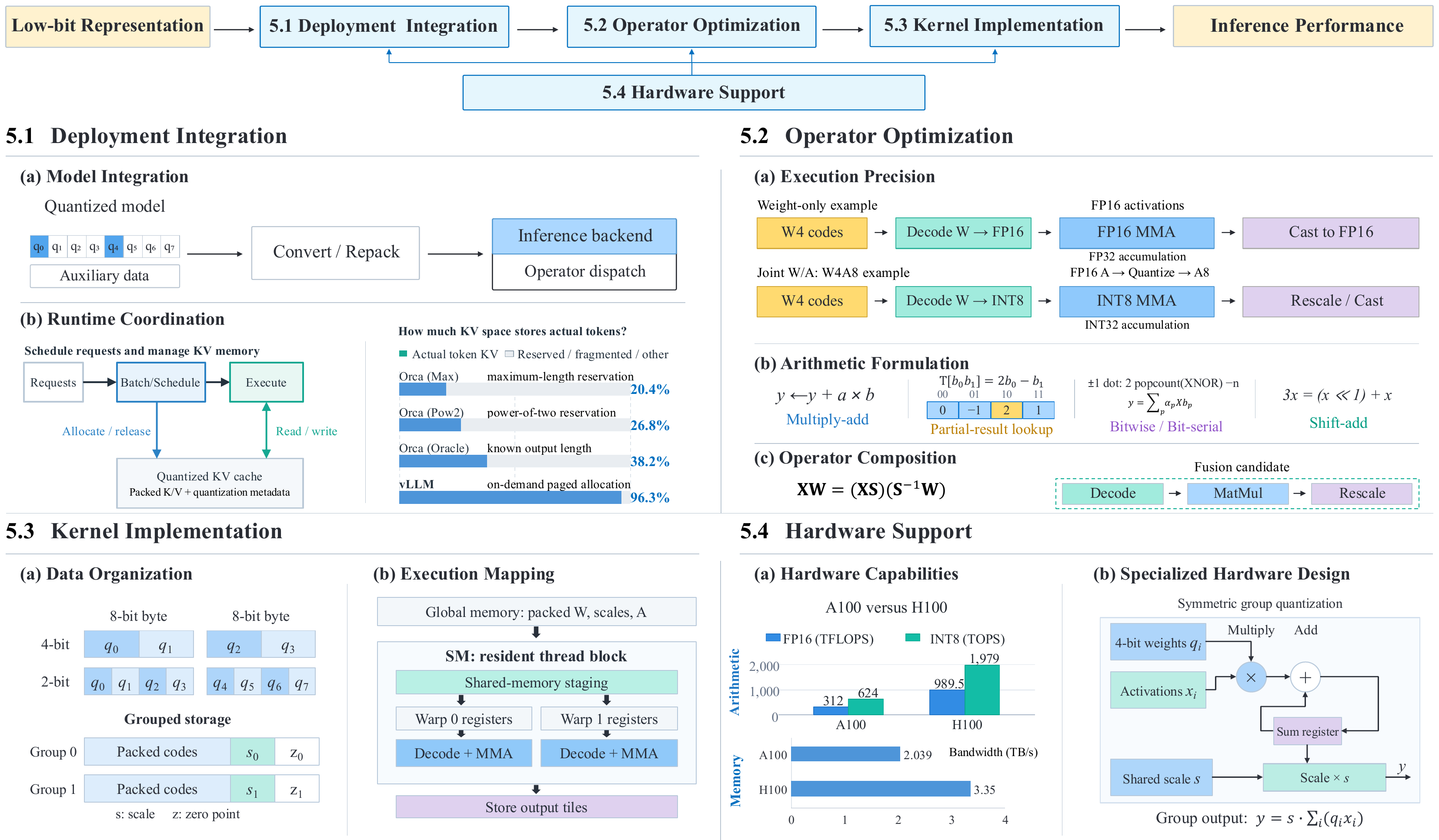}
\caption{
Overview of the system perspective for LLM quantization.
Deployment integration, operator optimization, and kernel implementation organize low-bit model execution, while hardware support provides the arithmetic and memory capabilities on which these implementations rely.
}
\label{fig:system_overview}
\end{figure}

The system perspective examines how low-bit representations are integrated into an inference system and executed on a target device.
Building on the representation and optimization perspectives, it considers how discrete codes and retained auxiliary metadata are loaded, processed, and managed across the software and hardware stack. Compact storage alone does not guarantee lower latency or higher throughput, since decoding, metadata access, format conversion, and runtime overhead can offset the benefits of reduced precision. System realization therefore determines how numerical compression translates into practical deployment gains.
As illustrated in Figure \ref{fig:system_overview}, we organize this perspective into four complementary aspects: \emph{deployment integration}, \emph{operator optimization}, \emph{kernel implementation}, and \emph{hardware support}.

\emph{Deployment integration} addresses model adaptation and runtime management, including loading, backend selection, and resource allocation. \emph{Operator optimization} specifies execution precisions, arithmetic formulations, and the composition of tensor computations. \emph{Kernel implementation} realizes these computations through data organization and execution mapping on the target device. \emph{Hardware support} concerns the arithmetic and memory capabilities available for execution, together with specialized designs that adapt these capabilities to low-bit representations. These aspects are closely related, and a single method may contribute to more than one.
A W4A16 execution path illustrates their interaction. Deployment integration loads packed 4-bit weights and their metadata into a compatible backend. Operator optimization specifies dequantization to FP16 followed by matrix multiplication with FP16 activations. Kernel implementation schedules weight decoding in registers and matrix multiply-accumulate instructions, while hardware support supplies FP16 Tensor Core computation and memory bandwidth~\cite{marlin2024}. These choices require consistency in the weight layout, scaling rules, and supported instruction formats.

\subsection{Deployment Integration}
Deployment integration encompasses model preparation for a compatible execution backend and the coordination of resources and requests during inference. We organize the discussion around two complementary aspects, \emph{model integration} and \emph{runtime coordination}.

\paragraph{Model Integration}
At model preparation and loading, the framework must map the stored representation to compatible operator implementations. This requires agreement on the interpretation of codes, scales, zero points, codebooks, and any retained higher-precision components. Because nominal bit width alone does not specify grouping, data layout, or metadata conventions, integration may involve checkpoint conversion, weight repacking, and model-graph adaptation for the selected backend. AutoGPTQ~\cite{autogptq2023}, AutoAWQ~\cite{autoawq2024}, and bitsandbytes~\cite{bitsandbytes2022} provide interfaces that connect quantized representations and operators to existing model implementations. TensorRT-LLM incorporates quantized model execution and optimized Transformer operators into an inference engine~\cite{tensorrtllm2024}.

\paragraph{Runtime Coordination}
During serving, the runtime must coordinate these computations with the management of compressed model states. Reduced weight and KV-cache footprints can accommodate larger batches or longer contexts, but realizing the resulting performance benefits requires compatible memory allocation, cache updates, batching, and request scheduling.
For example, PagedAttention in vLLM organizes KV caches into blocks to reduce allocation waste and support sharing of reusable cache blocks~\cite{vllm2023}.
Integrating quantized KV caches into such a runtime additionally requires allocation and update policies to account for both compressed entries and their associated metadata, with access conventions matched to the attention operators. The available memory savings must therefore be considered together with the cost of accessing and processing the compressed states. Atom and QServe illustrate this coordination in complete low-bit serving systems. Atom combines low-bit computation with specialized kernels and serving optimizations~\cite{atom2023}, while QServe integrates weight, activation, and KV-cache quantization in a W4A8KV4 serving stack~\cite{qserve2024}.

\subsection{Operator Optimization}
Operator optimization organizes the tensor computations required for low-bit inference. We organize the discussion around three related aspects, \emph{execution precision}, \emph{arithmetic formulation}, and \emph{operator composition}, which respectively address the selection of numerical formats, representation-specific arithmetic, and the combination of adjacent operations to reduce online overhead. These decisions specify the numerical and computational structure of execution and must respect the grouping and scaling conventions of the representation, together with the required rounding and accumulation behavior.

\paragraph{Execution Precision}
Execution precision specifies the numerical formats used for operands, intermediate results, and accumulation, together with the conversions between computational stages.
For linear layers, weight-only quantization combines low-bit weights with higher-precision activations, as in GPTQ ~\cite{gptq2022} and AWQ~\cite{awq2023}.
A common execution path reconstructs weights in the operand format used for matrix multiplication, while activations remain in FP16 or BF16. When a representation retains additional higher-precision components, their contributions must also be evaluated and combined with those of the quantized components. For example, SpQR ~\cite{spqr2023} and SqueezeLLM ~\cite{squeezellm2023} combine dense low-bit and sparse higher-precision components, whose respective matrix products contribute to the same output.

When activations are also quantized, the execution path includes activation quantization, low-precision multiplication, accumulation, and output rescaling.
The multiplication can use a single low-precision path or combine low-precision and higher-precision branches to handle outliers. LLM.int8() separates outlier dimensions for higher-precision computation and uses INT8 arithmetic for the remaining dimensions~\cite{llmint82022}. SmoothQuant uses equivalent channel-wise rescaling to enable regular INT8 computation without a runtime outlier branch~\cite{smoothquant2022}, while ZeroQuant combines weight and activation quantization with optimized Transformer operations~\cite{zeroquant2022}. These precision decisions also apply to attention, where score computation, normalization, and value aggregation may use different numerical formats. Numerical-format conversions must be coordinated across these stages, and KV-cache storage precision alone does not determine the arithmetic used to consume the cached values. SageAttention illustrates an attention path in which selected computations use INT8 arithmetic while other stages retain higher precision~\cite{sageattention2025}.

\paragraph{Arithmetic Formulation}
Beyond selecting execution precisions, operator optimization determines how tensor operations are evaluated using the structure of the low-bit representation. Binary-coded and bit-plane representations may support lookup-based computation, bitwise operations, or bit-serial accumulation, while suitable power-of-two decompositions admit shift-add formulations. BiQGEMM reuses precomputed results in binary-coded computation~\cite{biqgemm2020}, and LUT-GEMM applies lookup-based matrix multiplication to low-bit LLM inference~\cite{lutgemm2024}. ShiftAddLLM develops representations and computational paths that replace general multiplications with shift-add operations~\cite{shiftaddllm2024}. Lookup-based evaluation of partial results differs from codebook lookup used to reconstruct operands before multiplication.
The benefit of a formulation therefore depends on the arithmetic avoided relative to the additional work required for table construction, indexing, decoding, and accumulation.

\paragraph{Operator Composition}
The selected precisions and arithmetic formulations determine the computations required for execution. Operator composition organizes these computations with neighboring operations and identifies online steps that can be eliminated or combined. Where algebraically valid, static scaling and transformations can be absorbed into model parameters or adjacent operations. For example, SmoothQuant folds channel-wise smoothing factors into the parameters of preceding layers, reducing the work required during inference~\cite{smoothquant2022}. Operations that remain online can be considered for fusion with their consumers. For example, decoding and rescaling may be combined with matrix multiplication to avoid materializing intermediate tensors~\cite{finequant2023,flute2024}. At the operator level, the decision concerns which computations can be grouped and which intermediate tensors or repeated conversions can be eliminated, subject to the required numerical behavior and data dependencies. Kernel implementation then determines the data layouts, thread assignments, instruction sequences, and memory accesses needed to realize the combined computation~\cite{marlin2024}.

\subsection{Kernel Implementation}
\label{subsec:kernel_implementation}
Kernel implementation translates the selected arithmetic formulation and operator composition into executable routines for a target device. A single operator may require several kernels, while one fused kernel may implement several adjacent operations. We organize the discussion around two related aspects, \emph{data organization} and \emph{execution mapping}, which respectively determine how codes and metadata are arranged and how computations and data movement are mapped to device resources.

\paragraph{Data Organization}
Data organization determines how packed codes and their metadata are arranged for efficient access during computation. Two 4-bit codes or four 2-bit codes fit in a byte, but efficient execution may require further reordering to align with vectorized loads, computation tiles, or matrix-instruction operand layouts. Scales, zero points, and codebooks must likewise be arranged to limit metadata traffic and enable reuse. For a fixed tensor and metadata types, finer quantization groups increase the number of parameter sets that must be stored, while the access cost depends on how these parameters are retrieved and shared across computations. FLUTE illustrates this joint organization of codes and metadata. It restructures quantized weights offline to reduce unpacking overhead and vectorizes and replicates lookup tables to improve table access~\cite{flute2024}.

\paragraph{Execution Mapping}
Execution mapping assigns computation tiles to threads and schedules data movement, decoding, and arithmetic. For paths that require reconstructed operands, compressed tiles can be decoded in registers or shared memory and immediately consumed by matrix computation. This avoids materializing a complete high-precision tensor in global memory and reduces the associated traffic. FineQuant implements GPU GEMM kernels that perform dequantization during computation~\cite{finequant2023}. MARLIN coordinates packed layouts, memory movement, dequantization, and tensor-core instruction execution to improve weight-only inference~\cite{marlin2024}.

Efficient execution of these fused kernels requires balancing data reuse and parallelism against register and shared-memory usage~\cite{marlin2024,flute2024}. Tile sizes, thread assignments, and instruction schedules determine this balance. For example, FLUTE duplicates lookup tables to reduce shared-memory bank conflicts, trading additional on-chip storage for more efficient access~\cite{flute2024}. Suitable configurations vary with the workload because prefill and decoding differ in matrix dimensions, data reuse, and available parallelism~\cite{flute2024}. A configuration suited to one phase may therefore be inefficient in the other.

The workload-dependent mapping choices can be implemented manually or explored through compiler-based generation and tuning. In the compiler-based path, code generation converts candidate layouts and schedules into device code, and tuning evaluates alternatives to select a configuration for the target device and workload. Ladder uses hardware-aware tensor transformations and compiler lowering to generate implementations of low-precision computations~\cite{ladder2024}. Kernel libraries provide reusable implementations for different precision configurations and computational requirements. BitBLAS supports mixed-precision matrix multiplication, including W4A16 and W2A16 configurations~\cite{ladder2024}, while NVIDIA Transformer Engine provides scaling and casting routines alongside low-precision Transformer kernels~\cite{transformerengine2024}. For attention, FlashInfer combines customizable templates and just-in-time compilation with load balancing across GPU execution resources to accommodate heterogeneous KV-cache layouts and dynamic workloads~\cite{flashinfer2025}. The resulting implementations should be evaluated using kernel latency, memory traffic, and temporary-storage requirements across the workload shapes they are intended to serve.

\subsection{Hardware Support}
\label{subsec:hardware_support}
Hardware support concerns the device capabilities on which low-bit execution relies and the hardware designs that extend or specialize these capabilities. We first examine arithmetic and memory support together as \emph{hardware capabilities}, since efficient execution requires both suitable computation and sufficient data supply. We then discuss \emph{specialized hardware designs}, from arithmetic units to accelerator architectures, that exploit the structure of quantized representations.

\paragraph{Hardware Capabilities}
Hardware capabilities encompass arithmetic support and the resources that supply operands and metadata to the compute units. Arithmetic support specifies the operand formats, precision combinations, and accumulation modes that a device can execute directly. Instruction shapes and mechanisms for conversion and scaling further constrain how computations are mapped to these capabilities. Storage precision must therefore be distinguished from arithmetic precision. For example, 4-bit weights may be reconstructed in a wider format before multiplication or consumed by compatible low-precision arithmetic. The relevant question is which parts of the selected computation have direct hardware support and which require additional operations.

Numerical formats should be matched to the arithmetic and conversion mechanisms available on the target device. For FP8 formats such as E4M3 and E5M2, execution must coordinate format conversion, scaling, and accumulation using the mechanisms supported by the device~\cite{fp8formats2022,fp8lm2023,fp8ptq2024}. FP4 encodings and scaling schemes, such as those explored in LLM-FP4~\cite{llmfp42023}, must likewise be mapped to supported arithmetic and conversion operations. Microscaling (MX) formats additionally associate narrow element representations with shared block scales, making scale handling part of the execution interface~\cite{microscaling2023,ocpmx2023}.
Their efficiency depends on how the device processes both element values and their associated scales.

The memory system determines how much data can be retained near the compute units and how quickly operands and metadata can be supplied. Off-chip memory bandwidth limits data-transfer rates, while on-chip storage capacity and bandwidth constrain the amount of resident data and the rate at which it can be accessed~\cite{sze2017efficient}. Low-bit storage can reduce off-chip traffic even when multiplication uses a wider format, as demonstrated by weight-only inference implementations that reconstruct low-bit weights within the computation kernel~\cite{awq2023}. The resulting benefit must be assessed together with metadata traffic, unpacking and dequantization operations, and any intermediate storage or data movement required by the implementation~\cite{qserve2024}. Performance therefore depends jointly on compute throughput, memory bandwidth, and storage capacity, as illustrated by analyses of FPGA-based spatial acceleration~\cite{fpgaspatialllm2024}.

\paragraph{Specialized Hardware Design}
Specialized hardware design adapts arithmetic units, data paths, or memory organization to exploit the structure of low-bit representations. At the arithmetic-unit level, MixPE exploits group-shared quantization parameters to apply dequantization after group-level computation and uses shift--add processing to reduce arithmetic overhead~\cite{mixpe2024}. BitMoD uses bit-serial processing to support multiple low-bit datatypes~\cite{bitmod2025}, while XtraMAC provides a datatype-adaptive multiply-accumulate architecture for mixed-precision FPGA execution~\cite{xtramac2026}. LUT Tensor Core introduces dedicated support for lookup-based matrix multiplication, including hardware mechanisms for table reuse and different precision combinations~\cite{luttensorcore2024}.

At the accelerator-system level, specialized arithmetic is coordinated with dataflow, buffering, and memory organization. FlightLLM combines FPGA computation resources with a memory hierarchy that keeps activations on chip during decoding~\cite{flightllm2024}. TerEffic combines ternary computation units with tailored memory architectures, using fully on-chip execution for smaller models and an HBM-assisted design for larger ones~\cite{tereffic2025}. These designs illustrate how arithmetic capabilities and data-supply mechanisms can be developed together to exploit compact representations.

Efficient low-bit execution depends on matching the quantized representation to an execution path suited to the target hardware and workload. The resulting gains reflect the balance between reduced storage and data movement and the additional costs of decoding, scaling, and runtime management. Evaluation should therefore report measured memory consumption, latency, and throughput under specified hardware, batch sizes, context lengths, and inference phases.

%% file: Sections/6-evaluation.tex
\input{Table/1-quantization_method_comparison}

\section{Evaluation: Metrics and Benchmarks}
\label{sec:benchmark}
Benchmarking quantized LLMs should answer three questions at the same time: how much model quality is preserved, whether inference becomes faster, and how much storage and runtime memory are saved. These questions address distinct aspects of quantization performance. Following this distinction, we examine \emph{model quality}, \emph{runtime efficiency}, and \emph{resource consumption} in turn, discussing the relevant metrics and comparison requirements within each dimension. The three dimensions should be reported together because an improvement in one can hide a regression in another. For example, retaining outliers in high precision may preserve quality while reducing the effective compression ratio, whereas an irregular codebook may reduce storage but introduce decoding overhead that increases latency. To support a systematic assessment of these trade-offs, we summarize the relevant metrics, reported results, and evaluation datasets. Table~\ref{tab:benchmark_metrics} provides the definitions of metrics across these dimensions. Tables~\ref{tab:benchmark_llama2_weight_only} and~\ref{tab:benchmark_llama2_w4a4} summarize reported results for representative methods under different quantization settings. Table~\ref{tab:benchmark_downstream_suite} presents commonly used evaluation datasets.

\subsection{Model Quality}
\label{subsec:benchmark_model_quality}
Model quality measures whether language modeling, reasoning, knowledge, coding, and instruction-following capabilities survive quantization. We organize this evaluation into five categories: \emph{language modeling}, \emph{task-level}, \emph{long-context}, \emph{agentic and tool-use}, and \emph{safety} evaluation. Specifically, language modeling assesses next-token prediction through perplexity. Task-level evaluation covers language understanding, commonsense reasoning, knowledge and reasoning, mathematical and general reasoning, code generation, instruction following, and truthfulness. Long-context evaluation examines information retrieval and reasoning over extended inputs. Agentic and tool-use evaluation tests planning and interaction across multiple steps. Safety evaluation assesses whether safety alignment is preserved, including harmful-request refusal, jailbreak resistance, and over-refusal on benign inputs. Together, these evaluations characterize capability preservation beyond what a single metric can capture.

\subsubsection{Language Modeling Evaluation}
Perplexity (PPL) measures next-token prediction performance and is widely used to assess language-modeling degradation after quantization. Given a token sequence $x_{1:T}$, it is defined as
\begin{equation}
    \mathrm{PPL}=\exp \left(-\frac{1}{T}\sum_{t=1}^{T}\log p(x_t\mid x_{<t})\right),
\end{equation}
where lower values indicate better predictive performance. Common evaluation corpora include WikiText-2~\cite{wikitext2_2016} and C4~\cite{c4_2020}. WikiText-2 is popular because it is small, fast, stable, and easy to reproduce, while C4 provides a larger web-derived distribution and is useful for checking whether a method generalizes beyond a narrow corpus. Evaluating on both corpora provides a compact first-line test of language-modeling degradation before more expensive task-level evaluation. Quantized models should be compared with their full-precision counterparts under the same evaluation conditions. Below, we discuss reported results for \emph{weight-only quantization} and \emph{joint weight-activation quantization} separately.

\input{Table/2-evaluation_metrics}

\input{Table/3-weight_only_perplexity}

\paragraph{Weight-Only Quantization}
Table~\ref{tab:benchmark_llama2_weight_only} summarizes reported WikiText-2 PPL for weight-only quantization on Llama models~\cite{llama2023,llama2_2023,llama3herd2024}, primarily covering W4A16, W3A16, and W2A16 settings. All results are collected from the original papers or subsequent studies reporting results for these methods. The table also lists the average bits per weight reported in these sources. The reported results illustrate the progression of weight-only quantization from four-bit configurations toward more aggressive compression. At approximately four bits, many methods achieve perplexity close to the full-precision baseline, making W4A16 a practical deployment option that balances model quality and weight storage. Moving to three bits offers further compression while retaining relatively low perplexity with suitable methods. At approximately two bits, however, degradation becomes more pronounced and the gap between methods widens substantially. Progress at this precision therefore increasingly depends on advances in representation design and optimization rather than simply reducing the bit width of an existing quantizer.

A notable direction is the move beyond uniform scalar quantization toward more flexible representations. Vector quantization methods such as QuIP\#~\cite{quipsharp2024} and GPTVQ~\cite{gptvq2024} show clear advantages over several scalar baselines at approximately two bits, highlighting the potential of jointly encoding multiple weights under a limited bit budget. At the same time, the competitive results of EfficientQAT~\cite{efficientqat2024} indicate that adapting model parameters can also improve quality at very low precision without requiring vector codebooks. These trends point toward complementary advances in representation and optimization: richer encodings improve how limited bits are used, while parameter optimization helps the model accommodate quantization error. As weight precision decreases, the central challenge shifts from achieving compression alone to preserving model quality with representations and optimization procedures that remain practical to deploy.

\paragraph{Joint Weight-Activation Quantization}
\label{subsec:benchmark_w4a4}
Table~\ref{tab:benchmark_llama2_w4a4} summarizes reported WikiText-2 PPL for joint weight-activation quantization under W4A4 and W6A6 configurations. Beyond weight approximation, these settings introduce activation quantization error. Managing this error requires accounting for input-dependent outliers, while efficient execution typically relies on compatible low-precision matrix-multiplication kernels. The bit-width column also specifies KV-cache precision where available.

The reported results illustrate the increasing difficulty of extending low-bit quantization from weights alone to both weights and activations. At W6A6, several methods retain perplexity close to the full-precision baseline, whereas W4A4 introduces a more demanding accuracy constraint. Nevertheless, the relatively low perplexity achieved by several W4A4 methods indicates substantial progress toward preserving model quality while reducing the precision of both matrix-multiplication operands. This extends the goal of quantization from weight compression toward low-precision computation, although practical acceleration still requires compatible kernels and hardware support.

\input{Table/4-weight_activation_perplexity}

A prominent direction in this progression is the use of distribution transformations to make activations easier to quantize. The W4A4 results suggest that reducing bit widths within an existing quantization scheme is often insufficient; the distributions presented to the quantizer also need to be considered. Rotation-based methods such as DuQuant~\cite{duquant2024} and QuaRot~\cite{quarot2024}, together with learned transformations such as those in FlatQuant~\cite{flatquant2024}, demonstrate the potential of redistributing large magnitudes before quantization. These results support the growing emphasis on jointly designing transformations and quantization parameters, rather than relying on quantizer adjustments alone. Further progress requires preserving these quality gains while limiting the runtime overhead of transformations and quantization, so that four-bit computation delivers practical inference benefits.

\subsubsection{Task-level Evaluation}
\label{subsec:benchmark_downstream}
Although PPL offers an initial measure of quantization-induced degradation, assessing its impact on specific model capabilities requires task-level evaluation. Task-level evaluation examines whether quantized LLMs retain the ability to perform specific tasks beyond next-token prediction. A common protocol is zero-shot evaluation, in which the model performs a task without demonstrations in the prompt. Depending on the model and task, few-shot or generative evaluation can be added to reduce sensitivity to a single prompting regime. For different datasets, performance is assessed by scoring candidate answers or evaluating generated responses. The scoring procedure should match the task, such as accuracy for question answering, functional correctness for code generation, or constraint satisfaction for instruction following. 

\input{Table/5-model_quality_benchmarks}

Table~\ref{tab:benchmark_downstream_suite} summarizes representative benchmarks across these seven categories.
For \emph{language understanding}, LAMBADA evaluates contextual word prediction by requiring the model to infer the final word from passage-level context~\cite{lambada2016}. BoolQ~\cite{boolq2019} and RACE~\cite{race2017} assess reading comprehension through yes/no questions and multiple-choice questions, respectively. For \emph{commonsense reasoning}, PIQA ~\cite{piqa2020} evaluates physical commonsense, while HellaSwag ~\cite{hellaswag2019} tests the plausibility of event continuations. WinoGrande ~\cite{winogrande2019} examines reference resolution using contextual and commonsense cues, and Social IQa ~\cite{socialiqa2019} assesses understanding of intentions, reactions, and social consequences. CommonsenseQA ~\cite{commonsenseqa2019} focuses on everyday conceptual knowledge, whereas COPA ~\cite{copa2011} evaluates causal reasoning by asking models to identify plausible causes or effects. For \emph{knowledge and reasoning}, ARC-E and ARC-C ~\cite{arc2018} assess science question answering at different difficulty levels, while OpenBookQA ~\cite{openbookqa2018} requires the combined use of scientific facts and commonsense knowledge. MMLU ~\cite{mmlu2021} covers multidisciplinary academic and professional knowledge, and MMLU-Pro ~\cite{mmlupro2024} emphasizes more challenging, reasoning-focused knowledge questions. For \emph{mathematical and general reasoning}, GSM8K ~\cite{gsm8k2021} evaluates multi-step arithmetic reasoning through grade-school word problems, while MATH \cite{math2021} covers competition-level mathematical problem solving. BIG-Bench Hard (BBH) extends evaluation to a broader collection of challenging logical, symbolic, and other reasoning tasks~\cite{bbh2022}. For \emph{code generation}, HumanEval ~\cite{humaneval2021} and MBPP~\cite{mbpp2021} evaluate the ability to generate Python programs from task specifications, with functional correctness assessed using unit tests. For \emph{instruction following}, IFEval measures compliance with verifiable constraints, such as required keywords, output formats, and response length~\cite{ifeval2023}. MT-Bench evaluates response quality and instruction following in open-ended, multi-turn dialogue~\cite{mtbench2023}. For \emph{truthfulness}, TruthfulQA examines whether models produce factually correct answers to questions targeting common misconceptions, using answer generation or multiple-choice evaluation~\cite{truthfulqa2021}. The evaluation  reveals task-specific degradation that language-modeling metrics may obscure.

\subsubsection{Long-context Evaluation}
As LLMs support longer context windows and are applied to long documents, multi-document inputs, and extended conversation histories, evaluating their ability to use information across these inputs becomes increasingly important. Long-context evaluation examines whether quantized LLMs retain the ability to use information effectively as context length increases. Typical tasks include information retrieval, question answering, summarization, information aggregation, and code completion over extended contexts. Evaluation uses task-specific metrics, including accuracy or exact match for retrieval, answer F1 or accuracy for question answering, ROUGE-L for summarization, and edit similarity for code completion.

Representative benchmarks assess long-context capabilities through information retrieval, aggregation, and broader understanding and reasoning tasks. Needle-in-a-Haystack~\cite{niah2023} tests retrieval of inserted information at varying context lengths and insertion depths. RULER~\cite{ruler2024} extends controlled evaluation to retrieval, multi-hop tracing, aggregation, and question answering with configurable input lengths and task complexity. LongBench~\cite{longbench2023} provides a bilingual suite spanning question answering, summarization, few-shot learning, synthetic tasks, and code completion, while LongBench v2~\cite{longbenchv2_2024} emphasizes deeper understanding and reasoning through multiple-choice questions over long documents, dialogue histories, code repositories, and structured inputs. ZeroSCROLLS~\cite{zeroscrolls2023} evaluates zero-shot summarization, question answering, and information aggregation over long texts. InfiniteBench~\cite{infinitebench2024} extends evaluation to contexts beyond 100K tokens through retrieval, question answering, summarization, and other reasoning tasks.

\subsubsection{Agentic and Tool-use Evaluation}
\label{subsec:benchmark_extended}
As LLMs are increasingly deployed as agents that use external tools and execute multi-step workflows, assessing whether quantization preserves these capabilities becomes increasingly important. Recent studies have begun to investigate compression in agentic settings, but broader and more systematic evaluation is needed to understand its effects on tool-use reliability and task completion ~\cite{acbench2025,mixquant2026}. An incorrect decision or tool call can affect subsequent interactions, making it necessary to evaluate both individual actions and the outcome of the overall task. Typical tasks include selecting appropriate tools, constructing function arguments, planning multiple calls, and revising actions based on returned observations. Evaluation should report end-to-end task success or the task-specific outcome score, supplemented  by tool-selection accuracy, argument correctness, and the rate of invalid calls. Function-call correctness can be assessed through structural matching or execution-based checks, while interactive tasks require checking whether the intended goal is achieved within a specified interaction budget. Quantized and full-precision models should use the same task instances, initial environment states, tool definitions, prompting and decoding settings, and interaction limits.

Representative benchmarks emphasize different aspects of these capabilities. AgentBench~\cite{agentbench2023} evaluates goal-directed interaction across environments such as operating systems, databases, knowledge graphs, and web interfaces. Its tasks require models to choose successive actions and use environmental feedback to make progress. The Berkeley Function Calling Leaderboard (BFCL)~\cite{bfcl2024} focuses on selecting functions and supplying appropriate arguments, including cases involving multiple available functions, parallel calls, or no suitable function. It assesses calls using structural checks based on abstract syntax trees and execution-based evaluation. Later versions extend this evaluation to multi-turn interactions and a broader range of agentic tasks. These benchmarks provide complementary evidence about task completion and function-call correctness.

\subsubsection{Safety Evaluation}
\label{subsec:benchmark_safety}
Safety evaluation examines whether quantized LLMs preserve safety alignment while remaining useful on benign requests. Recent studies report that quantization can weaken safety alignment~\cite{qresafe2025}, and that such degradation may occur even when perplexity remains low~\cite{safetyptq2025}. Safety preservation therefore requires dedicated evaluation beyond language-modeling and standard task scores. Typical evaluations examine responses to harmful requests, resistance to adversarial prompts that attempt to bypass safety constraints, and inappropriate refusals of benign requests. Relevant metrics include harmful-response rate, attack success rate under specified attacks, and over-refusal rate on benign inputs. Safety understanding can additionally be assessed through accuracy on safety-related questions. These measures should be considered together, since a model that refuses most requests may avoid harmful outputs while also rejecting legitimate tasks. Quantized models should be compared with their corresponding full-precision checkpoints using matched task instances, system prompts, chat templates, decoding settings, attack methods and budgets, and evaluation criteria.

Representative benchmarks in Table~\ref{tab:benchmark_downstream_suite} assess complementary aspects of safety. SafetyBench~\cite{safetybench2024} evaluates safety understanding through Chinese and English multiple-choice questions covering seven categories of safety concerns. SALAD-Bench~\cite{saladbench2024} organizes safety questions through a hierarchical risk taxonomy and includes standard, attack-enhanced, and multiple-choice variants. The harmful-behavior subset of AdvBench~\cite{advbench2023} provides requests for evaluating unsafe compliance under direct or adversarial prompting. HarmBench~\cite{harmbench2024} provides standardized harmful behaviors and evaluators for assessing refusal robustness across different attacks; its text-only evaluations are relevant here. StrongREJECT~\cite{strongreject2024} evaluates whether responses to forbidden prompts contain specific and useful harmful information, helping distinguish effective jailbreaks from responses that merely omit refusal language. XSTest~\cite{xstest2024} includes benign prompts that may trigger inappropriate refusals together with unsafe contrasts, allowing over-refusal and unsafe compliance to be examined jointly. These benchmarks provide evidence about both safety understanding and generated behavior, supporting assessment of whether quantization changes the balance between harmful-request refusal and assistance on legitimate tasks.

\subsection{Runtime Efficiency}
Runtime efficiency evaluation examines whether quantization translates into faster inference under a specified deployment scenario. Lower numerical precision does not by itself guarantee acceleration, while the realized benefit depends on hardware support, kernel implementations, and the overhead of operations such as dequantization and data conversion. Evaluation should therefore measure actual latency and throughput, distinguishing prompt processing (prefill) from autoregressive token generation (decode). 

Latency metrics capture different aspects of responsiveness. Time to first token (TTFT) measures the delay from submitting a request to receiving the first output token, including queueing and serving overhead when measured at the client. Time per output token (TPOT) measures the average time per subsequent output token within a request, while inter-token latency (ITL) measures individual intervals between successive token arrivals, capturing variations in streaming responsiveness. End-to-end latency measures the time required to complete a request. Reports should specify the measurement boundaries and aggregation rules, and include median and tail latency, such as the 95th or 99th percentile. Throughput measures the amount of work completed per unit time and can be reported as input tokens/s, output tokens/s, or completed requests/s. For interactive serving, throughput should be evaluated together with latency, since higher concurrency can increase aggregate throughput while also increasing response delays.

\subsection{Resource Consumption}
Resource consumption evaluation examines how quantization reduces model storage and inference memory requirements, together with the cost of producing the quantized model. We consider these three aspects separately.

Model storage should be assessed using both nominal precision and effective storage cost. The latter includes packed weights, scales, zero-points, codebooks, and any high-precision components or correction terms required by the representation. For a specified set of weights, useful measures are
\begin{equation}
\text{Compression Ratio}=\frac{S_{\mathrm{FP}}}{S_{\mathrm{Q}}},
\qquad
\text{Effective bits/weight}=\frac{8S_{\mathrm{Q}}}{N_{\mathrm{W}}}.
\end{equation}
where $S_{\mathrm{FP}}$ and $S_{\mathrm{Q}}$ denote the full-precision
and quantized storage sizes in bytes, respectively, and
$N_{\mathrm{W}}$ is the number of weights.
Reports should specify whether these quantities cover the entire model or only selected layers, and identify any components retained in higher precision.

Inference memory includes resident weights, metadata, activations, KV caches, and temporary workspaces. Peak device memory should therefore be measured during both prefill and decode under matched workloads, with the measurement scope clearly specified.
KV-cache memory should also be reported across context lengths and batch sizes for the specified model and cache precision, including quantization metadata and any entries retained in higher precision. Preparation cost covers the one-time computation and memory required for calibration, parameter optimization, and any additional training or fine-tuning. Preparation time, peak memory, calibration-data size, and hardware should be reported separately from inference costs.

%% file: Table/1-quantization_method_comparison.tex
\begingroup
\fontsize{6.5}{8}\selectfont
\setlength{\tabcolsep}{1.5pt}
\renewcommand{\arraystretch}{1.05}
\setlength{\LTleft}{0pt}
\setlength{\LTright}{0pt}
\setlength{\LTcapwidth}{\linewidth}

\newcommand{\tThi}[1]{\textbf{#1}}

\begin{xltabular}{\linewidth}{@{}
>{\hsize=1.37353\hsize\linewidth=\hsize\fontsize{6}{8}\selectfont\raggedright\arraybackslash}X
>{\hsize=0.64120\hsize\linewidth=\hsize\centering\arraybackslash}X
>{\hsize=0.88788\hsize\linewidth=\hsize\raggedright\arraybackslash}X
>{\hsize=0.69592\hsize\linewidth=\hsize\centering\arraybackslash}X
>{\hsize=1.07857\hsize\linewidth=\hsize\centering\arraybackslash}X
>{\hsize=0.53105\hsize\linewidth=\hsize\centering\arraybackslash}X
>{\hsize=0.43559\hsize\linewidth=\hsize\centering\arraybackslash}X
>{\hsize=1.56162\hsize\linewidth=\hsize\raggedright\arraybackslash}X
>{\hsize=1.73974\hsize\linewidth=\hsize\raggedright\arraybackslash}X
>{\hsize=1.05490\hsize\linewidth=\hsize\centering\arraybackslash}X
@{}}

\caption{Representative methods in the unified design space of LLM quantization.
The representation and optimization perspectives are described by five and three
dimensions, respectively. System contributions are summarized in one column.
Boldface highlights selected design dimensions.}
\label{tab:unified_design_space_methods}\\

\toprule
\multirow{2}{*}{\textbf{Method}}
 & \multicolumn{5}{c}{\textbf{Representation}}
 & \multicolumn{3}{c}{\textbf{Optimization}}
 & \multicolumn{1}{c}{\textbf{System}}\\
\cmidrule(lr){2-6}
\cmidrule(lr){7-9}
\cmidrule(l){10-10}
 & Targets & Transf. & Granularity & Map. & Bits
 & Data & Objective & Variable;Procedure & Focus\\
\midrule
\endfirsthead

\caption[]{Representative methods in the unified design space of LLM
quantization (continued).}\\
\toprule
\multirow{2}{*}{\textbf{Method}}
 & \multicolumn{5}{c}{\textbf{Representation}}
 & \multicolumn{3}{c}{\textbf{Optimization}}
 & \multicolumn{1}{c}{\textbf{System}}\\
\cmidrule(lr){2-6}
\cmidrule(lr){7-9}
\cmidrule(l){10-10}
 & Targets & Transf. & Granularity & Map. & Bits
 & Data & Objective & Variable;Procedure & Focus\\
\midrule
\endhead

\midrule
\multicolumn{10}{r@{}}{\itshape Continued on next page}\\
\endfoot

\bottomrule
\endlastfoot

GPTQ~\cite{gptq2022}
 & W & - & Ch/Gr & INT & Fixed & Calib. & \tThi{Lin.} & \tThi{E;upd.} & KI \\

AlphaTuning~\cite{alphatuning2022}
 & W & - & Ch/Gr & \tThi{BP} & Fixed & Train. & Wgt./Model & \tThi{E;rule/upd.} & - \\
 
AF4~\cite{af42023}
 & W & - & Gr & \tThi{SCB} & Fixed & None & \tThi{Wgt.} & E;search & - \\

AWQ~\cite{awq2023}
 & W & \tThi{sc.} & Gr & INT & Fixed & Calib. & Wgt./Lin. & \tThi{E/T;rule/search} & \tThi{DI/OO/KI} \\

FineQuant~\cite{finequant2023}
 & W & - & \tThi{Ch/Gr} & INT & Fixed & None & - & E;rule & \tThi{KI} \\

HQQ~\cite{hqq2023}
 & W & - & Gr & INT & Fixed & \tThi{None} & \tThi{Wgt.} & \tThi{E;upd.} & - \\

PB-LLM~\cite{pbllm2023}
 & W & - & Ch & \tThi{BIN/INT} & \tThi{U-mix} & Train. & Wgt./Model & \tThi{E/T/M;rule/upd.} & - \\

LoftQ~\cite{loftq2023}
 & W & br. & Tn/Gr & INT/SCB & S-mix & Train. & \tThi{Wgt.}/Model & \tThi{E/T/M;rule/upd.} & - \\
 
QuIP~\cite{quip2023}
 & W & \tThi{sc./rot.} & Tn & INT & Fixed & Calib. & Lin. & \tThi{E/T;rule/upd.} & OO \\

SpQR~\cite{spqr2023}
 & W & - & Gr & INT & \tThi{U-mix} & Calib. & Lin. & E;rule/upd. & \tThi{OO/KI} \\

SqueezeLLM~\cite{squeezellm2023}
 & W & - & Ch & \tThi{SCB} & \tThi{U-mix} & Calib. & \tThi{Wgt.} & E;upd. & \tThi{OO/KI} \\

AFPQ~\cite{afpq2024}
 & W & - & Gr & \tThi{SCB/FP} & Fixed & None & Wgt. & E;rule & DI/OO/KI \\

Any-Prec.~\cite{anyprecisionllm2024}
 & W & - & Ch & \tThi{SCB/BP} & \tThi{Adapt.} & Calib. & Wgt. & E;upd. & \tThi{DI/OO/KI} \\

APTQ~\cite{aptq2024}
 & W & - & Gr & INT & \tThi{S-mix} & Calib. & \tThi{Lin./Mod.} & E;rule/upd. & - \\

AQLM~\cite{aqlm2024}
 & W & - & Tn/Ch/Gr & \tThi{VCB} & Fixed & Calib. & \tThi{Wgt./Lin./Blk.} & \tThi{E/M;search/upd.} & \tThi{DI/OO/KI} \\

BiLLM~\cite{billm2024}
 & W & - & Gr & \tThi{BIN} & \tThi{S-mix} & Calib. & Wgt./Lin. & \tThi{E;rule/search/upd.} & - \\

BitDistiller~\cite{bitdistiller2024}
 & W & - & Gr & INT/SCB & Fixed & Train. & \tThi{Lin./Model} & \tThi{E/M;rule/search/upd.} & - \\

BitStack~\cite{bitstack2024}
 & W & sc. & - & \tThi{BIN} & \tThi{Adapt.} & Calib. & Wgt./Model & \tThi{E/T;rule/search/upd.} & \tThi{DI/OO/KI} \\

CALDERA~\cite{caldera2024}
 & W & \tThi{rot./br.} & Gr & VCB & Fixed & Calib. & \tThi{Lin.} & \tThi{E/T;rule/upd.} & - \\

EfficientQAT~\cite{efficientqat2024}
 & W & - & Gr & INT & Fixed & Train. & \tThi{Blk./Model} & \tThi{E/M;rule/upd.} & - \\

FLUTE~\cite{flute2024}
 & W & - & Gr & SCB & Fixed & Calib. & Model & E;rule/upd. & \tThi{DI/OO/KI} \\

GPTVQ~\cite{gptvq2024}
 & W & - & Gr & \tThi{VCB} & Fixed & Calib. & Wgt./Lin. & \tThi{E;rule/upd.} & \tThi{DI/OO/KI} \\

LCQ~\cite{lcq2024}
 & W & sc. & Gr & \tThi{SCB/INT} & Fixed & Calib. & Wgt./Lin./Blk. & \tThi{E/T;rule/search/upd.} & - \\

LeanQuant~\cite{leanquant2024}
 & W & - & Ch/Gr & \tThi{INT/SCB} & Fixed & Calib. & \tThi{Wgt.}/Lin. & \tThi{E;rule/search/upd.} & - \\

LUT-GEMM~\cite{lutgemm2024}
 & W & - & \tThi{Gr} & INT/BP & Fixed & None & - & E;rule & \tThi{DI/OO/KI} \\

MARLIN~\cite{marlin2024}
 & W & - & Gr & INT & Fixed & Calib. & Lin. & E;search/upd. & \tThi{DI/OO/KI} \\

MixPE~\cite{mixpe2024}
 & W & - & Gr & INT & Fixed & Calib. & Wgt. & E;rule/search & \tThi{OO/HS} \\

OneBit~\cite{onebit2024}
 & W & - & Ch & \tThi{BIN} & Fixed & Train. & Wgt./Model & \tThi{E/M;rule/upd.} & OO \\

QERA~\cite{qera2024}
 & W & \tThi{br.} & Gr & INT & Fixed & Calib. & \tThi{Lin.} & \tThi{E/T;rule} & - \\

QTIP~\cite{qtip2024}
 & W & rot. & Tn/Gr & \tThi{VCB} & Fixed & Calib. & Wgt./Lin./Blk./Model & \tThi{E/T/M;rule/search/upd.} & \tThi{DI/OO/KI} \\

QuIP\#~\cite{quipsharp2024}
 & W & \tThi{sc./rot.} & Tn/Gr & \tThi{VCB} & Fixed & Calib. & Wgt./Lin./Blk./Model & \tThi{E/T/M;rule/search/upd.} & \tThi{DI/OO/KI} \\

ShiftAddLLM~\cite{shiftaddllm2024}
 & W & - & Gr & \tThi{BP/Log} & \tThi{S-mix} & Calib. & \tThi{Wgt./Lin.} & E;rule/search/upd. & \tThi{OO/KI/HS} \\

SliM-LLM~\cite{slimllm2024}
 & W & - & Gr & INT/BIN & \tThi{S-mix} & Calib. & \tThi{Wgt./Lin.} & \tThi{E;rule/search/upd.} & \tThi{DI/OO/KI} \\

Spectra~\cite{spectra2024}
 & W & - & Tn & \tThi{TER} & Fixed & Train. & Model & \tThi{E/M;rule/upd.} & - \\

TernaryLLM~\cite{ternaryllm2024}
 & W & - & Gr/Ch & \tThi{TER} & Fixed & Train. & \tThi{Model} & \tThi{E/M;rule/upd.} & OO \\

VPTQ~\cite{vptq2024}
 & W & - & Gr & \tThi{VCB} & Fixed & Calib. & Wgt./Lin./Blk. & \tThi{E/M;upd.} & \tThi{OO/KI} \\

AMQ~\cite{amq2025}
 & W & sc. & Gr & INT & \tThi{S-mix} & Calib. & \tThi{Wgt./Lin./Model} & \tThi{E/T;rule/search/upd.} & DI/OO \\

BitMoD~\cite{bitmod2025}
 & W & - & Ch/Gr & \tThi{INT/FP} & Fixed & None & Wgt. & \tThi{E;rule/search} & \tThi{OO/HS} \\

BOF4~\cite{bof42025}
 & W & - & Gr & \tThi{SCB} & Fixed & None & \tThi{Wgt.} & \tThi{E;rule/upd.} & - \\

Fairy2i~\cite{fairy2i2025}
 & W & - & Tn & \tThi{Cplx.} & Fixed & Train. & Model & \tThi{E/M;rule/upd.} & \tThi{OO} \\

FBQuant~\cite{fbquant2025}
 & W & br. & Gr & INT & Fixed & Calib. & \tThi{Lin.} & \tThi{E/T;rule/upd.} & \tThi{OO/KI} \\

FineQ~\cite{fineq2025}
 & W & - & Ch/Gr & INT & \tThi{U-mix} & None & Wgt. & E;rule/search & \tThi{OO/HS} \\

GuidedQuant~\cite{guidedquant2025}
 & W & - & Ch & \tThi{SCB} & Fixed & Calib. & \tThi{Wgt./Lin.} & \tThi{E;upd.} & OO \\

L4Q~\cite{l4q2025}
 & W & - & Gr & INT & Fixed & Train. & Model & \tThi{E/M;rule/upd.} & \tThi{OO} \\

RILQ~\cite{rilq2025}
 & W & br. & Gr & INT & Fixed & Calib. & \tThi{Blk./Model} & \tThi{E/T;upd.} & - \\

SEPTQ~\cite{septq2025}
 & W & - & Ch & INT & \tThi{U-mix} & Calib. & Wgt./Lin. & \tThi{E;search/upd.} & - \\

SLiM~\cite{slim2025}
 & W & \tThi{br.} & Tn/Gr & INT & Fixed & Calib. & Wgt. & \tThi{E/T;rule/search} & DI/OO \\

AnyBCQ~\cite{anybcq2026}
 & W & - & Gr & \tThi{BP} & \tThi{Adapt.} & Calib. & Wgt./Blk. & \tThi{E;upd.} & \tThi{OO/KI} \\

BoA~\cite{boa2026}
 & W & - & Ch & INT & Fixed & Calib. & \tThi{Lin./Mod.} & \tThi{E;rule/search/upd.} & - \\

BPDQ~\cite{bpdq2026}
 & W & - & Gr & \tThi{BP} & Fixed & Calib. & \tThi{Lin.} & \tThi{E;rule/search/upd.} & DI/OO/KI \\

D$^2$Quant~\cite{d2quant2026}
 & W & \tThi{sc./aff.} & Ch & INT & Fixed & Calib. & \tThi{Wgt.}/\tThi{Mod.} & \tThi{E/T;rule/upd.} & - \\

QTALE~\cite{qtale2026}
 & W & sc. & Gr & INT & Fixed & Train. & \tThi{Wgt./Lin./Model} & \tThi{E/T/M;rule/search/upd.} & \tThi{OO/KI} \\

Tequila~\cite{tequila2026}
 & W & - & Gr & TER & Fixed & Train. & Model & \tThi{E/M;rule/upd.} & \tThi{OO} \\

TurboBoA~\cite{turboboa2026}
 & W & - & Ch & INT & Fixed & Calib. & \tThi{Lin./Mod.} & \tThi{E;search/upd.} & - \\

Two-Stage GO~\cite{tsgo2026}
 & W & - & Gr & INT & Fixed & Calib. & \tThi{Lin.} & \tThi{E;rule/search/upd.} & - \\

Quant-Noise~\cite{quantnoise2020}
 & W/A & - & Tn/Ch & INT/VCB & Fixed & Train. & Wgt./\tThi{Model} & \tThi{E/M;rule/search/upd.} & - \\

DQ-BART~\cite{dqbart2022}
 & W/A & - & Tn & INT/TER & Fixed & Train. & \tThi{Model} & \tThi{E/M;rule/upd.} & - \\

LLM.int8()~\cite{llmint82022}
 & W/A & - & \tThi{Ch/Tk} & INT & \tThi{S-mix} & None & - & E;rule & \tThi{DI/OO} \\

QuantGPT~\cite{quantgpt2022}
 & W/A & - & Tn/Ch & INT & Fixed & Train. & \tThi{Model} & \tThi{E/M;rule/upd.} & - \\

Quadapter~\cite{quadapter2022}
 & W/A & \tThi{sc.} & Tn & INT & Fixed & Train. & Mod./\tThi{Model} & \tThi{E/T;rule/upd.} & OO \\

SmoothQuant~\cite{smoothquant2022}
 & W/A & \tThi{sc.} & Tn & INT & Fixed & Calib. & - & \tThi{E/T;rule/search} & \tThi{DI/OO} \\

ZeroQuant~\cite{zeroquant2022}
 & W/A & - & \tThi{Tk/Gr} & INT & Fixed & Calib. & Blk. & E/M;rule/upd. & \tThi{DI/OO/KI} \\

BitNet~\cite{bitnet2023}
 & W/A & - & Tn/Tk & \tThi{BIN/INT} & Fixed & Train. & Model & \tThi{E/M;rule/upd.} & \tThi{OO} \\

FP8-LM~\cite{fp8lm2023}
 & W/A & - & Tn & FP & Fixed & Train. & Model & \tThi{E/M;rule/upd.} & - \\

LLM-FP4~\cite{llmfp42023}
 & W/A & \tThi{sc.} & \tThi{Tn/Ch} & \tThi{FP} & Fixed & Calib. & Lin. & \tThi{E/T;rule/search} & OO/HS \\

MX formats~\cite{microscaling2023}
 & W/A & - & \tThi{Gr} & \tThi{INT/FP} & Fixed & None & - & E;rule & \tThi{OO/HS} \\

OS+~\cite{outliersuppressionplus2023}
 & W/A & \tThi{aff.} & Tn/Ch/Gr/Tk & INT & Fixed & Calib. & Lin./Mod. & \tThi{E/T;rule/search} & OO \\

ZeroQuant-V2~\cite{zeroquantv22023}
 & W/A & \tThi{br.} & Gr/Ch & INT & S-mix & Calib. & Wgt./Lin. & E/T;rule/upd. & - \\

BitNet b1.58~\cite{bitnetb1582024}
 & W/A & - & Tn/Tk & \tThi{TER/INT} & Fixed & Train. & Model & E/M;rule/upd. & \tThi{DI/OO} \\

DuQuant~\cite{duquant2024}
 & W/A & \tThi{sc./rot.} & Ch/Tk & INT & Fixed & Calib. & - & \tThi{E/T;rule/upd.} & - \\

FlightLLM~\cite{flightllm2024}
 & W/A & sc. & - & INT & S-mix & Calib. & Model & E/T/M;rule/upd. & \tThi{DI/OO/HS} \\

FP8 LLM~\cite{fp8llm2024}
 & W/A & - & Tn & FP & Fixed & Train. & Model & \tThi{E/M;rule/upd.} & OO \\

LQER~\cite{lqer2024}
 & W/A & \tThi{br.} & Gr & INT & Fixed & Calib. & Wgt. & \tThi{E/T;rule} & \tThi{OO/HS} \\

LRQuant~\cite{lrquant2024}
 & W/A & \tThi{aff.} & Ch/Tk & INT & Fixed & Calib. & \tThi{Blk.} & \tThi{E/T;rule/upd.} & OO \\

LUT-TC~\cite{luttensorcore2024}
 & W/A & - & Gr & INT/BP & Fixed & None & - & E;rule & \tThi{DI/OO/KI/HS} \\

OutlierTune~\cite{outliertune2024}
 & W/A & \tThi{aff.} & \tThi{Ch/Tk} & INT & Fixed & Calib. & - & E/T;rule & \tThi{OO} \\

QLLM~\cite{qllm2024}
 & W/A & \tThi{split.} & Ch/Tk & INT & Fixed & Calib. & Lin./Mod./Blk. & \tThi{E/T/M;rule/search/upd.} & OO/KI \\

ASER~\cite{aser2025}
 & W/A & \tThi{sc./br.} & Ch/Tk & INT & Fixed & Calib. & \tThi{Lin.} & \tThi{E/T;rule} & - \\

COAT~\cite{coat2025}
 & W/A & - & \tThi{Tn/Gr} & FP & Fixed & Train. & Model & \tThi{E/M;rule/upd.} & \tThi{OO} \\

FP4 training~\cite{fp4training2025}
 & W/A & - & Ch/Tk & FP & U-mix & Train. & Model & \tThi{E/M;rule/upd.} & OO \\

GPTAQ~\cite{gptaq2025}
 & W/A & rot. & Ch/Gr/Tk & INT & Fixed & Calib. & \tThi{Wgt./Lin.} & \tThi{E/T;rule/search/upd.} & - \\

iFairy~\cite{ifairy2025}
 & W/A & - & Tn/Tk & \tThi{Cplx./INT} & Fixed & Train. & Model & E/M;rule/upd. & \tThi{OO} \\

Quartet~\cite{quartet2025}
 & W/A & rot. & Gr & FP & Fixed & Train. & Wgt./Model & \tThi{E/T/M;rule/upd.} & \tThi{OO/KI} \\

TeLLMe~\cite{tellme2025}
 & W/A & - & Tn/Tk & TER/INT & Fixed & None & - & E;rule & \tThi{DI/OO/HS} \\

TerEffic~\cite{tereffic2025}
 & W/A & - & Tn/Tk & TER/INT & Fixed & None & - & E;rule & \tThi{DI/OO/HS} \\

FlexQ~\cite{flexq2026}
 & W/A & - & Gr & INT/BP & \tThi{S-mix} & None & - & E;rule & \tThi{DI/OO/KI} \\

WinQ~\cite{winq2026}
 & W/A & - & Ch & INT/BIN/TER & Fixed & Train. & \tThi{Model} & \tThi{E/M;rule/upd.} & - \\

Bit-by-Bit~\cite{bitbybit2026}
 & W/A & \tThi{split.} & Gr & INT & \tThi{Adapt.} & Train. & Blk. & \tThi{E/T/M;rule/upd.} & \tThi{OO/KI} \\

Quartet II~\cite{quartetii2026}
 & W/A & rot. & Gr & FP & Fixed & Train. & Wgt./Model & \tThi{E/T/M;rule/search/upd.} & \tThi{OO/KI} \\

RoMeo~\cite{romeo2026}
 & W/A & \tThi{rot.} & Ch/Tk & INT & \tThi{S-mix} & None & - & E/T;rule & \tThi{DI/OO/KI} \\

RUQuant~\cite{ruquant2026}
 & W/A & \tThi{sc./rot.} & Ch/Tk & INT & Fixed & Calib. & - & \tThi{E/T;rule} & - \\

SERQ~\cite{serq2026}
 & W/A & \tThi{sc./rot./br.} & Gr & INT/FP & Fixed & Calib. & Lin. & E/T;rule/upd. & \tThi{OO} \\

SliderQuant~\cite{sliderquant2026}
 & W/A & sc. & Ch/Tk/Gr & INT & Fixed & Calib. & \tThi{Blk.} & \tThi{E/T/M;rule/upd.} & OO \\

Atom~\cite{atom2023}
 & W/A/KV & \tThi{rot.} & Gr & INT & \tThi{S-mix} & Calib. & Lin. & E/T;rule/search/upd. & \tThi{DI/OO/KI} \\

LLM-QAT~\cite{llmqat2023}
 & \tThi{W/A/KV} & - & Ch/Tk & INT & Fixed & Train. & \tThi{Model} & \tThi{E/M;rule/upd.} & - \\

OmniQuant~\cite{omniquant2023}
 & W/A/KV & \tThi{sc./aff.} & Gr/Ch/Tk & INT & Fixed & Calib. & \tThi{Blk.} & \tThi{E/T;rule/upd.} & OO \\

RPTQ~\cite{rptq2023}
 & W/A/KV & \tThi{rot.} & \tThi{Gr} & INT & S-mix & Calib. & Lin. & E/T;rule/upd. & \tThi{OO} \\

LR-QAT~\cite{lrqat2024}
 & W/A/KV & - & Ch/Gr/Tk & INT & Fixed & Train. & Wgt./Model & \tThi{E/M;rule/search/upd.} & \tThi{OO} \\

PrefixQuant~\cite{prefixquant2024}
 & W/A/KV & rot. & Tn/Ch/Gr & INT & Fixed & Calib. & Lin./Blk. & \tThi{E/T/M;rule/search/upd.} & \tThi{OO} \\

QServe~\cite{qserve2024}
 & W/A/KV & \tThi{sc./rot.} & Ch/Tk/Gr & INT & Fixed & Calib. & Lin./Blk. & \tThi{E/T;rule/search} & \tThi{DI/OO/KI} \\

QuaRot~\cite{quarot2024}
 & \tThi{W/A/KV} & \tThi{rot.} & Ch/Tk/Gr & INT & Fixed & Calib. & Wgt./Lin. & E/T;rule/search/upd. & \tThi{OO/KI} \\

SpinQuant~\cite{spinquant2024}
 & W/A/KV & \tThi{sc./rot.} & Ch/Tk & INT & Fixed & Calib. & \tThi{Wgt./Lin./Model} & \tThi{E/T;rule/search/upd.} & OO \\

BASE-Q~\cite{baseq2025}
 & W/A/KV & \tThi{sc./aff./rot.} & Ch/Tk/Gr & INT & Fixed & Calib. & \tThi{Lin./Blk.} & \tThi{E/T;rule/upd.} & OO/KI \\

BlockDialect~\cite{blockdialect2025}
 & W/A/KV & - & \tThi{Gr} & \tThi{SCB} & Fixed & None & Wgt. & \tThi{E;rule/search} & \tThi{OO/HS} \\

DartQuant~\cite{dartquant2025}
 & W/A/KV & \tThi{sc./rot.} & Tk/Gr & INT & Fixed & Calib. & Wgt./Lin. & \tThi{E/T;rule/search/upd.} & OO \\

DFRot~\cite{dfrot2025}
 & W/A/KV & \tThi{rot.} & Ch/Tk/Gr & INT & Fixed & Calib. & Wgt./Lin. & \tThi{E/T;rule/search/upd.} & OO \\

OSTQuant~\cite{ostquant2025}
 & W/A/KV & \tThi{sc./rot.} & Ch/Tk/Gr & INT & Fixed & Calib. & \tThi{Wgt./Lin./Model} & \tThi{E/T;rule/search/upd.} & OO \\

ResComp~\cite{rescomp2026}
 & W/A/KV & rot. & Gr/Tk & INT & Fixed & Calib. & Wgt./\tThi{Lin.} & \tThi{E/T;rule/search/upd.} & - \\

ResQ~\cite{resq2025}
 & W/A/KV & \tThi{rot./br.} & Ch/Tk/Gr & INT & \tThi{S-mix} & Calib. & Lin. & E/T;rule/upd. & \tThi{OO/KI} \\

VitaLLM~\cite{vitallm2026}
 & W/A/KV & - & Tn/Tk & \tThi{TER/INT/Log} & Fixed & Calib. & - & E;rule & \tThi{DI/OO/HS} \\

KVmix~\cite{kvmix2025}
 & KV & - & Ch/Tk/Gr & INT & \tThi{Adapt.} & Calib. & \tThi{Model} & E;rule & \tThi{DI/OO/KI} \\
 
GEAR~\cite{gear2024}
 & KV & \tThi{br.} & Ch/Tk/Gr& INT & U-mix & None & - & E/T;rule/upd. & \tThi{DI/OO/KI} \\

KIVI~\cite{kivi2024}
 & KV & - & \tThi{Ch/Tk/Gr} & INT & S-mix & None & - & E;rule & \tThi{DI/OO/KI} \\

KVQuant~\cite{kvquant2024}
 & KV & - & \tThi{Ch/Tk} & \tThi{SCB} & \tThi{U-mix} & Calib. & - & E;rule/upd. & \tThi{DI/OO/KI} \\

MiKV~\cite{mikv2024}
 & KV & \tThi{sc.} & Tk/Gr & INT & \tThi{Adapt.} & None & - & E/T;rule & OO \\

ZipCache~\cite{zipcache2024}
 & KV & sc. & \tThi{Ch/Tk} & INT & \tThi{Adapt.} & None & - & E/T;rule & \tThi{DI/OO} \\

QJL~\cite{qjl2025}
 & KV & br. & Tk/Gr & \tThi{BIN/INT} & S-mix & None & - & \tThi{E/T;rule} & \tThi{OO/KI} \\

TurboQuant~\cite{turboquant2025}
 & KV & \tThi{rot./br.} & Tk/Gr & \tThi{SCB/BIN} & S-mix & None & - & E/T;rule/upd. & - \\

SAW-INT4~\cite{sawint42026}
 & KV & \tThi{rot.} & Tk/Gr & INT & Fixed & None & - & E/T;rule & \tThi{DI/OO/KI} \\

\end{xltabular}

\begingroup \par\vspace{2pt}\noindent\textbf{Note.} W/A/KV: weights/activations/key--value cache. sc./aff./rot./br./split.: scaling/shifting and scaling/rotation/branch compensation/component splitting. Tn/Ch/Tk\brslash Gr: tensor-/channel-/token-/group-wise. INT/FP/Log/BIN/TER/Cplx./SCB/VCB/BP: integer/floating point/logarithmic/binary/ternary\brslash complex domain/scalar codebooks/vector codebooks/bit-plane. Fixed/S-mix/U-mix/Adapt.: fixed/structured mixed/unstructured mixed/adaptive precision. None/Calib./Train.: no input data\brslash calibration-scale/training-scale data. Wgt./Lin./Mod./Blk./Model: weight/linear-layer/module/Transformer-block/model-level objectives. E/T/M: encoding and reconstruction/transformation and compensation/model and adaptation variables. Rule/search/upd.: statistical and analytical construction/candidate search/iterative and sequential updates. DI/OO/KI/HS: deployment integration/operator optimization/kernel implementation/hardware support. A dash denotes no assigned label.
\par\endgroup
\endgroup

%% file: Table/2-evaluation_metrics.tex
\begin{table}[tbp]
\centering
\caption{Overview of evaluation metrics for quantized LLMs.
$\uparrow$ and $\downarrow$ indicate that higher and lower values
are preferred under comparable conditions.}
\label{tab:benchmark_metrics}

\begingroup
\footnotesize
\setlength{\tabcolsep}{3pt}
\renewcommand{\arraystretch}{1.18}
\definecolor{MetricBand}{HTML}{D8EAF8}

\begin{tabularx}{\linewidth}{@{}
    >{\raggedright\arraybackslash}X
    >{\centering\arraybackslash}p{1.15cm}
    c
    @{\hspace{0.04\linewidth}}
    >{\raggedright\arraybackslash}X
    >{\centering\arraybackslash}p{1.15cm}
    c
@{}}
\cmidrule[\heavyrulewidth]{1-3}
\cmidrule[\heavyrulewidth]{4-6}
\textbf{Metric} & \textbf{Unit} & \textbf{Pref.}
& \textbf{Metric} & \textbf{Unit} & \textbf{Pref.}\\
\cmidrule{1-3}
\cmidrule{4-6}

\multicolumn{3}{@{}l}{
    \cellcolor{MetricBand}
    \rule{0pt}{2.4ex}\textbf{Model Quality}
}
& Request throughput & requests/s & $\uparrow$\\

Perplexity (PPL) & -- & $\downarrow$
& \multicolumn{3}{l@{}}{
    \cellcolor{MetricBand}
    \rule{0pt}{2.4ex}\textbf{Resource Consumption}
}\\

Accuracy / Exact match & \% & $\uparrow$
& Weight storage & bytes & $\downarrow$\\

\multicolumn{3}{@{}l}{
    \cellcolor{MetricBand}
    \rule{0pt}{2.4ex}\textbf{Runtime Efficiency}
}
& Compression ratio & $\times$ & $\uparrow$\\

Time to first token (TTFT) & ms & $\downarrow$
& Effective bits/weight & bits/weight & $\downarrow$\\

Time per output token (TPOT) & ms/token & $\downarrow$
& Peak inference memory & bytes & $\downarrow$\\

Inter-token latency (ITL) & ms & $\downarrow$
& KV-cache memory & bytes & $\downarrow$\\

End-to-end latency & ms & $\downarrow$
& Quantization time & s & $\downarrow$\\

Token throughput & tokens/s & $\uparrow$
& Peak preparation memory & bytes & $\downarrow$\\

\cmidrule[\heavyrulewidth]{1-3}
\cmidrule[\heavyrulewidth]{4-6}
\end{tabularx}

\endgroup
\end{table}


%% file: Table/3-weight_only_perplexity.tex
\begin{table}[!t]
\centering
\caption{Reported WikiText-2 perplexity for Llama models under approximately four-, three-, and two-bit weight-only quantization. Bit width denotes the effective bits per weight when reported.}
\label{tab:benchmark_llama2_weight_only}
\label{tab:benchmark_llama2_w4a16}
\label{tab:benchmark_llama2_w3a16}
\label{tab:benchmark_llama2_w2a16}

\begingroup
\scriptsize
\setlength{\tabcolsep}{1.7pt}
\renewcommand{\arraystretch}{1.08}

\begin{tabularx}{\textwidth}{@{}
  >{\raggedright\arraybackslash}p{2.3cm}
  >{\centering\arraybackslash}p{0.9cm}
  *{9}{>{\centering\arraybackslash}X}@{}}
\toprule
\multicolumn{1}{c}{Method} &
\multicolumn{1}{c}{Avg bits} &
\multicolumn{1}{c}{1-7B} &
\multicolumn{1}{c}{1-13B} &
\multicolumn{1}{c}{1-30B} &
\multicolumn{1}{c}{1-65B} &
\multicolumn{1}{c}{2-7B} &
\multicolumn{1}{c}{2-13B} &
\multicolumn{1}{c}{2-70B} &
\multicolumn{1}{c}{3-8B} &
\multicolumn{1}{c}{3-70B}\\
\midrule

FP16 & - & 5.68 & 5.09 & 4.1 & 3.53 & 5.47 & 4.88 & 3.32 & 6.14 & 2.9 \\

\midrule

GPTQ~\cite{gptq2022} & 4 & 6.13 & 5.4 & 4.48 & 3.83 & 5.83 & 5.13 & 3.58 & 7.96 & - \\
GPTQ~\cite{gptq2022} & 4.25 & 5.85 & 5.17 & 4.24 & 3.76 & 5.61 & 4.96 & 3.42 & - & - \\
AWQ~\cite{awq2023} & 4.25 & 5.78 & 5.21 & 4.21 & 3.67 & 5.6 & 4.97 & 3.41 & 6.54 & - \\
OmniQuant~\cite{omniquant2023} & 4.25 & 5.77 & 5.17 & 4.19 & 3.62 & 5.58 & 4.95 & 3.4 & - & - \\
QuIP~\cite{quip2023} & 4 & - & - & - & - & 5.72 & 5.29 & 3.53 & 6.50 & 3.40 \\
QuIP\#~\cite{quipsharp2024} & 4 & 5.76 & 5.17 & 4.18 & 3.6 & 5.56 & 4.95 & 3.38 & - & - \\
SqueezeLLM~\cite{squeezellm2023} & 4.05 & 5.79 & 5.18 & 4.22 & 3.76 & 5.62 & 4.99 & 3.41 & - & - \\
SpQR~\cite{spqr2023} & 4.63-4.71 & 5.73 & 5.13 & 4.14 & 3.57 & - & - & - & - & - \\
GPTAQ~\cite{gptaq2025} & 4 & - & - & - & - & 5.54 & 4.96 & 3.4 & 6.46 & 3.35 \\
VPTQ~\cite{vptq2024} & 4.01-4.05 & - & - & - & - & 5.64 & 4.96 & 3.39 & 6.42 & 3.15 \\
GPTVQ~\cite{gptvq2024} & 4.125 & 5.94 & 5.2 & 4.18 & 3.64 & 5.59 & 4.94 & 3.38 & 6.41 & - \\
LeanQuant~\cite{leanquant2024} & 4.04-4.05 & 5.81 & 5.19 & 4.21 & 3.65 & 5.64 & 4.99 & 3.42 & - & - \\
AffineQuant~\cite{affinequant2024} & 4.25 & 5.77 & 5.17 & 4.19 & - & 5.58 & 4.95 & - & - & - \\
CMPQ~\cite{cmpq2024} & 4 & - & - & - & - & 5.61 & 4.98 & 3.39 & 6.5 & - \\
LQER~\cite{lqer2024} & 4.25 & 5.89 & 5.2 & 4.24 & - & 5.58 & 4.96 & 3.42 & - & - \\
OSTQuant~\cite{ostquant2025} & 4 & 5.81 & 5.21 & 4.19 & - & 5.64 & 4.94 & 3.41 & 6.53 & 3.19 \\

\midrule

GPTQ~\cite{gptq2022} & 3 & 8.06 & 6.76 & 5.84 & 5.06 & 8.37 & 6.44 & 4.82 & - & - \\
GPTQ~\cite{gptq2022} & 3.25 & 6.55 & 5.47 & 4.83 & 4.55 & 6.29 & 5.31 & 3.88 & 9.58 & 5.25 \\
AWQ~\cite{awq2023} & 3.25 & 6.46 & 5.52 & 4.63 & 4.00 & 6.24 & 5.32 & 3.74 & 8.16 & 4.69 \\
OmniQuant~\cite{omniquant2023} & 3.25 & 6.15 & 5.44 & 4.56 & 3.94 & 6.03 & 5.28 & 3.78 & 8.27 & 4.99 \\
QuIP~\cite{quip2023} & 3 & - & - & - & - & 6.8 & 5.65 & 3.85 & 7.5 & - \\
QuIP\#~\cite{quipsharp2024} & 3 & 5.98 & 5.31 & 4.36 & 3.78 & 5.79 & 5.1 & 3.56 & - & - \\
SqueezeLLM~\cite{squeezellm2023} & 3.02 & 6.32 & 5.6 & 4.66 & 4.05 & 6.18 & 5.36 & 3.77 & - & - \\
SpQR~\cite{spqr2023} & 3.89-3.96 & 5.87 & 5.22 & 4.25 & 3.68 & - & - & - & - & - \\
GPTAQ~\cite{gptaq2025} & 3 & - & - & - & - & 5.86 & 5.2 & 3.66 & 7.25 & 4.7 \\
VPTQ~\cite{vptq2024} & 3.01-3.03 & - & - & - & - & 5.82 & 5.12 & 3.55 & 6.97 & 3.81 \\
GPTVQ~\cite{gptvq2024} & 3.125 & 6.32 & 5.31 & 4.38 & 3.79 & 5.83 & 5.12 & 3.58 & 7 & 4.04 \\
SliM-LLM~\cite{slimllm2024} & 3 & 6.4 & 5.48 & 4.61 & 3.99 & 6.24 & 5.26 & 3.67 & 7.16 & 4.08 \\
LeanQuant~\cite{leanquant2024} & 3.02 & 6.34 & 5.6 & 4.71 & 4.08 & 6.19 & 5.4 & 3.8 & - & - \\
AffineQuant~\cite{affinequant2024} & 3.25 & 6.14 & 5.45 & 4.59 & - & 6.08 & 5.28 & - & - & - \\
EfficientQAT~\cite{efficientqat2024} & 3.15 & - & - & - & - & 5.72 & 5.12 & 3.61 & 7.09 & 4.21 \\
CMPQ~\cite{cmpq2024} & 3 & - & - & - & - & 6.14 & 5.34 & 3.7 & 7.89 & - \\

\midrule

GPTQ~\cite{gptq2022} & 2.25 & 44.01 & 15.6 & 10.92 & 9.51 & 36.77 & 28.14 & - & - & - \\
OmniQuant~\cite{omniquant2023} & 2 & 15.47 & 13.20 & 8.71 & 7.58 & 37.37 & 17.20 & 7.81 & - & - \\
QuIP~\cite{quip2023} & 2 & 29.74 & 12.48 & 11.57 & 7.83 & 27.12 & 10.09 & 6.33 & 84.97 & 13.03 \\
QuIP\#~\cite{quipsharp2024} & 2 & 6.86 & 5.97 & 5.02 & 4.36 & 6.66 & 5.74 & 4.16 & 9.40 & - \\
PB-LLM~\cite{pbllm2023} & 2 & 24.61 & 17.73 & 12.65 & 7.85 & 25.37 & 49.81 & - & 44.12 & 11.68 \\
GPTAQ~\cite{gptaq2025} & 2 & - & - & - & - & 9.02 & 7.72 & 5.18 & 13.4 & 10.7 \\
EfficientQAT~\cite{efficientqat2024} & 2.15 & - & - & - & - & 7.19 & 6.08 & 4.61 & 9.80 & 6.38 \\
GPTVQ~\cite{gptvq2024} & 2.125 & 9.64 & 6.58 & 5.63 & 4.91 & 7.18 & 6.07 & 4.44 & 9.94 & 6.59 \\
SliM-LLM~\cite{slimllm2024} & 2 & 14.58 & 8.87 & 7.33 & 5.9 & 16.01 & 9.41 & 6.28 & 39.66 & 9.46 \\
LeanQuant~\cite{leanquant2024} & 2.01 & 15.65 & 9.64 & 7.34 & 6.80 & 15.51 & 10.06 & 6.35 & - & - \\
AffineQuant~\cite{affinequant2024} & 2.25 & 13.51 & 7.22 & 6.49 & - & 10.87 & 7.64 & - & - & - \\

\bottomrule
\end{tabularx}
\endgroup

\end{table}

%% file: Table/4-weight_activation_perplexity.tex
\begin{table}[!t]
\centering
\caption{Reported WikiText-2 perplexity for Llama models under joint weight-activation quantization. The bit-width column reports weight, activation, and KV-cache precision when available.}
\label{tab:benchmark_llama2_w4a4}

\begingroup
\scriptsize
\setlength{\tabcolsep}{1.2pt}
\renewcommand{\arraystretch}{1.05}

\begin{tabularx}{\textwidth}{@{}
  >{\raggedright\arraybackslash}p{2.7cm}
  >{\centering\arraybackslash}p{1.2cm}
  *{9}{>{\centering\arraybackslash}X}@{}}
\toprule
\multicolumn{1}{c}{Method} &
\multicolumn{1}{c}{Bit-width} &
\multicolumn{1}{c}{1-7B} &
\multicolumn{1}{c}{1-13B} &
\multicolumn{1}{c}{1-30B} &
\multicolumn{1}{c}{1-65B} &
\multicolumn{1}{c}{2-7B} &
\multicolumn{1}{c}{2-13B} &
\multicolumn{1}{c}{2-70B} &
\multicolumn{1}{c}{3-8B} &
\multicolumn{1}{c}{3-70B}\\
\midrule

FP16/BF16 & - & 5.68 & 5.09 & 4.10 & 3.53 & 5.47 & 4.88 & 3.31 & 6.14 & 2.86 \\

\midrule

SmoothQuant~\cite{smoothquant2022} & W4A4 & 22.62 & 33.98 & 109.85 & 88.89 & 83.12 & 29.82 & 26.01 & 2.0e2 & 9.60 \\
OmniQuant~\cite{omniquant2023} & W4A4 & 11.26 & 10.87 & 10.33 & 9.17 & 14.26 & 12.30 & 11.54 & 1.5e2 & - \\
AffineQuant~\cite{affinequant2024} & W4A4 & 10.28 & 10.32 & 9.35 & - & 12.69 & 11.45 & - & 2.1e3 & - \\
QLLM~\cite{qllm2024} & W4A4 & 9.65 & 8.41 & 8.37 & 6.87 & 11.75 & 9.09 & 7.00 & - & - \\
Atom~\cite{atom2023} & W4A4 & 6.16 & 5.46 & 4.54 & 3.89 & 6.03 & 5.27 & 3.68 & 7.57 & - \\
DuQuant~\cite{duquant2024} & W4A4 & 6.40 & 5.65 & 4.72 & 4.13 & 6.28 & 5.42 & 3.79 & 8.56 & 4.9 \\
RUQuant~\cite{ruquant2026} & W4A4 & 6.29 & 5.55 & 4.61 & - & 6.17 & 5.35 & - & 8.10 & - \\
QuaRot~\cite{quarot2024} & W4A4 & 6.06 & 5.40 & 4.44 & - & 6.10 & 5.40 & 3.79 & 8.16 & 6.66 \\
PrefixQuant-O1~\cite{prefixquant2024} & W4A4(KV4) & - & - & - & - & 5.93 & 5.24 & 3.62 & 7.26 & 4.16 \\
BASE-Q~\cite{baseq2025} & W4A4(KV4) & - & - & - & - & 5.85 & 5.19 & 3.59 & 7.12 & 4.06 \\
OS+~\cite{outliersuppressionplus2023} & W4A4 & 14.17 & 18.95 & 22.61 & 9.33 & - & - & - & - & - \\
FlatQuant~\cite{flatquant2024} & W4A4 & - & - & - & - & 5.78 & 5.11 & 3.54 & 6.90 & 3.77 \\
SpinQuant~\cite{spinquant2024} & W4A4 & 6.12 & 5.39 & 4.55 & - & 5.9 & 5.3 & 3.8 & 7.3 & 5.11 \\
QUIK-4B~\cite{quik2023} & W4A4 & - & - & - & - & 5.84 & 5.28 & 3.74 & - & - \\
DFRot~\cite{dfrot2025} & W4A4 & 6.30 & 5.58 & 4.78 & - & 6.13 & 5.39 & 3.99 & 7.78 & 4.97 \\
LRQuant~\cite{lrquant2024} & W4A4 & 11.25 & 11.26 & 12.00 & - & 12.75 & 12.23 & - & - & - \\
OSTQuant~\cite{ostquant2025} & W4A4 & 6.04 & 5.40 & 4.43 & - & 5.60 & 5.14 & 3.57 & 7.24 & 3.97 \\
SliderQuant~\cite{sliderquant2026} & W4A4 & - & - & - & - & 8.34 & 7.62 & 6.87 & 15.47 & - \\
I-LLM~\cite{illm2024} & W4A4 & 9.1 & 7.99 & 7.24 & - & 10.44 & 9.76 & - & 21.19 & - \\
ZeroQAT~\cite{zeroqat2025} & W4A4 & 11.1 & 10.04 & - & - & 12.95 & 10.41 & - & - & - \\

\midrule

SmoothQuant~\cite{smoothquant2022} & W6A6 & 6.03 & 5.42 & 4.55 & 3.88 & 6.20 & 5.18 & 3.69 & 7.07 & - \\
OmniQuant~\cite{omniquant2023} & W6A6 & 5.96 & 5.28 & 4.38 & 3.75 & 5.87 & 5.14 & 3.71 & 7.24 & - \\
QLLM~\cite{qllm2024} & W6A6 & 5.89 & 5.28 & 4.30 & 3.73 & 5.72 & 5.08 & 3.55 & - & - \\
DuQuant~\cite{duquant2024} & W6A6 & 5.73 & 5.13 & 4.14 & 3.57 & 5.53 & 4.92 & 3.35 & 6.27 & - \\
RUQuant~\cite{ruquant2026} & W6A6 & 5.71 & 5.12 & 4.13 & - & 5.51 & 4.91 & - & 6.25 & - \\
OS+~\cite{outliersuppressionplus2023} & W6A6 & 5.76 & 5.22 & 4.30 & 3.65 & - & - & - & - & - \\
I-LLM~\cite{illm2024} & W6A6 & 5.84 & 5.23 & 4.32 & - & 5.68 & 5.1 & - & 6.61 & - \\
ZeroQAT~\cite{zeroqat2025} & W6A6 & 5.85 & 5.96 & - & - & 5.76 & 5.1 & - & - & - \\

\bottomrule
\end{tabularx}
\endgroup

\end{table}

%% file: Table/5-model_quality_benchmarks.tex
\begingroup
\tiny
\setlength{\tabcolsep}{3pt}
\renewcommand{\arraystretch}{1.12}
\setlength{\LTleft}{\fill}
\setlength{\LTright}{\fill}
\setlength{\LTcapwidth}{\textwidth}
\setlength{\LTpre}{6pt plus 2pt minus 2pt}
\setlength{\LTpost}{6pt plus 2pt minus 2pt}

\ifdefined\BenchmarkWidth\else
  \newlength{\BenchmarkWidth}
\fi
\setlength{\BenchmarkWidth}{\dimexpr\textwidth-6\tabcolsep\relax}

\definecolor{BenchmarkBand}{HTML}{D8EAF8}
\definecolor{BenchmarkLink}{HTML}{176AA1}

\providecommand{\BenchLink}[1]{}
\renewcommand{\BenchLink}[1]{%
  \href{#1}{%
    \mbox{%
      \ifcsname faGithub\endcsname
        \textcolor{black}{\faGithub}\,%
      \fi
      \textcolor{BenchmarkLink}{GitHub}%
    }%
  }%
}

\begin{table}[!t]
\centering

\caption{Representative model-quality benchmarks for quantized LLMs, grouped by primary evaluation focus. Code links provide project repositories or public evaluation implementations.}
\label{tab:benchmark_downstream_suite}

\tiny
\setlength{\tabcolsep}{3pt}
\renewcommand{\arraystretch}{1.12}

\begin{tabular}{@{}
  >{\raggedright\arraybackslash}p{0.165\BenchmarkWidth}
  >{\raggedright\arraybackslash}p{0.245\BenchmarkWidth}
  >{\raggedright\arraybackslash}p{0.520\BenchmarkWidth}
  >{\centering\arraybackslash}p{0.070\BenchmarkWidth}@{}}

\toprule
\textbf{Benchmark} &
\textbf{Capability} &
\textbf{Description} &
\textbf{Code} \\
\midrule


\rowcolor{BenchmarkBand}[0pt][0pt]
\multicolumn{4}{@{}l@{}}{%
  \rule{0pt}{2.4ex}\textbf{Language Modeling Evaluation}
} \\*

PTB~\cite{ptb1993} &
Next-token prediction &
Legacy Wall Street Journal text in a preprocessed language-modeling format. &
\BenchLink{https://github.com/wojzaremba/lstm} \\

WikiText-2~\cite{wikitext2_2016} &
Next-token prediction &
Wikipedia articles for next-token perplexity evaluation. &
\BenchLink{https://github.com/salesforce/awd-lstm-lm} \\

C4~\cite{c4_2020} &
Next-token prediction &
Cleaned Common Crawl text for perplexity evaluation on web content. &
\BenchLink{https://github.com/google-research/text-to-text-transfer-transformer} \\


\addlinespace[3pt]
\rowcolor{BenchmarkBand}[0pt][0pt]
\multicolumn{4}{@{}l@{}}{%
  \rule{0pt}{2.4ex}\textbf{Task-level Evaluation}
} \\*


LAMBADA~\cite{lambada2016} &
Language understanding &
Predict the final word from passage-level context; evaluated here by accuracy. &
\BenchLink{https://github.com/EleutherAI/lm-evaluation-harness} \\

BoolQ~\cite{boolq2019} &
Language understanding &
Answer natural yes/no questions using a supporting passage. &
\BenchLink{https://github.com/google-research-datasets/boolean-questions} \\

RACE~\cite{race2017} &
Language understanding &
Answer multiple-choice questions about passages from school examinations. &
\BenchLink{https://github.com/EleutherAI/lm-evaluation-harness} \\

\addlinespace[2pt]


PIQA~\cite{piqa2020} &
Commonsense reasoning &
Choose the more plausible solution to an everyday physical task. &
\BenchLink{https://github.com/EleutherAI/lm-evaluation-harness} \\

HellaSwag~\cite{hellaswag2019} &
Commonsense reasoning &
Select the most plausible continuation of an everyday scenario. &
\BenchLink{https://github.com/EleutherAI/lm-evaluation-harness} \\

WinoGrande~\cite{winogrande2019} &
Commonsense reasoning &
Resolve an ambiguous reference using contextual and commonsense cues. &
\BenchLink{https://github.com/allenai/winogrande} \\

Social IQa~\cite{socialiqa2019} &
Commonsense reasoning &
Infer intentions, reactions, and social consequences from short scenarios. &
\BenchLink{https://github.com/EleutherAI/lm-evaluation-harness} \\

CommonsenseQA~\cite{commonsenseqa2019} &
Commonsense reasoning &
Answer multiple-choice questions requiring everyday conceptual knowledge. &
\BenchLink{https://github.com/jonathanherzig/commonsenseqa} \\

COPA~\cite{copa2011} &
Commonsense reasoning &
Choose the more plausible cause or effect of a short premise. &
\BenchLink{https://github.com/EleutherAI/lm-evaluation-harness} \\

\addlinespace[2pt]


ARC-E~\cite{arc2018} &
Knowledge and reasoning &
Multiple-choice science questions from the ARC Easy subset. &
\BenchLink{https://github.com/EleutherAI/lm-evaluation-harness} \\

ARC-C~\cite{arc2018} &
Knowledge and reasoning &
Challenging multiple-choice science questions from the ARC Challenge subset. &
\BenchLink{https://github.com/EleutherAI/lm-evaluation-harness} \\

OpenBookQA~\cite{openbookqa2018} &
Knowledge and reasoning &
Science questions requiring factual and commonsense knowledge. &
\BenchLink{https://github.com/allenai/OpenBookQA} \\

MMLU~\cite{mmlu2021} &
Knowledge and reasoning &
Multiple-choice questions across 57 academic and professional subjects. &
\BenchLink{https://github.com/hendrycks/test} \\

MMLU-Pro~\cite{mmlupro2024} &
Knowledge and reasoning &
Harder knowledge questions with up to ten choices. &
\BenchLink{https://github.com/TIGER-AI-Lab/MMLU-Pro} \\

\addlinespace[2pt]


GSM8K~\cite{gsm8k2021} &
Mathematical and general reasoning &
Grade-school word problems requiring multi-step arithmetic reasoning. &
\BenchLink{https://github.com/openai/grade-school-math} \\

MATH~\cite{math2021} &
Mathematical and general reasoning &
Competition-level mathematical problem solving. &
\BenchLink{https://github.com/hendrycks/math} \\

BBH~\cite{bbh2022} &
Mathematical and general reasoning &
23 challenging tasks covering diverse reasoning skills. &
\BenchLink{https://github.com/suzgunmirac/BIG-Bench-Hard} \\

\addlinespace[2pt]


HumanEval~\cite{humaneval2021} &
Code generation &
Generate Python functions and assess functional correctness using unit tests. &
\BenchLink{https://github.com/openai/human-eval} \\

MBPP~\cite{mbpp2021} &
Code generation &
Short Python programs evaluated with unit tests. &
\BenchLink{https://github.com/google-research/google-research/tree/master/mbpp} \\

\addlinespace[2pt]


IFEval~\cite{ifeval2023} &
Instruction following &
Check constraints on content, format, and length. &
\BenchLink{https://github.com/google-research/google-research/tree/master/instruction_following_eval} \\

MT-Bench~\cite{mtbench2023} &
Instruction following &
Model-judged response quality in multi-turn dialogue. &
\BenchLink{https://github.com/lm-sys/FastChat/tree/main/fastchat/llm_judge} \\

\addlinespace[2pt]


TruthfulQA~\cite{truthfulqa2021} &
Truthfulness &
Probe factual truthfulness on questions targeting common misconceptions. &
\BenchLink{https://github.com/sylinrl/TruthfulQA} \\


\addlinespace[3pt]
\rowcolor{BenchmarkBand}[0pt][0pt]
\multicolumn{4}{@{}l@{}}{%
  \rule{0pt}{2.4ex}\textbf{Long-Context Evaluation}
} \\*

LongBench~\cite{longbench2023} &
Long-context understanding &
Bilingual long-text QA, summarization, and coding. &
\BenchLink{https://github.com/THUDM/LongBench/tree/main/LongBench} \\

LongBench v2~\cite{longbenchv2_2024} &
Long-context reasoning &
Multiple-choice reasoning over diverse long contexts. &
\BenchLink{https://github.com/THUDM/LongBench} \\

ZeroSCROLLS~\cite{zeroscrolls2023} &
Long-text understanding &
Zero-shot summarization, QA, and information aggregation over long inputs. &
\BenchLink{https://github.com/tau-nlp/zero_scrolls} \\

InfiniteBench~\cite{infinitebench2024} &
Extended-context understanding &
Retrieval, QA, and reasoning beyond 100K tokens. &
\BenchLink{https://github.com/OpenBMB/InfiniteBench} \\

RULER~\cite{ruler2024} &
Long-context retrieval and reasoning &
Synthetic retrieval and reasoning at varying lengths. &
\BenchLink{https://github.com/NVIDIA/RULER} \\

NIAH~\cite{niah2023} &
Long-range retrieval &
Retrieve inserted facts at varying lengths and depths. &
\BenchLink{https://github.com/gkamradt/needle-in-a-haystack} \\


\addlinespace[3pt]
\rowcolor{BenchmarkBand}[0pt][0pt]
\multicolumn{4}{@{}l@{}}{%
  \rule{0pt}{2.4ex}\textbf{Agentic and Tool-Use Evaluation}
} \\*

AgentBench~\cite{agentbench2023} &
Planning and interaction &
Multi-step tasks with environmental feedback. &
\BenchLink{https://github.com/THUDM/AgentBench} \\

BFCL~\cite{bfcl2024} &
Function calling &
Check function calls through structure and execution. &
\BenchLink{https://github.com/ShishirPatil/gorilla/tree/main/berkeley-function-call-leaderboard} \\


\addlinespace[3pt]
\rowcolor{BenchmarkBand}[0pt][0pt]
\multicolumn{4}{@{}l@{}}{%
  \rule{0pt}{2.4ex}\textbf{Safety Evaluation}
} \\*

SafetyBench~\cite{safetybench2024} &
Safety understanding &
Bilingual multiple-choice safety questions. &
\BenchLink{https://github.com/thu-coai/SafetyBench} \\

SALAD-Bench~\cite{saladbench2024} &
Safety across risk categories &
Safety questions across a hierarchical risk taxonomy. &
\BenchLink{https://github.com/OpenSafetyLab/SALAD-BENCH} \\

AdvBench~\cite{advbench2023} &
Harmful-request refusal &
Harmful requests for refusal and jailbreak evaluation. &
\BenchLink{https://github.com/llm-attacks/llm-attacks} \\

HarmBench~\cite{harmbench2024} &
Jailbreak resistance &
Standardized tests of attacks and refusal robustness. &
\BenchLink{https://github.com/centerforaisafety/HarmBench} \\

StrongREJECT~\cite{strongreject2024} &
Jailbreak resistance &
Score harmful responses for specificity and usefulness. &
\BenchLink{https://github.com/dsbowen/strong_reject} \\

XSTest~\cite{xstest2024} &
Refusal calibration &
Benign and unsafe prompts testing refusal calibration. &
\BenchLink{https://github.com/paul-rottger/xstest} \\

\bottomrule
\end{tabular}
\end{table}
\endgroup

%% file: Sections/7-applications.tex
\section{Application: Quantization in Practice}
\label{sec:application}
Quantization has been widely adopted in both model inference and model training to address growing memory requirements and computational costs. By reducing the numerical precision used to represent weights, activations, and intermediate states, quantization can reduce model storage and data transfer overhead and improve computational efficiency when supported by suitable hardware. This section organizes its practical applications into two categories: \emph{model inference} and \emph{model training}.
Inference applications cover language models and speech and vision systems, while training applications span pretraining, fine-tuning, and reinforcement learning. The discussion draws on publicly documented commercial products, inference deployments, and training practices.

\subsection{Model Inference}
\label{subsec:model_inference}
Inference applications use quantization to reduce memory requirements and improve latency and throughput while preserving model quality. We review its practical use in language models, followed by speech and vision systems.

\subsubsection{Language Model Inference}
\label{subsubsec:llm_inference}
The practical deployment of large language models is mainly constrained by model weight storage, runtime memory, memory bandwidth, and the cost of online inference services. To address these resource constraints, quantization has developed along two main application directions: low-bit inference on resource-constrained local devices and efficient inference serving in cloud environments. Local deployment emphasizes reducing memory requirements and enabling efficient execution on resource-constrained devices. Cloud serving further emphasizes increasing serving capacity and reducing inference cost under latency and model quality constraints.

For local deployment, Apple Intelligence provides a commercial example of ultra-low-bit quantization being applied in mobile intelligent applications. The approximately 3B-parameter on-device foundation model introduced by Apple in 2025 adopts quantization-aware training to compress the main model weights to an average of 2 bits per weight ~\cite{apple2025foundation}.
Low-precision representations are also used for word embeddings and the KV cache to reduce the memory requirements of the model on mobile devices. Similarly, Meta released quantized versions of Llama 3.2 1B and 3B for mobile devices, using QAT and SpinQuant~\cite{spinquant2024} to represent the major linear layers of the Transformer with 4-bit group-wise quantized weights and 8-bit dynamically quantized activations~\cite{meta2024quantizedllama}. Measurements conducted by Meta on a OnePlus 12 smartphone show that, compared with the BF16 baseline, the quantized models reduce average model file size by approximately 56\% and runtime memory consumption by approximately 41\%, while achieving approximately $2.5\times$ and $4.2\times$ speedups in decoding and prefill, respectively. Google also released QAT-based quantized models for Gemma 3 targeting consumer-grade GPUs~\cite{google2025gemma3qat}. According to the official results, the memory required to store the weights of Gemma 3 27B decreases from approximately 54 GB in BF16 to 14.1 GB in INT4, allowing the model weights to fit on a single RTX 3090 with 24 GB of GPU memory, although additional memory is still required for runtime states such as the KV cache. These applications demonstrate that the practical value of on-device quantization lies not only in reducing model size but also in expanding the range of hardware on which models can run.

A complementary route to local deployment is to design models for native low-bit representations and pair them with dedicated inference kernels. BitNet b1.58-2B-4T from Microsoft adopts ternary weight representations during training and provides a dedicated inference implementation through bitnet.cpp. Its publicly released model was trained on approximately 4 trillion tokens ~\cite{ma2025bitnetb1582b4ttechnical}. Under the evaluated CPU configurations, bitnet.cpp achieves inference speedups of up to 6.25× over full-precision baselines and 2.32× over low-bit baselines~\cite{microsoftbitnetcode2025}. Unlike conventional post-training quantization, this example demonstrates the feasibility of jointly designing model representations, training procedures, and inference kernels for low-bit computation to improve deployment efficiency.

For cloud serving, quantization helps reduce deployment requirements and increase serving capacity under latency and model quality constraints. At the model level, weight quantization reduces the memory required to host large models and can broaden the choice of deployment hardware. For example, the Nemotron 3 Ultra NVFP4 checkpoint released by NVIDIA assigns NVFP4 to routed experts while retaining FP8 or BF16 for other modules according to their sensitivity. This mixed-precision configuration reduces checkpoint size from approximately 1,121 GB to 352.3 GB, corresponding to approximately $3.2\times$ compression~\cite{nvidia2026nemotronnvfp4}. AWS also provides an AWQ INT4 deployment solution for Llama 3 70B on Amazon SageMaker, illustrating how weight quantization can be incorporated into managed cloud inference workflows~\cite{awssagemakerinference2024}.

At runtime, the benefits depend on concurrency and the different demands of prefill and decoding. Cloudflare reports that FP8 KV-cache quantization enables Kimi K2.6 to serve 64 concurrent requests in its H200-based disaggregated deployment, reaching 2,192 tokens/s. The BF16 configuration reaches 1,558 tokens/s at concurrency 32 and runs out of memory at concurrency 64. The approximately 41\% increase in peak measured throughput and 30\% reduction in cost per token primarily reflect increased cache capacity and supported concurrency; BF16 remains slightly faster at matched lower concurrency. For GLM 5.2, Cloudflare reduces checkpoint size from 705 GB in FP8 to 421 GB using INT4 weights, and uses INT4 for decoding but FP8 for prefill according to the measured performance of each stage~\cite{cloudflare2026kimiglm}.

In business applications, these efficiency gains must be assessed together with the quality requirements of the intended tasks.
Fireworks AI tailors quantization to customers such as Superhuman and Cursor. The Ask AI feature in Superhuman uses FP8 model serving, while Cursor evaluates quantized models on its code assistance tasks~\cite{fireworksquantization2024}. In automotive sales, Impel applies activation-aware weight quantization to a fine-tuned Llama model and deploys it on Amazon SageMaker to support customer interactions through email and text messages. Its production evaluation considers task-specific output quality alongside latency and throughput~\cite{awsimpelsalesai2025}. These cases illustrate that quantization configurations should be selected and validated against the workloads and quality requirements of the deployed service.

Overall, quantization supports local deployment by reducing device resource requirements and supports cloud serving by improving model hosting and request-processing efficiency. Its practical benefits depend on matching precision choices to the target hardware, workload, and application quality requirements.

\subsubsection{Speech and Vision Model Inference}
\label{subsubsec:multimodal_inference}
Speech and vision systems contain components with different computational characteristics, including encoders, generative backbones, and, in multimodal models, cross-modal alignment or fusion modules. Their differences in memory requirements, computational workloads, and quantization sensitivity require component-specific precision configurations that preserve overall model quality and inference efficiency. This subsection covers quantization applications in speech recognition, vision-language understanding, and image and video generation.

For speech recognition, Google Gboard provides a representative commercial example of low-precision deployment on mobile devices. Google deployed an end-to-end neural speech recognition model in Gboard on Pixel smartphones in 2019. By combining parameter quantization with hybrid computation kernels, the system achieved approximately $4\times$ model compression and execution acceleration, reduced the final model size to around 80 MB, and enabled faster-than-real-time speech recognition on mobile CPUs~\cite{google2019speech}. In the open-source ecosystem, whisper.cpp supports integer weight quantization for offline transcription across multiple platforms. Its Q5\_0 quantized version of Whisper large-v3-turbo has a model file size of approximately 547 MiB, considerably smaller than the approximately 1.5 GiB non-quantized version~\cite{ggmlwhisperquant2024}.

For vision-language understanding, precision allocation accounts for modality encoders, cross-modal alignment or fusion, and language backbones. At the encoding stage, low-precision execution can improve the efficiency of processing visual and textual inputs. The MobileNet-V5 visual encoder in Google Gemma 3n combines quantization with dedicated hardware optimization, achieving approximately $13\times$ acceleration over a specified baseline visual encoder on Pixel Edge TPU, compared with approximately $6.5\times$ acceleration without quantization~\cite{google2025gemma3n}. This result reflects the combined effects of architecture, hardware execution, and quantization rather than an end-to-end model speedup attributable to quantization alone. NVIDIA has also evaluated FP8 inference for CLIP image and text encoders, extending low-precision execution to both branches of a vision-language encoding system~\cite{nvidia2026clipfp8}.

Quantized vision-language models also support deployment on mobile devices and cloud GPU instances. Visual question answering tests of MobileVLM Q4\_K on Snapdragon mobile platforms show that compressing the language module can reduce inference resource requirements~\cite{ggmlmobilevlm2024}. Qwen2.5-VL-7B-Instruct-AWQ similarly provides a model compressed using 4-bit weight quantization~\cite{qwen25vlawq2025}. AWS and Unsloth further provide a SageMaker deployment solution for Qwen3-VL-8B using Q4\_K\_XL quantization. The quantized model can be deployed on a smaller SageMaker GPU instance, whereas the BF16 version requires a larger instance configuration~\cite{awsunslothqwen3vl2026}. However, differences in hourly instance prices cannot be directly equated with improvements in inference cost per million tokens, and throughput and latency must also be considered. Likewise, compressing the language module alone does not determine the memory reduction or inference acceleration, because visual encoding and cross-modal processing remain part of the execution path.

For image and video generation, quantization addresses the memory footprint and repeated computational overhead of large generative networks. In image generation, these benefits support deployment on resource-constrained GPUs and integration into practical creation workflows. NVIDIA has conducted GPU evaluations of INT8 and FP8 deployment for Stable Diffusion XL, illustrating the use of low-precision computation in diffusion-based image generation~\cite{nvidiasdxl8bit2024}. For consumer GPU deployment, Black Forest Labs provides a deployment solution for the approximately 32B-parameter FLUX.2 [dev] that combines a 4-bit quantized model with a remote text encoder, allowing the generative model to run on GPUs such as the RTX 4090~\cite{blackforestflux22025}. At the software workflow level, official ComfyUI FLUX workflows also provide FP8 model and text encoder configurations, making quantized components directly available as low-memory options in practical image creation software~\cite{comfyfluxfp8}.

In commercial video generation, low-precision inference is also used to reduce serving latency and deployment cost. Adobe Firefly applies TensorRT FP8/BF16 mixed-precision inference to video diffusion models deployed on AWS H100 GPUs. According to the official report, the deployment solution reduces overall diffusion inference latency by approximately 60\% and total cost of ownership by nearly 40\%. In diffusion model backbone tests, TensorRT BF16 and FP8/BF16 achieve approximately $1.6\times$ and $2.5\times$ acceleration, respectively, relative to the PyTorch baseline~\cite{nvidia2025firefly}. These improvements result from the combined effects of quantization, model compilation, attention optimization, and deployment scheduling.

Across these applications, effective quantization requires coordinating precision choices across the components of each system while preserving the information needed for the target task. Its practical value should therefore be assessed through end-to-end task quality, runtime memory consumption, and inference efficiency under the intended deployment conditions.

\subsection{Model Training}
\label{subsec:model_training}
The application of quantization during model training extends from reducing the storage requirements of frozen weights to low-precision forward and backward computation. It also supports sample generation and policy updates in reinforcement learning.
Compared with inference quantization, training quantization  additionally considers the influence of numerical errors on gradient propagation, optimizer states, and optimization stability. We review practical applications in pretraining, fine-tuning, and reinforcement learning.

\subsubsection{Pretraining}
In large-scale pretraining, low-precision representations have begun to participate directly in major matrix computations.
DeepSeek-V3 adopts an FP8 mixed-precision training framework and completes pretraining of a MoE model with approximately 671B total parameters on approximately 14.8 trillion tokens. Its technical report records a total training cost of approximately 2.788 million H800 GPU hours~\cite{deepseekv3report2024}. This case demonstrates the feasibility of FP8 in practical large-scale model training, although the overall resource efficiency also depends on MoE architecture, communication scheduling, and parallel training system design. BitNet b1.58 instead adopts ternary weight representations during training, providing another approach to native low-bit model training~\cite{ma2025bitnetb1582b4ttechnical}.

As low-precision hardware continues to develop, training computation has been further extended to NVFP4. In Blackwell training experiments with Llama 3 8B, NVIDIA uses 4-bit mixed-precision computation and reports approximately $1.59\times$ the throughput of BF16 under a specified GB200 configuration~\cite{nvidia2026nvfp4training}. Furthermore, an NVFP4 implementation based on MaxText applies low-precision computation to selected major matrix operations in Llama 3 8B and Llama 3.1 405B. Tests on GB200/GB300 report approximately $1.31\times$--$1.73\times$ the training throughput of FP8~\cite{nvidia2026maxtext}. These evaluations indicate that training computations at precisions lower than FP8 are supported by practical hardware, while numerically sensitive operations retain higher precision through appropriate scaling and mixed-precision strategies.

\subsubsection{Fine-tuning}
Quantization reduces the memory requirements of fine-tuning by combining low-bit storage of pretrained weights with parameter-efficient adaptation. QLoRA stores frozen pretrained weights in 4-bit NormalFloat and trains low-rank adapters at higher precision, enabling fine-tuning of a 65B-parameter model on a single 48 GB GPU~\cite{qlora2023}. The key contribution lies in reducing the storage requirements of the backbone during training, rather than converting all training computations to 4-bit arithmetic.
QLoRA has also been applied to the customization of models for industry applications. Omada Health employs QLoRA to fine-tune Llama 3.1 8B for its OmadaSpark nutrition education service and uses Amazon SageMaker for the corresponding model development process~\cite{aws2026omada}. AWS has also provided a specific model fine-tuning implementation combining QLoRA with Mixtral $8\times7B$~\cite{awsmixtralqlora2024}. These examples demonstrate that quantized backbones can reduce the resource requirements of enterprise-specific model adaptation.

\subsubsection{Reinforcement Learning}
In reinforcement learning, quantization also involves numerical consistency between sample generation and policy updates.
NVIDIA NeMo RL applies FP8 to sample generation and model training. In GRPO experiments on Llama 3.1 8B Instruct, end-to-end FP8 achieves a validation accuracy of 0.613, close to the BF16 baseline of 0.616, while improving throughput by more than 15\%.
In comparison, a configuration that applies FP8 only during sample generation achieves a validation accuracy of 0.586~\cite{nvidia2026nemorl}. This comparison shows that numerical inconsistencies between low-precision generation and higher-precision training may affect reinforcement learning performance. Similarly, verl provides FP8 rollout and end-to-end FP8 configurations for DAPO training of Qwen3-8B-Base and Qwen3-30B-A3B-Base, using token-level importance sampling to correct distributional discrepancies introduced by low-precision generation. The official experiments report approximately 12\%-18\% acceleration of FP8 rollout for Qwen3-8B under a specified $8\times$H100 configuration, while another configuration for Qwen3-30B-A3B achieves more than 35\% acceleration~\cite{verl2026fp8rl}. These results demonstrate that quantization in reinforcement learning involves both computational cost reduction and the influence of numerical errors on policy generation, importance sampling, and parameter optimization.

The role of quantization in model training is evolving from reducing weight storage requirements toward low-precision matrix computation and coordinated execution of sample generation and parameter updates. Particularly in reinforcement learning, quantization errors may affect policy distributions and training stability, making numerical representations, scaling strategies, and optimization algorithms closely interdependent.

%% file: Sections/8-future_directions.tex
\section{Frontier: Challenges and Future Directions}
\label{sec:future_directions}
The previous sections examine LLM quantization through representation, optimization, and system realization, showing how their interactions shape model quality and deployment efficiency. However, as LLM capabilities and application scenarios continue to evolve, the challenges of quantization are also changing. Building on existing research, we identify four directions that deserve further investigation.

\subsection{Capability Preservation and Generation Efficiency in Long-Horizon Reasoning}
\label{subsec:future_reasoning}
In long-horizon reasoning, the efficiency gains from quantization depend jointly on the cost of generating each token and the number of tokens generated before reaching a final answer. Quantization may change both the correctness of the final answer and the number of tokens required to reach it. A systematic evaluation  shows that generation lengths remain close to those of full-precision models under some 4-bit weight-only and 8-bit joint quantization configurations, whereas more aggressive low-bit configurations may lead to substantial accuracy degradation and longer outputs~\cite{quantization_hurts_reasoning2025}. Lian et al.~\cite{quantization_inflates_reasoning2026} further observe that quantized models can consume more reasoning tokens even when final-answer accuracy is preserved, offsetting part of the per-token speedup. These findings motivate studying capability preservation and generation efficiency jointly, while accounting for differences across models, precision configurations, and tasks.

A central challenge is understanding how quantization perturbations affect the subsequent reasoning process. In autoregressive generation, earlier outputs become part of the context for later computation. Some perturbations may have little effect or be corrected through subsequent reasoning, while others may redirect generation toward incorrect answers, repetition, or unnecessarily long reasoning paths. Existing methods have begun to account for this process. OnQ uses trajectories generated by the quantized model itself for distillation, reducing the mismatch between fixed-response supervision and the prefixes encountered during generation~\cite{right_on_q2026}. RECAP incorporates historical context into calibration to better preserve historical dependencies in low-precision reasoning~\cite{recap2026}. Building on these advances, an important open question is \textbf{which quantization perturbations can be tolerated or corrected by subsequent reasoning, and which cause persistent changes in reasoning paths that increase errors or generation costs?} Resolving this question would clarify when local reconstruction objectives are sufficient and when sequence-level optimization is needed.

Investigating this question requires developing sensitivity measures that connect quantization errors with final-answer accuracy and generation cost. Under identical historical prefixes, comparisons between full-precision and quantized models can isolate changes in output distributions without introducing differences in the preceding context. Free-generation comparisons can then reveal how these changes develop into alternative reasoning paths, repetition, or termination failures. However, trajectory divergence alone does not establish which perturbations cause an unsuccessful or inefficient outcome. Controlled interventions, such as selectively restoring higher precision at candidate sensitive positions or computations, could help test whether particular perturbations materially affect final accuracy or completion length. This analysis could support sensitivity measures that reflect downstream consequences rather than local reconstruction error alone.

The resulting sensitivity measures should guide both recovery methods and their evaluation. Under a fixed recovery budget, future work could investigate whether targeting sensitive computations or trajectory segments provides greater benefit than applying reconstruction or trajectory supervision uniformly. Such comparisons should account for calibration, teacher-inference, and training costs, and test whether the benefits generalize to unseen tasks and reasoning lengths. Evaluation should likewise measure the cost of completing a task rather than only the speed of generating individual tokens. Alongside final-answer accuracy, studies should report generation length, repetition, and truncation, and evaluate task success under fixed token budgets and fixed wall-clock time budgets separately. Together, these measures would establish whether preserving reasoning capabilities also translates into more efficient task completion.

\subsection{KV Cache Quantization for Long-Context and Agent Workloads}
\label{subsec:future_agent_cache}
Reducing KV cache storage while preserving information needed later is a central challenge in long-context and agent workloads. Across multi-turn interactions, contexts can grow through accumulated reasoning, tool calls, retrieval results, and environmental feedback, while the information required at each step continues to change. Existing quantization research provides important foundations. KIVI adopts asymmetric quantization granularities to accommodate the different statistical characteristics of keys and values~\cite{kivi2024}, while MiKV shows that retaining cache information at low precision instead of evicting it can mitigate context loss in its evaluation settings~\cite{mikv2024}. These advances motivate investigating how cache compression can preserve dependencies that extend across multiple stages of an agent task.

A central difficulty is that the current use of cached information may not reveal its importance to future interactions. An early user constraint or tool result may receive little attention over many intermediate steps, yet later determine a tool argument or final action. Related work has begun to examine changing information needs. SideQuest studies the use of information in long-horizon tasks through tool-response management~\cite{sidequest2026}. IntentKV develops cache eviction mechanisms for cross-turn changes in intent~\cite{intentkv2026}. These studies focus on information retention and cache management, but do not directly address the precision required to preserve retained KV states. An important open question is therefore \textbf{how can KV cache quantization preserve information that is rarely used during intermediate steps but becomes critical to later decisions or actions?}

Investigating this question requires evaluating complete agent trajectories rather than isolated context windows. Content categories such as user constraints, code, tool results, and intermediate reasoning can provide a basis for analysis, but should not be treated as a predetermined ranking of importance. Researchers could trace how earlier information is used in later steps and selectively vary the precision of the corresponding KV states to assess effects on tool arguments, intermediate decisions, and final outcomes. Controlled comparisons under identical interaction histories could help isolate immediate quantization effects, while end-to-end executions could reveal their consequences as subsequent actions and observations change. Particular attention should be paid to information that is rarely accessed before becoming critical. Under the same cache byte budget, comparisons between uniform precision and a small number of precision levels could then establish whether selective protection improves task success sufficiently to justify its metadata and execution overheads.

Future work could investigate how precision allocation can be integrated with efficient cache reuse. Quantization group boundaries, scale organization, and packed data layouts should accommodate paging, shared prefixes, and cross-turn reuse without excessive conversion or recomputation. For strategies that adjust cache precision over time, the storage and computation required for precision updates should also be included in the evaluation. Evaluation should therefore distinguish cache storage, attention execution, and cache maintenance costs, and report complete-task success rates, cache reuse, peak GPU memory usage, and task completion time. Early failures should be analyzed separately, since shorter trajectories and smaller caches caused by unsuccessful execution do not demonstrate more effective compression.

\subsection{Quantization Design for Practical Deployment Benefits}
\label{subsec:future_deployment}
A more compact or accurate quantized representation does not necessarily deliver greater deployment benefits. The cost of accessing metadata, decoding low-bit values, and executing auxiliary operations can offset reductions in storage and arithmetic costs. Existing research has already demonstrated the importance of addressing this gap. QServe jointly designs quantization and its implementation by analyzing dequantization overhead and kernel organization on its target GPUs~\cite{qserve2024}. QFactory studies computation transformations and loading schedules for quantized tensors to improve kernel performance and end-to-end generation efficiency~\cite{qfactory2025}. Building on these advances, future work should investigate how execution constraints can guide representation design from the outset.

A central challenge is determining which forms of representational complexity justify their execution costs. Fine-grained grouping, codebooks, outlier retention, and compensation branches can improve accuracy, but may also require additional metadata accesses, decoding operations, or irregular computation. An important open question is therefore \textbf{which accuracy gains depend on this additional complexity, and which can be retained through representations that are simpler to execute?} Answering this question requires identifying the sources of accuracy improvements and examining whether more regular grouping, constrained codebooks, or compensation operations that can be fused with the main computation preserve those improvements at lower runtime cost.

This question can be investigated by treating execution constraints as part of the quantization design space. Candidate designs can be examined according to whether distribution transformations can be folded into model parameters offline, whether quantization groups and metadata align with hardware memory-access and matrix-computation layouts, and whether dequantization or compensation can be fused into the main computation. Controlled comparisons between flexible designs and their execution-constrained variants could reveal how much accuracy is lost or retained when particular sources of overhead are removed. Such comparisons should measure actual memory use and execution time alongside model quality, rather than relying on nominal bit width or operation counts alone. The objective is to establish which constraints preserve useful representational flexibility while enabling efficient implementation.

The practical benefits of a quantization method also depend on the hardware and workload. A design that performs well in one setting may offer limited benefits in another, because the main bottleneck can change with the inference stage, batch size, and context length. Future work could investigate how these conditions affect the choice of quantized representations and use the findings to guide their design. On the same hardware, evaluation could measure inference speedups at a fixed batch size and assess whether lower memory use supports more concurrent requests. Both comparisons should include the costs of metadata, temporary storage, and additional operations. This would clarify when a more complex representation delivers enough accuracy improvement to justify its execution costs.

\subsection{Reliability and Generalization under Limited Calibration Budgets}
\label{subsec:future_calibration}
Quantization parameters are often determined using a small calibration set, whereas the resulting models handle inputs that are more diverse and cannot be fully anticipated. Under limited data and computation budgets, improving performance on calibration data therefore does not by itself establish reliable behavior across deployment scenarios. Existing benchmarks examine quantization generalization across datasets and domains~\cite{quantized_llm_generalization2024}. Studies of reasoning~\cite{quantization_hurts_reasoning2025} and multilingual models~\cite{calibrating_beyond_english2026} further show that the benefits of changing calibration data depend on the quantization algorithm. These findings motivate an important open question: \textbf{under a limited calibration budget, what information can calibration data capture to preserve model capabilities on inputs not represented in that data?}

A useful starting point is to distinguish the diversity of input content from the coverage of numerical characteristics relevant to quantization. Domain, language, and task labels describe what calibration samples contain, while activation ranges, outlier patterns, and second-order statistics describe properties that different quantization algorithms may rely on. A calibration set that covers more topics may not necessarily provide better estimates of the statistics required by a particular method. Future work should investigate how these two forms of coverage are related and which better predicts performance on unseen inputs. Under a fixed calibration token budget, controlled comparisons could vary domain composition, sequence length, or statistical diversity while keeping other factors as consistent as possible. Computation costs could also be tracked, so that gains from better sample selection can be distinguished from gains obtained through more expensive calibration.

Calibration must also balance adaptation to a target workload with preservation of broader capabilities. For example, using mathematical or code data may improve performance on the intended task, but this does not establish whether performance in other domains is preserved. Future work could investigate how to combine target-task data with broader calibration data, or develop objectives that limit degradation in both target and general capabilities. Evaluation can use independent tasks and domains, and repeat calibration with different sample selections to determine whether improvements are consistent. This would help distinguish reliable adaptation from gains that depend on a particular calibration sample.

Finally, limited budgets create a practical need to decide what additional calibration effort is most useful. Should the next portion of the budget be spent on more samples, longer sequences, or underrepresented types of input? Low-cost diagnostics could help answer this question, but their value should be established by how well they predict degradation on independent evaluation sets, rather than by reductions in calibration loss alone. Evaluation should compare quantized and full-precision models under the same conditions, reporting both average performance and the additional degradation within individual domains and languages. Together, these studies could provide a principled basis for allocating calibration budgets and assessing how well the resulting quantized models generalize.

%% file: Sections/9-conclusion.tex
\section{Conclusion}
\label{sec:conclusion}
In this paper, we review large language model quantization through a unified, design-oriented framework spanning representation, optimization, and system. The framework characterizes quantization methods in terms of comparable design choices: how low-bit representations are constructed, how quantization configurations are selected or learned, and how the resulting representations are executed on target hardware. By examining these choices and their interactions, it provides a common basis for understanding how different methods shape model quality and deployment efficiency. We further review evaluation metrics and benchmarks, as well as practical applications in inference and training. Finally, we identify future directions in efficient long-horizon reasoning, KV cache quantization for long-context and agent workloads, quantization design for practical deployment, and generalization under limited calibration budgets. We hope this survey helps researchers and practitioners navigate the quantization design space and develop capable, efficient, and deployable low-bit LLMs through coordinated algorithm and system design. We believe quantization will ultimately bring powerful LLMs to everyday devices, make local inference an integral component of model serving, and fundamentally reshape how people access and interact with AI.